\documentclass[letterpaper]{article}
\usepackage{tutorial,times}
\usepackage[T1]{fontenc}
\usepackage{amsmath,amssymb,booktabs,graphicx,tabularx,array}
\usepackage[table]{xcolor}
\usepackage{hyperref}
\newif\ifextended\extendedtrue
\definecolor{accent}{HTML}{005C64}
\definecolor{navy}{HTML}{162E40}
\definecolor{rust}{HTML}{974520}
\definecolor{graytext}{HTML}{435963}
\author{Yiwei Shi and Weiru Liu}
\newcommand{\tutorialaffiliation}{University of Bristol}
\makeatletter
\hypersetup{pdfauthor={\@author}}
\makeatother
\hypersetup{colorlinks=true,linkcolor=accent,citecolor=accent,urlcolor=accent,bookmarksdepth=3,
pdftitle={Explainable AI, 2016–2026. A Tutorial and Research Outlook},pdfkeywords={Integrated edition, worked examples, explainability},pdfsubject={From model dependence to intervention and decision quality},unicode=true}
\renewcommand{\arraystretch}{1.21}
\newcolumntype{P}[1]{>{\raggedright\arraybackslash}p{#1}}
\newcolumntype{L}{>{\raggedright\arraybackslash}X}
\newcommand{\BodyText}{%
  \setlength{\leftskip}{0pt}\setlength{\rightskip}{0pt}%
  \setlength{\parfillskip}{0pt plus 1fil}\setlength{\parindent}{0pt}}
\newcommand{\slim}{\small}
\newcommand{\lead}[1]{\par\noindent\textbf{#1}\quad}

\newcommand{\remark}[1]{\par\noindent{\small\color{graytext}#1\par}}
\makeatletter
\long\def\@makecaption#1#2{\vskip 5pt\begingroup\small\linespread{1.14}\selectfont\BodyText\noindent\textbf{#1}\quad #2\par\endgroup\vskip 4pt}
\makeatother
\newcommand{\fullonly}[1]{\ifextended#1\fi}

\newcommand{\objective}[1]{\par\noindent{\color{accent}\bfseries Learning goal.}\enspace\emph{#1}\par\nobreak}
\newcommand{\checkpoint}[2]{\par\medskip\noindent\begin{minipage}{\linewidth}
{\color{accent}\hrule height .5pt}\smallskip\small
{\color{accent}\bfseries Check your understanding.}\enspace #1\par\smallskip
\textbf{Worked answer.}\enspace #2\par\smallskip
{\color{accent!40}\hrule height .35pt}\end{minipage}\par\medskip}
\definecolor{TableHead}{HTML}{DDEDEC}
\definecolor{TableStripe}{HTML}{F0F5F7}
\definecolor{TableKey}{HTML}{174858}
\definecolor{TableLine}{HTML}{7FA8AD}
\definecolor{NotationHead}{HTML}{E2ECF3}
\definecolor{NotationLine}{HTML}{38637C}
\newcolumntype{R}[1]{>{\raggedleft\arraybackslash}p{#1}}
\newcolumntype{C}[1]{>{\centering\arraybackslash}p{#1}}
\newcolumntype{N}{>{\raggedleft\arraybackslash}X}
\newcolumntype{M}{>{\centering\arraybackslash}X}
\newcommand{\TableStyle}[2]{%
  \small\setlength{\tabcolsep}{#2pt}\setlength{\arrayrulewidth}{.75pt}%
  \renewcommand{\arraystretch}{#1}%
  \rowcolors{2}{TableStripe}{white}}
\newcommand{\TopBand}{\arrayrulecolor{accent}\hline\rowcolor{TableHead}}
\newcommand{\EndBand}{\arrayrulecolor{TableLine}\hline}
\newcommand{\ColHead}[1]{\textcolor{navy}{\textbf{#1}}}
\newcommand{\HeadStrut}{\rule[-5pt]{0pt}{16pt}}
\newcommand{\RowKey}[1]{\textcolor{TableKey}{\textbf{#1}}}
\newcommand{\IdKey}[1]{\makebox[1.58em][l]{\textcolor{accent}{\textbf{#1}}}}
\newcommand{\CaseEntry}[1]{%
  \hangindent=2.02em\hangafter=1%
  \makebox[2.02em][l]{\hyperref[example:#1]{\textbf{#1}}}\ignorespaces}
\newcommand{\NotationStyle}[1]{%
  \TableStyle{1.36}{4.8}%
  \def\NotationWidth{.228\linewidth}%
  \csname NotationLayout@#1\endcsname}
\newcommand{\NotationBand}{\arrayrulecolor{NotationLine}\hline\rowcolor{NotationHead}}
\makeatletter
\def\NotationLayout@ops{\def\NotationWidth{.231\linewidth}}
\def\NotationLayout@features{\def\NotationWidth{.231\linewidth}}
\def\NotationLayout@probes{\def\NotationWidth{.183\linewidth}}
\def\NotationLayout@concepts{\def\NotationWidth{.19\linewidth}}
\def\NotationLayout@users{\def\NotationWidth{.16\linewidth}}
\def\NotationLayout@training{\renewcommand{\arraystretch}{1.58}}
\def\NotationLayout@domains{\def\NotationWidth{.247\linewidth}}
\def\NotationLayout@risk{\def\NotationWidth{.147\linewidth}}
\def\NotationLayout@counts{\def\NotationWidth{.17\linewidth}}
\makeatother

\newcommand{\inlinecase}[6]{%
\label{near:#1}\par\nobreak\vskip 5pt\relax\noindent
\begin{minipage}{\linewidth}
\phantomsection\label{example:#1}%
\noindent{\color{accent}\bfseries Case #1}\hspace{.8em}\textbf{#3}\hfill{\footnotesize\hyperref[#6]{\S\,\ref*{#6}}}\par
\vspace{2pt}{\small\itshape\color{graytext}#4\par}
\vspace{2pt}{\centering
\includegraphics[width=.977\linewidth,page=#2]{figures/scenes.pdf}\par}
\vspace{1pt}{\small\linespread{1.09}\selectfont\BodyText #5\par}
\vspace{4pt}{\color{accent!32}\hrule height .35pt}
\end{minipage}\par\addvspace{4pt}}
\newcommand{\caseid}[1]{\hyperref[example:#1]{Case~#1}}
\newcommand{\tryit}[6]{%
\par\addvspace{7pt}\noindent\begin{minipage}{\linewidth}
\phantomsection\label{#1}%
{\color{rust!58}\hrule height .48pt}\vspace{4pt}%
{\small\bfseries\color{rust}Research hypothesis #1\hspace{.85em}#3\par}\vspace{3pt}
\noindent\begin{minipage}{.301\linewidth}\centering
\includegraphics[page=#2,width=\linewidth]{figures/plans.pdf}
\end{minipage}\hfill
\begin{minipage}{.676\linewidth}
\small\BodyText\setlength{\parskip}{1.6pt}
#4\par\textbf{Test.} #5\par\textbf{Challenge.} #6\par
\end{minipage}\par
\vspace{4pt}{\color{rust!32}\hrule height .35pt}
\end{minipage}\par\addvspace{4pt}}
\newcommand{\symbols}[3]{%
\par\addvspace{4pt}\noindent\begin{minipage}{\linewidth}
\phantomsection\label{symbols:#1}\NotationStyle{#1}
\begin{tabularx}{\linewidth}{>{\leavevmode\color{TableKey}}P{\NotationWidth}L}
\NotationBand
\HeadStrut\ColHead{Notation} & \ColHead{#2}\\
#3\EndBand
\end{tabularx}\end{minipage}\par\addvspace{4pt}}
\makeatletter
\newenvironment{localfigure}{\par\addvspace{7pt}\noindent\begin{minipage}{\linewidth}\def\@captype{figure}}{\end{minipage}\par\addvspace{4pt}}
\newenvironment{localtable}{\par\addvspace{7pt}\noindent\begin{minipage}{\linewidth}\def\@captype{table}%
\long\def\@makecaption##1##2{\vskip 3pt\begingroup\small\linespread{1.12}\selectfont
\BodyText\noindent\textcolor{accent}{\textbf{##1}}\enspace ##2\par\endgroup\vskip 5pt}}{\end{minipage}\par\addvspace{5pt}}
\makeatother
\newcommand{\localstudy}[1]{\hyperref[#1]{#1}}

\definecolor{CodePaper}{HTML}{EFF4F6}
\definecolor{CodeInk}{HTML}{0B1C2B}
\newsavebox{\ProgramBox}
\newcommand{\lablink}[1]{\hyperref[code:lab#1]{Lab~#1}}
\newcommand{\runlink}[1]{\hyperref[code:sim#1]{Part~#1}}
\newenvironment{program}[5]{%
\par\addvspace{8pt}\noindent\begin{minipage}{\linewidth}
\phantomsection\label{code:#1}%
\ifnum\value{section}=13 \pdfbookmark[2]{#2. #3}{run.#1}%
\else \pdfbookmark[3]{#2. #3}{run.#1}\fi%
\setlength{\parskip}{0pt}\BodyText
{\color{accent}\hrule height .8pt}\vspace{5pt}
{\color{accent}\bfseries #2}\hspace{.85em}{\color{navy}\bfseries #3}%
\hfill{\small\color{graytext}\texttt{#4}}\par
\vspace{4pt}{\small\linespread{1.09}\selectfont #5\par}\vspace{5pt}%
\setlength{\fboxsep}{7pt}%
\begin{lrbox}{\ProgramBox}\begin{minipage}{\dimexpr\linewidth-2\fboxsep\relax}
\color{CodeInk}\fontsize{8.75}{10.45}\selectfont
\setlength{\topsep}{0pt}\setlength{\partopsep}{0pt}\setlength{\parskip}{0pt}%
}{\par\vspace{5pt}{\color{accent!44}\hrule height .42pt}\end{minipage}\par\addvspace{6pt}}
\newcommand{\readout}[2]{%
\end{minipage}\end{lrbox}%
\noindent\colorbox{CodePaper}{\usebox{\ProgramBox}}\par
\vspace{5pt}\small\linespread{1.10}\selectfont
{\color{accent}\bfseries Check the result.}\enspace #1\par
\vspace{3pt}#2\par}

\begin{document}
\BodyText
\title{Explainable AI, 2016--2026\\A Tutorial and Research Outlook}
\maketitle\phantomsection\label{start}
{\small\noindent\textcolor{accent}{\textbf{Project website and interactive catalogue:}}\enspace
\href{https://yiweishi-cn.github.io/XAI-10years/web/XAI_2016-2026_classification_matrix.html}{yiweishi-cn.github.io/XAI-10years/}\par}
\begin{abstract}
A classifier identifies a wolf in a photograph of a husky. An explanation highlights the snow. What would establish that snow changed the answer? How would we know whether retraining removed the shortcut, or whether showing the highlight helped anyone catch the mistake? This tutorial develops three tests, one for model dependence, one for the effect of an intervention and one for the quality of the resulting decision. We derive common attribution methods, examine their failure modes and follow the same questions through concept models, causal recourse, training data, language models and embodied action. A map of 7,339 titles puts 707 selected references in context. Worked calculations, 206 illustrated cases and 30 testable hypotheses give readers practice in choosing controls and identifying the limits of an explanation.
\end{abstract}

{\centering\parskip=1pt
\includegraphics[width=\linewidth]{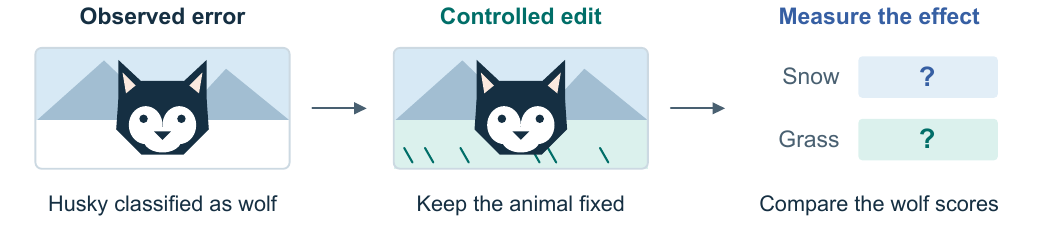}\par
{\small\BodyText\color{graytext}What would a background swap tell us? The question marks stand for two measurements to collect. Compare your prediction with \caseid{002} in Section~\ref{attribution}.\par}
\par}

\section*{How to use this tutorial}
You will need basic probability, gradients and familiarity with supervised learning. No particular model library is required. Keep a sheet of paper for predictions. For each illustration, cover the text below it and write down which input, model state or decision you would change. Then compare your design with the account of the study.

{\TableStyle{1.48}{4.8}
\begin{tabularx}{\linewidth}{P{.236\linewidth}L}
\TopBand
\HeadStrut\ColHead{Learning route} & \ColHead{What to work through}\\
\RowKey{Explain a prediction} & Start with Section~\ref{intro}. Compute both attributions in Section~\ref{attribution}, then compare them with editable concepts in Section~\ref{intrinsic}.\\
\RowKey{Debug a model} & Follow Sections~\ref{mechanism} and~\ref{training}. In Section~\ref{sim}, remove one spurious cue and check where the model shifts its weight.\\
\RowKey{Evaluate an action} & Connect recourse in Section~\ref{recourse} to the human and robot decisions in Sections~\ref{human} and~\ref{frontier}. Define a cost for a new error.\\
\RowKey{Design a study} & Audit the counts in Sections~\ref{design}--\ref{landscape}. Choose a \hyperref[projects]{research hypothesis} and a rival explanation. Specify an observation that separates them.\\
\EndBand
\end{tabularx}}

\textbf{Reading the examples.} Each case includes its question, illustration, interpretation and source. Cases based solely on an abstract carry an explicit marker. Proposed experiments are labeled separately. Local notation tables introduce the symbols for each lesson.

\textbf{Python exercises.} Run \lablink{1}, \lablink{2}, \lablink{3}, \lablink{4} and \lablink{5} separately with Python 3.9 or later. The \hyperref[code:sim1]{two-part simulation} uses the same standard library. The \hyperref[code:labpair]{final check} connects the exercises on pages~\pageref{handoff} and~\pageref{capstone}.

\clearpage
\begingroup
\setcounter{tocdepth}{1}\setlength{\parskip}{0pt}
\tableofcontents
\endgroup

\subsection*{Find a worked example}
{\small
{\TableStyle{1.46}{5}
\begin{tabularx}{\linewidth}{LP{.205\linewidth}R{.11\linewidth}}
\TopBand
\HeadStrut\ColHead{Lesson} & \ColHead{Illustrated cases} & \ColHead{Symbols}\\
Attribution and reliability & \hyperref[example:001]{001}--\hyperref[example:022]{022} & \hyperref[symbols:features]{p.~\pageref*{symbols:features}}\\
Interpretable models and prototypes & \hyperref[example:023]{023}--\hyperref[example:048]{048} & \hyperref[symbols:concepts]{p.~\pageref*{symbols:concepts}}\\
Counterfactuals and recourse & \hyperref[example:049]{049}--\hyperref[example:072]{072} & \hyperref[symbols:actions]{p.~\pageref*{symbols:actions}}\\
Mechanisms and verbal reasoning & \hyperref[example:073]{073}--\hyperref[example:094]{094} & \hyperref[symbols:probes]{p.~\pageref*{symbols:probes}}\\
Training, correction and data & \hyperref[example:095]{095}--\hyperref[example:110]{110} & \hyperref[symbols:training]{p.~\pageref*{symbols:training}}\\
Comparisons across domains & \hyperref[example:111]{111}--\hyperref[example:176]{176} & \hyperref[symbols:domains]{p.~\pageref*{symbols:domains}}\\
Human decisions and review & \hyperref[example:177]{177}--\hyperref[example:192]{192} & \hyperref[symbols:users]{p.~\pageref*{symbols:users}}\\
Language and embodied action & \hyperref[example:193]{193}--\hyperref[example:206]{206} & \hyperref[symbols:policies]{p.~\pageref*{symbols:policies}}\\
\EndBand
\end{tabularx}}\par}
\subsection*{Choose a research project}\phantomsection\label{projects}
{\small
{\TableStyle{1.44}{5}
\begin{tabularx}{\linewidth}{L*{5}{C{.067\linewidth}}}
\TopBand
\HeadStrut\ColHead{Question} & \multicolumn{5}{c}{\ColHead{Hypotheses in the lessons}}\\
Find hidden shortcuts & \localstudy{H01} & \localstudy{H02} & \localstudy{H03} & \localstudy{H04} & \localstudy{H05}\\
Train for a different reason & \localstudy{H06} & \localstudy{H07} & \localstudy{H08} & \localstudy{H09} & \localstudy{H10}\\
Review concepts and data & \localstudy{H11} & \localstudy{H12} & \localstudy{H13} & \localstudy{H14} & \localstudy{H15}\\
Intervene on internal paths & \localstudy{H16} & \localstudy{H17} & \localstudy{H18} & \localstudy{H19} & \localstudy{H20}\\
Choose a task-specific control & \localstudy{H21} & \localstudy{H22} & \localstudy{H23} & \localstudy{H24} & \localstudy{H25}\\
Measure learning and reliance & \localstudy{H26} & \localstudy{H27} & \localstudy{H28} & \localstudy{H29} & \localstudy{H30}\\
\EndBand
\end{tabularx}}\par}
\remark{Each hypothesis links to a proposed experiment, a comparison group and an outcome that would challenge the explanation. The six groups retain their original research identifiers.}

\clearpage
\section{What can an explanation establish?}\label{intro}\label{lesson:1}
\objective{Separate a claim about a prediction from a claim about correcting it.}
Suppose you must decide whether to accept a bird classifier's suggestion. A display pairs regions on your photograph with matching regions on a reference bird. You spot a mismatch at the beak and reject the label. Have you improved the system? You still have to name the right species. Also, your decision matters only if this photograph reaches you.

\begin{localfigure}\centering
\includegraphics[width=.99\linewidth]{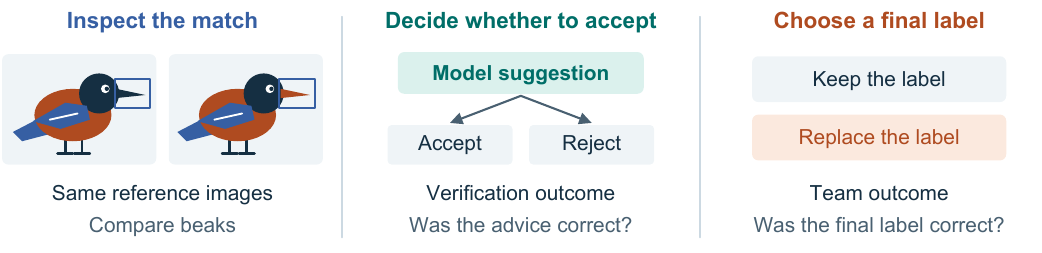}
\caption{One task with two outcomes. Rejecting a wrong label can improve verification even if the final choice is still wrong. The comparison follows the bird study \citep[Tables~2--3]{p2192}. The drawings are schematic.}\label{fig:bird}
\end{localfigure}

In the underlying study, visual correspondences helped participants judge whether a suggestion was correct. In a separate experiment the team handed low-confidence cases to people. Relative to each classifier alone, team accuracy changed by $+0.77$ and $-0.02$ percentage points on the two classifiers \citep[Tables~2 and~3]{p2192}. These comparisons have different denominators. One asks how people evaluate advice. The other counts final labels under a routing policy. Section~\ref{human} returns to this distinction.

The same gap appears during development. Highlighting a background suggests a shortcut, but a learner can find an alternative cue after retraining \citep{lime,p2944,p2225}. A concept bottleneck lets an expert correct an attribute, yet the corrected representation can yield a worse prediction \citep{p2581,p1784}. A fluent rationale may omit the hint that moved a language model's answer \citep{p1878}. In each case the explanation suggests a test. The result of that test determines how far the claim can travel.

\subsection{Three ways to choose a comparison}\label{lesson:1.1}
Start by naming the object of explanation. Guidotti and colleagues distinguish a model, one outcome, a property revealed by inspection and a transparent model built by design \citep{guide}. Next, ask which alternative the reader expected. Miller's treatment of contrast and selectivity makes that alternative part of the question \citep{miller}. Finally, consider whether the decision procedure itself must be inspectable when selecting the model \citep{rudin}. A perfectly reproducible score can still leave a person unsure which action is available.

\begin{localtable}\centering\slim
\caption{How to use earlier reviews. The last column gives a follow-up question for this tutorial.}\label{tab:prior}
{\TableStyle{1.29}{4}
\begin{tabularx}{\linewidth}{P{.211\linewidth}P{.319\linewidth}L}
\TopBand
\HeadStrut\ColHead{Review} & \ColHead{Unit of comparison} & \ColHead{Question to take forward}\\
\RowKey{Black boxes} \citep{guide} & Model, local outcome or behavior & Did the explainers use the same reference and perturbations?\\
\RowKey{Argumentation} \citep{p2550} & Support, attack and acceptability & Does a defensible reason predict what changes the model?\\
\RowKey{Text} \citep{p2427} & Spans, free text and structures across 65 datasets & Did supervision and evaluation inherit the same annotation bias?\\
\RowKey{Evaluation} \citep{p2054} & Tools, metrics and benchmarks & Does a ranking survive a different edit or decision outcome?\\
\RowKey{Robust recourse} \citep{p1775} & Sources of failure in advice & Will the action work after a policy update or competition for a resource?\\
\EndBand
\end{tabularx}}\end{localtable}

Try Table~\ref{tab:prior} on a text classifier. A human rationale can train a span selector and also supply an agreement score \citep{p2427}. If the same instructions shaped both sets of annotations, agreement can rise because the selector learned what annotators like to mark. A separate test would change a decisive fact while preserving the style of the marked span.

\subsection{From dependence to a decision}\label{lesson:1.2}
\textbf{Dependence.} Relative to a specified reference, what information predicts or accounts for the output? \textbf{Intervention.} If we change that information or a route carrying it, what else changes? \textbf{Utility.} Given the actual errors, user capabilities and costs, does the resulting policy improve decisions? Figure~\ref{fig:framework} places each question beside its own control. A formal proof on a bounded input domain and a randomized experiment with people serve different purposes.

\begin{localfigure}\centering
\includegraphics[width=\linewidth]{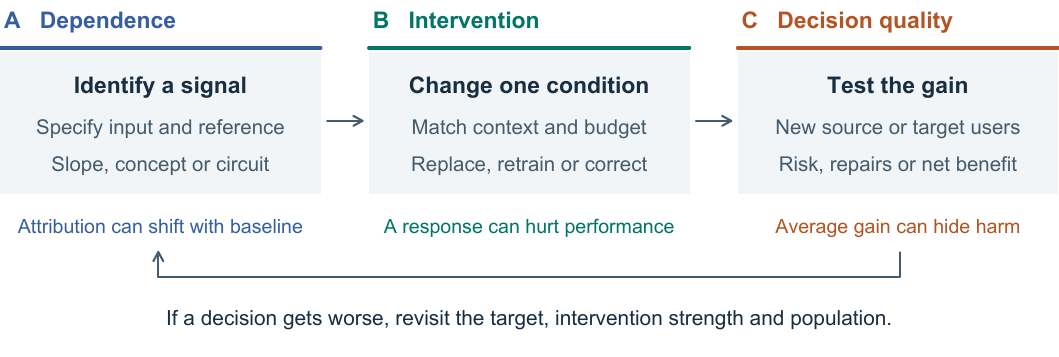}
\caption{Three tests for an explanation. Read across to identify the extra assumption at each step. Trace a failed decision back to the comparison that needs revisiting.}\label{fig:framework}
\end{localfigure}
\checkpoint{A reviewer rejects 12 incorrect suggestions, supplies 7 correct replacements and changes 3 correct answers to errors. No other decision changes. How many additional answers are right?}{Seven repairs minus three new errors leave four extra correct answers. The five remaining rejections changed the wrong label without repairing it. This is a teaching calculation.}

\subsection{How to read a worked case}\label{lesson:1.3}
Start with the question above a diagram. Predict the effect of the proposed change before reading the paragraph below it. Teal case numbers follow the order of the lessons. The small section number returns to the local argument. Each reference points to a paper, followed by the source location in the version consulted. The source package lists both the publication and the version consulted for each case in \texttt{anc/case\_index.csv}.

\lead{Reading the marks.} Arrows indicate sequence, change or an input--output relation. Dashed paths typically show alternatives, omissions or replacements. A letter or color identifies a condition within one diagram. Sizes and positions are schematic unless a scale or measurement is given. A plus or minus sign gives direction. Percentage points measure the absolute difference between percentages. A correlation coefficient is denoted by $r$ and a test's tail probability by $p$.

\lead{Separating a finding from a proposal.} A rust-colored research hypothesis invites a new test. Its cited papers motivate the question. The proposed result has yet to be established. A challenge to its mechanism requires a successful manipulation and adequate precision. A nonsignificant difference alone cannot establish equivalence.

\lead{Running the examples.} Copy any one lab into a fresh Python session. For the simulation, run \runlink{1} and then \runlink{2} in the same session. All inputs are printed with the code. The source package includes two scripts. In the \texttt{anc/} folder, run \mbox{\texttt{python labs.py}} for the five labs and the \hyperref[code:labpair]{final check}, or \mbox{\texttt{python shortcut.py}} for the simulation. Both run offline.

\section{Building and auditing the reading set}\label{design}\label{lesson:2}
\objective{Reconstruct each denominator and decide whether a paper belongs in a count, a methodological comparison or both.}
\subsection{What counts as one observation?}\label{lesson:2.1}
The collection in \texttt{anc/corpus.csv} covers ICML, NeurIPS (formerly NIPS), ICLR, AAAI, IJCAI and the World Conference on Explainable Artificial Intelligence (xAI, 2023--2026). It also retains the distinct IJCAI workshops on explainable artificial intelligence (WXAI, 2017--2020). The snapshot through 15 December 2026 includes some short contributions, position papers, demonstrations and journal presentations. We use the meeting edition for counts and the publisher's year in the bibliography. Selected chapters from xAI 2026 appeared online with a 2027 volume year.

The title and abstract search used English terms and variants including \emph{explainability}, \emph{interpretability}, \emph{saliency}, \emph{recourse} and \emph{mechanistic interpretability}. After merging overlapping years, matching normalized titles reduced 7,342 entries to 7,339. Three matched groups inherited the first record's event and year. Different works can share a title, and renamed versions may survive. The original pools of unscreened results are unavailable. Retrieval recall and shares of all accepted papers cannot be recovered.

Compare the \href{https://neurips.cc/virtual/2023/poster/73908}{NeurIPS 2023 presentation} of Quantus with its \href{https://jmlr.org/papers/v24/22-0142.html}{JMLR article} \citep{p1896}. For the chain-of-thought study, pair its \href{https://neurips.cc/virtual/2024/poster/99347}{NeurIPS 2024 presentation} with its \href{https://openreview.net/forum?id=ydcrP55u2e}{TMLR article} \citep{p1479}. These four links represent two titles. Counting each link as a paper would double both contributions.

\subsection{Matching a meeting record to its publication}\label{lesson:2.2}
Use the event record to retrace collection and the publication to cite the work. For example, an embodied explanation study listed for ICML 2026 has full pagination in PMLR volume 306 \citep{p43}. Some xAI chapters presented that year carry a 2027 volume year. Counting the normalized title once keeps the two dates separate.

Of 707 references, 311 have a DOI, 165 are located through OpenReview and 141 through PMLR article pages. The other 90 link to event or journal pages. For the full list of sources and citing pages, see \texttt{anc/citation\_index.csv} in the source package. Use Table~\ref{tab:annual} to recover yearly totals and Table~\ref{tab:fields} to design matched comparisons.

\subsection{Choosing a field and a method}\label{lesson:2.3}
A method label describes the main explanation question. A field label describes the task or data. A rule scores terms by location, frequency and specificity and retains one primary label on each axis. A reliability paper can propose a new attribution method. The single label enables counting, while the readings allow the same study to inform several questions. A lexical score has no probability interpretation.

For instance, changing parts of a cup-stacking scene to estimate an action response \citep{p43} falls under causal intervention (04). Identifying robot keyframes and intervening on sparse internal features \citep{p267} falls under mechanisms (06). Both belong to robotics and driving. See Section~\ref{mapcases} for all columns.

\begin{localtable}\centering\slim
\caption{Nested sets of titles. Unassigned means that the rule did not resolve a specific method.}\label{tab:sample}
{\TableStyle{1.56}{5}
\begin{tabularx}{\linewidth}{P{.11\linewidth}R{.10\linewidth}R{.122\linewidth}R{.135\linewidth}L}
\TopBand
\HeadStrut\ColHead{Set} & \ColHead{Total} & \ColHead{Assigned} & \ColHead{Unassigned} & \ColHead{Use}\\
\RowKey{Full} & 7,339 & 5,420 & 1,919 & Audit inclusion choices\\
\RowKey{Main} & 3,408 & 3,046 & 362 & Compare fields and years\\
\RowKey{Strict} & 2,060 & 2,060 & 0 & Check sensitivity to ambiguity\\
\EndBand
\end{tabularx}}\end{localtable}

Remove the 3,931 related readings to obtain the main set. Then remove 1,348 flagged entries to obtain the strict set. Flags include an unresolved method, a matched dimension scoring below 3 or a runner-up reaching 86\% of the top score. That last rule can preferentially exclude interdisciplinary work. Strict filtering tests sensitivity and leaves independent relabeling an open task.

\subsection{Examples for each method and the residual categories}\label{mapcases}\label{lesson:2.4}
The same task can illustrate several questions. The table follows the primary method in the original count. Each case link leads to an illustration, interpretation and source locator.
\begin{localtable}\centering\slim
\caption{Two examples per method. Each three-digit number links to the illustrated case in its lesson.}\label{tab:guide}
{\TableStyle{1.36}{3.4}
\begin{tabularx}{\linewidth}{>{\color{TableKey}\bfseries}lP{.228\linewidth}LL}
\TopBand
\HeadStrut\ColHead{ID} & \ColHead{Method} & \ColHead{First comparison} & \ColHead{Second comparison}\\
01 & Input attribution & \CaseEntry{003} Question type and retrieval & \CaseEntry{125} Testing a policy heatmap\\
02 & Training data attribution & \CaseEntry{105} Checking training coverage & \CaseEntry{110} Comparing rankings across scales\\
03 & Counterfactuals and recourse & \CaseEntry{061} Errors in executing a recommendation & \CaseEntry{167} Recourse under changing quotas\\
04 & Causal intervention & \CaseEntry{203} Attribution along a trajectory & \CaseEntry{064} Attention to possible referents\\
05 & Concepts and prototypes & \CaseEntry{033} Sensitivity to a concept & \CaseEntry{043} Scoring a local match\\
06 & Mechanisms and circuits & \CaseEntry{079} Backup computation & \CaseEntry{152} What does an audio neuron detect?\\
07 & Representation probing & \CaseEntry{149} Probing facts about people & \CaseEntry{113} Swapping the image\\
08 & Intrinsic models & \CaseEntry{023} Decomposing a credit score & \CaseEntry{029} Combining rule values\\
09 & Formal explanations & \CaseEntry{173} Minimal sufficient conditions & \CaseEntry{155} Explaining an extra action\\
10 & Post hoc surrogates & \CaseEntry{006} Local translation rules & \CaseEntry{116} Recovering an explanatory subgraph\\
11 & Verbal rationales & \CaseEntry{089} An omitted source of bias & \CaseEntry{200} Linking reasoning to scene evidence\\
12 & Explanation quality & \CaseEntry{016} Randomizing model parameters & \CaseEntry{020} When the mask reveals the object\\
13 & Human interaction & \CaseEntry{186} Experience changes the trade-off & \CaseEntry{144} Calibrating trust\\
14 & Behavioral diagnosis & \CaseEntry{097} Diagnosing background shortcuts & \CaseEntry{139} Reading axle signals in segments\\
\EndBand
\end{tabularx}}\end{localtable}

\lead{Topical, method unassigned.} Corpus record \href{https://icml.cc/virtual/2026/poster/65827}{7} concerns interpretable normalizing flows and record \href{https://icml.cc/virtual/2026/poster/60832}{13} uses visual prototypes for understanding affect. Both address interpretation, but the rule failed to resolve a single method. The second title suggests a useful manual check. Both remain in the main set and leave the strict set.

\lead{Related reading, method unassigned.} Record \href{https://icml.cc/virtual/2026/poster/64610}{3412} evaluates change-point detectors and \href{https://icml.cc/virtual/2026/poster/66339}{3415} studies independence tests. Either tool might support diagnosis, yet the titles alone do not establish an evaluation of explanations. Both stay outside the main set. The four linked numbers here identify records in the corpus.

\lead{General or unclear field.} This residual label belongs on the field axis. Integrated gradients span images, questions and translation \citep[Sec.~6]{p2913}. Quantus evaluates multiple explainers \citep{p1896}. Either work can have a clearly defined method while remaining broadly applicable.

\subsection{Extracting comparable evidence}\label{lesson:2.5}
The 707 references include 699 indexed titles (644 topical, 45 xAI and 10 related readings) and eight additions on foundations, local surrogates, social science, transparent models, language and robotics \citep{guide,lime,miller,rudin,arcuschin26,pona25,haon25,shi26}. Selection favored original methods, controls, counterexamples and limiting results. An accessible controversy is likely to receive more space. The fraction of positive results in these readings cannot estimate their prevalence in the literature.

Record the \emph{target}, \emph{reference}, \emph{outcome} and \emph{sampling unit}. Six backbones tested on the same images share observations. Multiple completions of one question and actions along one robot trajectory are likewise dependent. Retain the original units and compare within a design before comparing across papers. We do not pool heterogeneous effects.

The 206 worked cases draw on 164 papers. Of these cases, 158 cite a location in the paper and 48 rely on the abstract. Several cases may illuminate different ideas in one study. Their frequency carries no statistical weight. This is a guided narrative synthesis with descriptive counts. It lacks preregistration, duplicate independent screening and a study-by-study risk-of-bias assessment.

\subsection{Turning 14 labels into six questions}\label{lesson:2.6}
\begin{localtable}\centering\slim
\caption{Choose a question first. The codes identify the columns of Figure~\ref{fig:heat}. A study can inform several rows.}\label{tab:synthesis}
{\TableStyle{1.58}{4}
\begin{tabularx}{\linewidth}{P{.188\linewidth}P{.183\linewidth}P{.292\linewidth}L}
\TopBand
\HeadStrut\ColHead{Question} & \ColHead{Methods} & \ColHead{Direct check} & \ColHead{Remaining control}\\
\RowKey{Which inputs matter?} & \IdKey{01}Attribution\newline \IdKey{10}surrogates & Score change or held-out local error~\citep{lime,p2913} & Baseline, masking artifacts, dependence\\
\RowKey{Can I inspect the structure?} & \IdKey{05}Concepts\newline \IdKey{08}intrinsic\newline \IdKey{09}formal & Recompute, annotate or prove sufficiency~\citep{p2779,p2792} & Semantics, domain and alternative proofs\\
\RowKey{What is used?} & \IdKey{06}Circuits\newline \IdKey{07}probes\newline \IdKey{11}rationales & Read out, patch a path or edit a step~\citep{p1957,p1878} & Redundancy and collateral damage\\
\RowKey{What can change?} & \IdKey{03}Recourse\newline \IdKey{04}causal & Boundary crossing or outcome under action~\citep{p1968,p2009} & Execution, competition and response\\
\RowKey{Can we fix errors?} & \IdKey{02}Data\newline \IdKey{14}diagnostics & Label yield or paired retraining results~\citep{p2918,p1920} & Audit budget and new errors\\
\RowKey{Does it help?} & \IdKey{12}Quality\newline \IdKey{13}interaction & Randomize, verify or measure joint decisions~\citep{p2873,p2192} & Error rate, skill and handoff policy\\
\EndBand
\end{tabularx}}\end{localtable}
\checkpoint{A training-data ranker finds twice as many incorrect labels in the first 100 reviews. Can we recommend deleting those examples?}{The result justifies a review queue at that budget. Compare correction, deletion and a matched random intervention under the same retraining protocol. Count repaired and newly introduced errors separately.}

\section{Reading the map of explainable AI}\label{landscape}\label{lesson:3}
\objective{Explain a change in prevalence by separating the mix of fields from changes inside them.}
\subsection{Why the leading method changes}\label{lesson:3.1}
Try ranking the methods twice. In the full set the largest named categories are intrinsic models (830/7,339, 11.3\%) and representation probing (789/7,339, 10.8\%). Remove related readings and input attribution takes the lead at 465/3,408 (13.6\%). Intrinsic models now account for 11.7\% and probing for 5.6\%. Of the 789 probing titles, 598 were related readings. A probe can measure the quality of a representation without attempting to explain a particular decision.

Code the field from the primary empirical task and the method from the contribution. Among language studies, a syntax probe belongs in 07, a path test by activation patching in 06 and a test of whether a rationale reflects evidence in 11. For several equally prominent domains, the general label avoids selecting the first dataset mentioned. Field differences can reflect both research priorities and coding decisions.

In Figure~\ref{fig:scope}, stricter screening raises the share of mechanisms from 9.4\% to 11.5\% and human interaction from 5.4\% to 6.2\%. Check the counts in Table~\ref{tab:counts} before interpreting that change. The denominator shrinks and all unresolved labels disappear. A larger share can accompany a smaller reading list.

\begin{localfigure}\centering
\includegraphics[width=.98\linewidth]{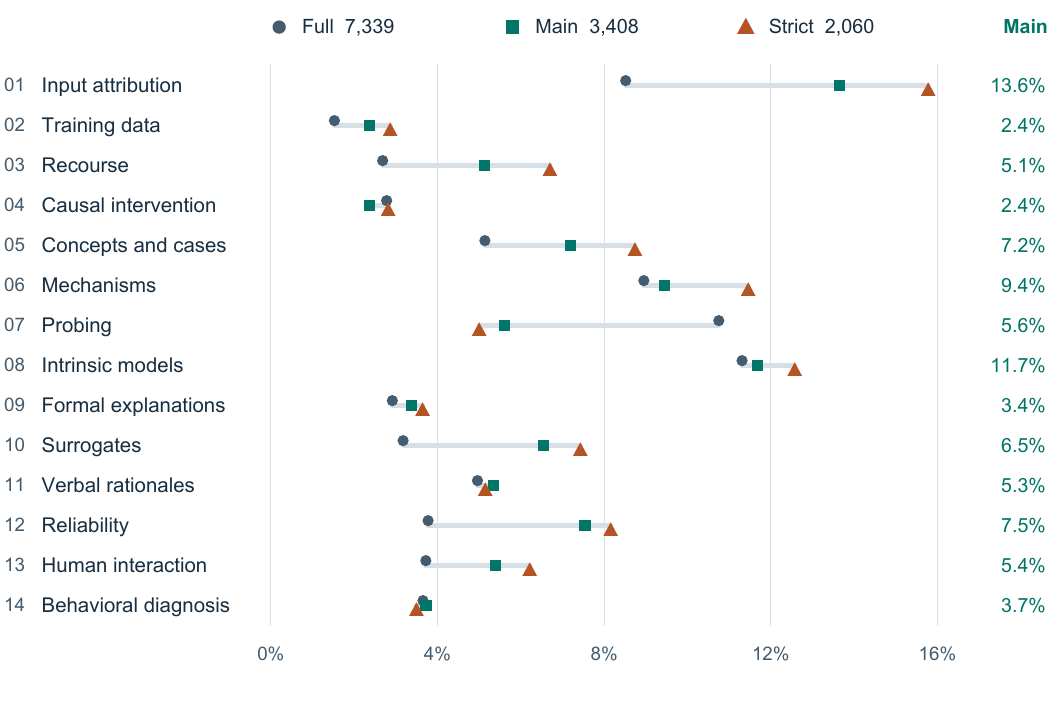}
\caption{Method shares under three inclusion rules. The right edge gives the main estimate. The denominator includes titles with no specific method label. Numbers match Figure~\ref{fig:heat}.}\label{fig:scope}
\end{localfigure}

\begin{localtable}\centering\slim
\caption{Questions behind the method codes in Figures~\ref{fig:scope} and~\ref{fig:heat}. Rows 15 and 16 retain records outside the 14 named methods.}\label{tab:counts}
{\TableStyle{1.48}{3.6}
\begin{tabularx}{\linewidth}{>{\color{TableKey}\bfseries}lP{.278\linewidth}Lr>{\color{accent}\bfseries}rr}
\TopBand
\HeadStrut\ColHead{ID} & \ColHead{Method} & \ColHead{Question} & \ColHead{Full} & \ColHead{Main} & \ColHead{Strict}\\
01 & Input attribution & Which inputs change the score? & 625 & 465 & 325 \\
02 & Training data attribution & Which examples influenced it? & 112 & 81 & 59 \\
03 & Counterfactuals and recourse & Can someone change the outcome? & 197 & 175 & 138 \\
04 & Causal intervention & How does an effect propagate? & 204 & 81 & 58 \\
05 & Concepts and prototypes & Which features or examples match? & 377 & 245 & 180 \\
06 & Mechanisms and circuits & Which components compute it? & 657 & 322 & 236 \\
07 & Representation probing & What is encoded in the state? & 789 & 191 & 103 \\
08 & Intrinsic models & Can we read the rule directly? & 830 & 398 & 259 \\
09 & Formal explanations & What guarantees the conclusion? & 214 & 115 & 75 \\
10 & Post hoc surrogates & Can we reproduce a local output? & 233 & 223 & 153 \\
11 & Verbal rationales & What reason does the model give? & 364 & 182 & 106 \\
12 & Explanation quality & Does the explanation pass a test? & 277 & 257 & 168 \\
13 & Human interaction & Whose decision changes? & 273 & 184 & 128 \\
14 & Behavioral diagnosis & Where does the model fail? & 268 & 127 & 72 \\
15 & Topical unassigned & No specific method assigned & 362 & 362 & 0 \\
16 & Related unassigned & Related, with no specific method & 1,557 & 0 & 0 \\
\arrayrulecolor{TableLine}\hline
\rowcolor{TableHead}
 & \HeadStrut\ColHead{Total} && \ColHead{7,339} & \ColHead{3,408} & \ColHead{2,060}\\
\EndBand
\end{tabularx}}\end{localtable}

\subsection{Reading a row of the field map}\label{lesson:3.2}
\symbols{counts}{Shares, denominators and changes over time}{%
$N_{dm},N_d$ & Titles assigned to both domain $d$ and method $m$, and all titles in domain $d$, including those without a specific method assignment.\\
$s_t,a_t,b_t,p_t$ & In year $t$, language group share, mechanism research rates within the language and remaining groups, and overall mechanism rate.\\
$w_{dt},r_{dt}$ & Share of domain $d$ in year $t$ and mechanism rate within that domain. A difference in proportions times 100 gives percentage points.\\
$p$-value & Under the null hypothesis and specified test model, the probability of a result at least as extreme as the observed one.\\
}

Let $N_{dm}$ count titles with field $d$ and primary method $m$. Let $N_d$ count \emph{all} main-set titles in that field. The number in a cell is $N_{dm}$ and its color encodes $N_{dm}/N_d$. For example, interaction accounts for 31/102 (30.4\%) in finance, business and society and 15/516 (2.9\%) in language. This comparison describes the mix of problems examined. It cannot establish which field has better collaboration tools.

\begin{localfigure}\centering
\includegraphics[width=\linewidth]{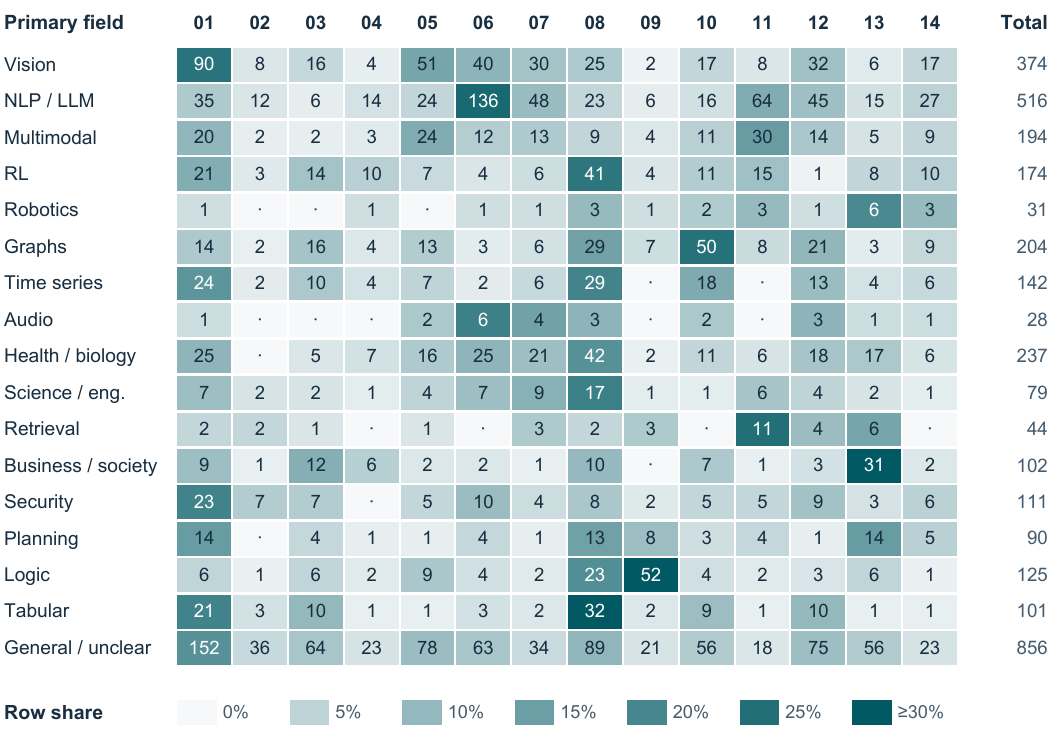}
\smallskip\par
{\footnotesize{\TableStyle{1.31}{4}
\begin{tabularx}{\linewidth}{LLL}
\arrayrulecolor{TableLine}\hline
\IdKey{01}Input attribution & \IdKey{06}Mechanisms and circuits & \IdKey{11}Verbal rationales\\
\IdKey{02}Training data & \IdKey{07}Probing & \IdKey{12}Quality and reliability\\
\IdKey{03}Recourse & \IdKey{08}Intrinsic models & \IdKey{13}Human interaction\\
\IdKey{04}Causal intervention & \IdKey{09}Formal explanations & \IdKey{14}Behavioral diagnosis\\
\IdKey{05}Concepts and examples & \IdKey{10}Surrogates & \\
\EndBand
\end{tabularx}}}
\caption{Methods across fields in the main set. A dot means zero and color saturates at 30\%. Row totals include unassigned methods. The last row collects general or unresolved tasks. See Section~\ref{fieldguide} for the meaning of each field.}\label{fig:heat}
\end{localfigure}

Input attribution accounts for 90/374 (24.1\%) in computer vision (CV), mechanisms for 136/516 (26.4\%) in language and large language models (LLMs), and intrinsic models for 41/174 (23.6\%) in reinforcement learning (RL). Image regions offer spatial controls, a language model may expose activations at each layer, and an RL policy links actions across time. Section~\ref{domains} uses these differences to design tests. The counts alone cannot show why a field adopted a method.

General or unclear tasks account for 856/3,408 (25.1\%). Among the 16 named fields, speech and audio has 28 titles and robotics and driving has 31. Moving a few ambiguous studies can change a ranking. An empty cell is a reason to check retrieval and labels before proposing a research gap.

\subsubsection{Two comparisons per field}\label{fieldguide}\label{lesson:3.2.1}
Before following either link, name the endpoint that would distinguish the two questions. Both cases in a row share a field. Their tests can require different data, interventions or observers.

{\small
{\TableStyle{1.6}{4.6}
\begin{tabularx}{\linewidth}{P{.235\linewidth}lL}
\TopBand
\HeadStrut\ColHead{Field} & \ColHead{Cases} & \ColHead{What the comparison separates}\\
\RowKey{CV} & \hyperref[example:141]{141}, \hyperref[example:142]{142} & A plumage feature can recur across photographs. Can highlighting it help a person detect a wrong label?\\
\RowKey{NLP / LLM} & \hyperref[example:149]{149}, \hyperref[example:150]{150} & What can a probe recover from hidden states, and what does a model report in its answer?\\
\RowKey{Multimodal} & \hyperref[example:113]{113}, \hyperref[example:114]{114} & Detecting a mismatch between image and text differs from grounding a particular answer in a region.\\
\RowKey{RL} & \hyperref[example:125]{125}, \hyperref[example:128]{128} & A frame can explain a current action. A reward decomposition can explain a long-term trade-off.\\
\RowKey{Robotics and driving} & \hyperref[example:153]{153}, \hyperref[example:154]{154} & A cue that drives the policy and an intention that a person must anticipate need separate tests.\\
\RowKey{Graphs and knowledge graphs} & \hyperref[example:116]{116}, \hyperref[example:118]{118} & Match a planted structure, then measure the effect of removing edges on the model output.\\
\RowKey{Time series and sensing} & \hyperref[example:133]{133}, \hyperref[example:135]{135} & Distinguish an important value from the first time a measurement contributes new information.\\
\RowKey{Speech and audio} & \hyperref[example:151]{151}, \hyperref[example:152]{152} & Frames localize information in time. Units localize it within a network.\\
\RowKey{Health and life sciences} & \hyperref[example:143]{143}, \hyperref[example:144]{144} & Editing an attribute may repair a prediction. A user must still decide when to accept the result.\\
\RowKey{Science and engineering} & \hyperref[example:159]{159}, \hyperref[example:160]{160} & A component can represent a physical process. An engineer also needs to locate failure conditions.\\
\RowKey{Recommendation and retrieval} & \hyperref[example:165]{165}, \hyperref[example:166]{166} & A platform, an item recipient and a decision maker have different rights to act on a similar example.\\
\RowKey{Finance, business and society} & \hyperref[example:167]{167}, \hyperref[example:168]{168} & Capacity limits change the value of advice. Human judgments influence who receives an opportunity.\\
\RowKey{Security and privacy} & \hyperref[example:171]{171}, \hyperref[example:172]{172} & After a record removal or concept edit, check whether another pathway retains the information.\\
\RowKey{Planning, agents and games} & \hyperref[example:155]{155}, \hyperref[example:156]{156} & Resource limits can explain a plan step. Several strategic concepts can jointly explain a game score.\\
\RowKey{Logic and reasoning} & \hyperref[example:173]{173}, \hyperref[example:174]{174} & Minimality tests remove premises. Argument analysis locates the claim each piece of evidence supports or attacks.\\
\RowKey{Tabular data} & \hyperref[example:175]{175}, \hyperref[example:176]{176} & Check for redundant conditions on one variable, then decide how to present equally sufficient reasons.\\
\EndBand
\end{tabularx}}\par}

\subsection{How much does language research explain?}\label{lesson:3.3}
\begin{localtable}\centering\slim
\caption{Main-set titles by year. The final column is a field and may overlap any method column.}\label{tab:annual}
{\TableStyle{1.27}{5}
\begin{tabularx}{\linewidth}{>{\color{TableKey}\bfseries}lR{.115\linewidth}NNNN}
\TopBand
\HeadStrut\ColHead{Year} & \ColHead{All} & \ColHead{Attribution} & \ColHead{Mechanisms} & \ColHead{Intrinsic} & \ColHead{NLP / LLM}\\
2016 & 9 & 0 & 0 & 1 & 2 \\
2017 & 39 & 5 & 1 & 8 & 4 \\
2018 & 90 & 6 & 1 & 16 & 7 \\
2019 & 133 & 17 & 5 & 26 & 8 \\
2020 & 178 & 35 & 3 & 27 & 13 \\
2021 & 238 & 44 & 1 & 38 & 26 \\
2022 & 255 & 40 & 1 & 44 & 23 \\
2023 & 397 & 56 & 19 & 37 & 48 \\
2024 & 500 & 68 & 35 & 63 & 70 \\
2025 & 639 & 81 & 93 & 66 & 131 \\
2026 & 930 & 113 & 163 & 72 & 184 \\
\EndBand
\end{tabularx}}\end{localtable}

Mechanism studies rose from 35/500 in 2024 to 163/930 in 2026. The weight of language research rose from 14.0\% to 19.8\%. Could this shift in composition explain the entire rise? Let $s_t$ be the share of language titles in year $t$, and let $a_t$ and $b_t$ be the mechanism rates in language and all other fields respectively. The total rate is $p_t=s_ta_t+(1-s_t)b_t$. Subtract the earlier rate from the later rate. With $\Delta$ denoting that difference and a bar denoting the mean of the two endpoints, we obtain
\begin{equation}
\Delta p=\Delta s(\bar a-\bar b)+\bar s\Delta a+(1-\bar s)\Delta b .
\label{eq:decompose}
\end{equation}
To derive the identity, expand $\Delta(sa)=\bar a\Delta s+\bar s\Delta a$ and apply the same rule to $(1-s)b$. The first term captures reweighting. The remaining terms capture rate changes within each group. Both years enter symmetrically.

\begin{localfigure}\centering
\includegraphics[width=\linewidth]{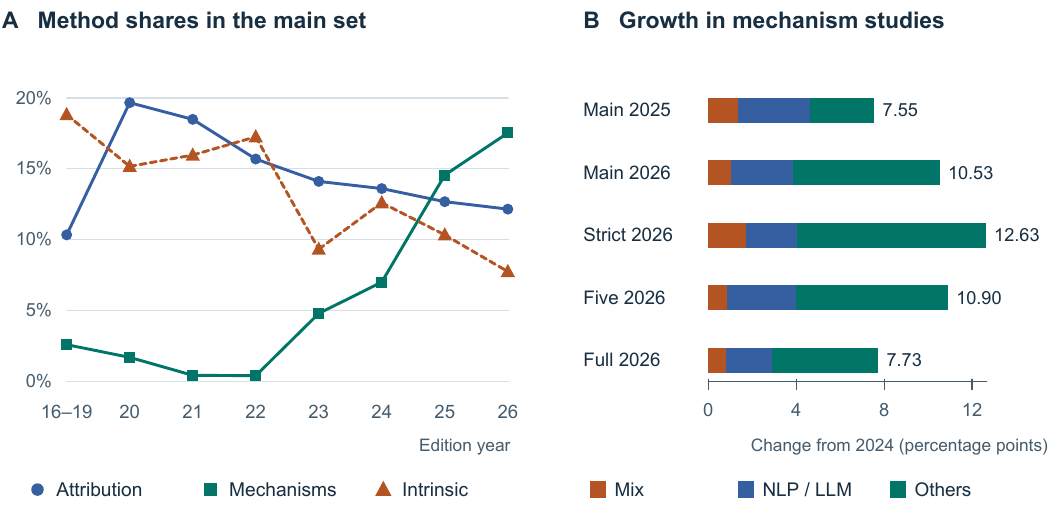}
\caption{Left, main-set shares with 2016--2019 pooled. Right, equation~\eqref{eq:decompose} relative to 2024. The number at the tip is the total change in percentage points. Five restricts the sample to topical records from the five general conferences.}\label{fig:time}
\end{localfigure}

Substitute $13/70$ and $22/430$ in 2024, then $65/184$ and $98/746$ in 2026. Of the 10.53 percentage point rise, reweighting accounts for 1.03 points, change within language for 2.83 and change elsewhere for 6.67. The two within-group components also dominate when 2025 is the endpoint.

Of the 98 mechanism studies outside language in 2026, 25 have a general or unclear field and 10 mention terms such as LLM or language model in the title. These sets may overlap. A protein language model \citep{p875} illustrates how the technique and its application can fall in different fields. The decomposition cannot isolate technology transfer or assign the trend to a particular algorithm.

\subsection{Repeating the calculation across fields}\label{lesson:3.4}
The second group above hides changes in the relative sizes of vision, health, robotics and other fields. Let $w_{dt}$ be field $d$'s weight in year $t$ and $r_{dt}$ its mechanism rate. Since $p_t=\sum_d w_{dt}r_{dt}$, the same product rule gives
\begin{equation}
\Delta p=\underbrace{\sum_d\bar r_d\,\Delta w_d}_{\text{field mix}}+
\underbrace{\sum_d\bar w_d\,\Delta r_d}_{\text{within fields}} .
\label{eq:standard}
\end{equation}
Multiply both terms by 100 for percentage points. A small field can double its rate with little effect on the total because each change carries the average weight of the field.

\begin{localfigure}\centering
\includegraphics[width=\linewidth]{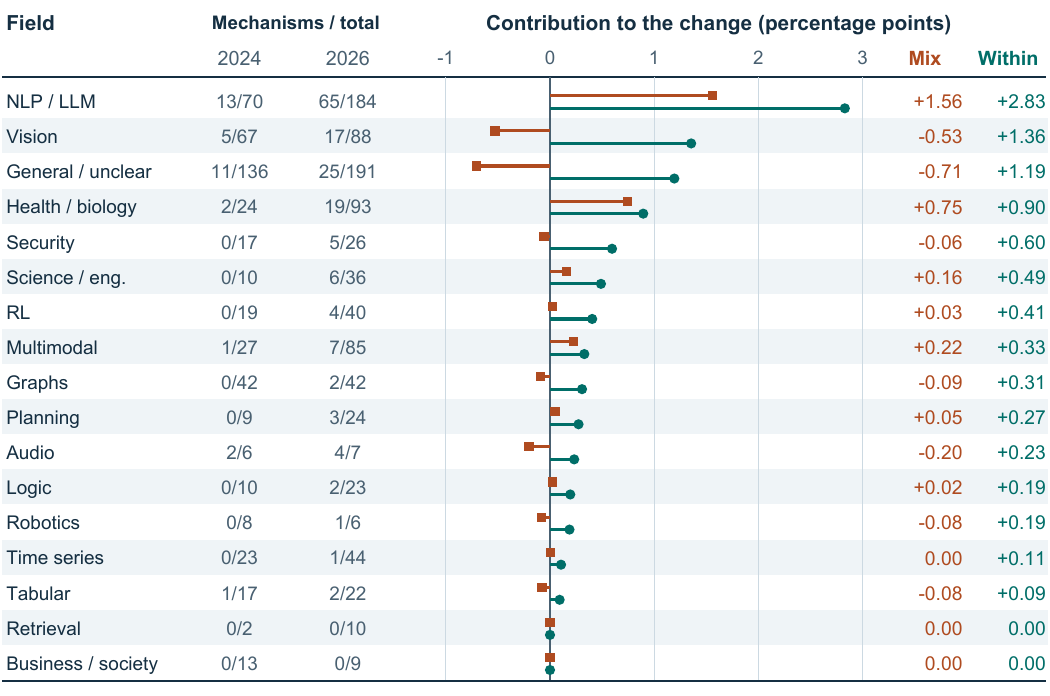}
\caption{Contributions from 2024 to 2026. Squares measure reweighting and circles measure changes within fields. The fractions give mechanisms over total titles. Negative contributions fall left of zero.}\label{fig:strata}
\end{localfigure}

Field mix now contributes 1.04 points and within-field change 9.49. Fifteen of 17 groups have increasing rates. Language contributes 2.83 points within its group. In vision the field shrinks in relative size ($-0.53$ points), while its mechanism share rises from $5/67$ to $17/88$ ($+1.36$ points). Reading just one term would miss the opposing movement.

Dropping the general group and renormalizing yields 1.20 and 10.88 points. Strict screening including that group yields 2.06 and 10.57. Ending in 2025 gives 0.72 and 6.83, yet only eight groups rise. Within-field change dominates more consistently than the number of fields moving together. Audio has only six, three and seven observations in these years. These calculations cannot distinguish a shift in research interests from changes in vocabulary, indexing or automatic labels.
\checkpoint{Freeze both groups' mechanism rates at their two-year means. What rise remains in the two-group calculation?}{Only the mix term survives, about 1.03 percentage points. Compare this with the 17-field result in \lablink{1}.}

\begin{program}{lab1}{Lab 1}{What changed inside each field?}{labs.py}
{A field can contribute more papers because it grew or because its researchers changed topics. Each pair below gives the number of mechanism papers and the total number of papers in one row of Figure~\ref{fig:heat}. The second row is language. Pool the other 16 rows before computing rates for the two-group comparison.}
\begin{verbatim}
from math import isclose

# (mechanism titles, all titles), in field-map row order
counts = {
    2024: [(5,67), (13,70), (1,27), (0,19), (0,8), (0,42),
           (0,23), (2,6), (2,24), (0,10), (0,2), (0,13),
           (0,17), (0,9), (0,10), (1,17), (11,136)],
    2025: [(10,70), (49,131), (4,51), (0,36), (0,6), (1,46),
           (0,29), (0,3), (2,44), (0,15), (0,2), (2,23),
           (4,16), (0,6), (1,14), (0,22), (20,125)],
    2026: [(17,88), (65,184), (7,85), (4,40), (1,6), (2,42),
           (1,44), (4,7), (19,93), (6,36), (0,10), (0,9),
           (5,26), (3,24), (2,23), (2,22), (25,191)]
}

def groups(year, k):
    rows = counts[year]
    cases, totals = zip(*rows)
    M, N = sum(cases), sum(totals)
    if k == 2:
        m, n = rows[1]  # NLP / LLM
        rows = [(m, n), (M - m, N - n)]
    return [(n / N, m / n) for m, n in rows], M / N

def prevalence(start=2024, end=2026):
    for k in (2, 17):
        a, p0 = groups(start, k)
        b, p1 = groups(end, k)
        mix = within = 0.0
        for (w0, r0), (w1, r1) in zip(a, b):
            mix += 50 * (w1 - w0) * (r0 + r1)
            within += 50 * (r1 - r0) * (w0 + w1)
        total = 100 * (p1 - p0)
        assert isclose(mix + within, total, abs_tol=1e-10)
        print(k, f"{mix:.2f} {within:.2f} {total:.2f}")

if __name__ == "__main__":
    prevalence()
\end{verbatim}
\readout{The columns are group count, mix, within and total, with the last three in percentage points. You should get \texttt{2 1.03 9.50 10.53} and \texttt{17 1.04 9.49 10.53}. The factor 50 converts the mean of two proportions to a percentage.}
{Why does the total stay fixed? Pooling can move a change in the relative sizes of two nonlanguage fields into the within-group term. It preserves both years' overall counts. Try \texttt{prevalence(2024, 2025)}. The 17-field split gives $0.72+6.83=7.55$ points. Focus on the share of the increase that remains within fields.}
\end{program}

\section{Attribution depends on the comparison}\label{attribution}\label{lesson:4}
\objective{Compute a local explanation, diagnose disagreement between methods and choose a separate test of faithfulness.}
Suppose two explainers disagree about the same prediction. Before rerunning either, write down what a missing feature means. A local regression fits a neighborhood, a line integral allocates a change between two inputs, and a cooperative game averages increments over subsets \citep{lime,p2913,p2922,p2603}. All three return lists of numbers, even when the quantities they estimate differ.

A single error can prompt several investigations. Which inputs moved the score? Which training examples shaped that response? Which simple rule predicts the model's decisions on similar inputs? Each investigation can produce a ranking. To read the ranking, first identify what varies across comparisons. It might be the input, the training process, or the neighborhood in which a rule is tested.

\subsection*{Notation for the worked examples}\phantomsection\label{notation}
Read symbols in their local setting. A hat marks an estimate and a bar usually marks a mean. In a feature set, $\bar S$ denotes the complement of $S$. A subscript in a model name can identify a version.

\symbols{ops}{Reading equations and comparisons}{%
$\Pr(A\mid B),\mathbb E,\sim$ & Probability of event $A$ given $B$, expectation under a specified distribution, and the relation of following a distribution.\\
$\mathbf 1\{\cdot\},\Delta$ & An indicator equals one if the condition holds and zero otherwise. A difference follows the order of comparison given in the text.\\
$\subseteq,\in,\setminus,\cup,\lvert S\rvert$ & Subset, membership, set difference, union, and size of $S$. The empty set is $\varnothing$. The factorial $p!$ multiplies integers from 1 to $p$, with $0!=1$.\\
$\forall,\exists,\land,\Rightarrow,\ne,\approx$ & For every, there exists, logical conjunction, implication, inequality, and approximate equality.\\
$v^\top u,\|v\|_1,\|v\|_2$ & Inner product of vectors $v,u$, sum of absolute coordinates of $v$, and Euclidean length of $v$. Superscript $\top$ transposes a vector or matrix.\\
$\partial_j,\nabla_x,d/d\epsilon$ & Partial derivative in coordinate $j$, gradient over input $x$, and derivative in scalar weight $\epsilon$. Integrals use $\int$ and sums use $\sum$.\\
$\arg\min,\inf,\max,\log$ & Minimizing argument, greatest lower bound, maximum, and natural logarithm.\\
}

\symbols{features}{Local models, paths and coalitions}{%
$x,X,x_0,f$ & Observed input, random input, path baseline, and target output function. Coordinate $j$ is $x_j$ and its baseline is $x_{0j}$.\\
$z,h_x,Q_x,K_x$ & Interpretable input, mapping back to model input, distribution for sampling a neighborhood, and proximity weight.\\
\rule{0pt}{11.6pt}$\widehat\beta,\lambda$ & Estimated local coefficients and sparsity penalty strength. In training, $\lambda$ weights the explanation loss.\\
$\mathrm{IG}_j,t$ & Integrated gradient for coordinate $j$ and path parameter from zero to one.\\
$F,S,v_x(S),\phi_j$ & Set of all $p$ features, a subset, value given that subset, and mean marginal contribution of feature $j$.\\
}

\subsection{Fitting a neighborhood or integrating a path}\label{read:1}\label{lesson:4.1}
\lead{Start with an input you can edit.} In a bag-of-words representation of a post, mark a present word by one and an omitted word by zero. Let $x$ be the original post, $z$ the interpretable vector, $h_x(z)$ the reconstruction passed to the classifier and $f$ one scalar output. Local interpretable model-agnostic explanations (LIME) fit a simpler function near the example \citep{lime}. One sparse linear version is
\begin{equation}
 \widehat\beta=\arg\min_\beta
 \mathbb{E}_{z\sim Q_x}\!\left[K_x(z)\{f(h_x(z))-\beta^\top z\}^2\right]
 +\lambda\|\beta\|_1 .
 \label{eq:surrogate}
\end{equation}
Draw masks from $Q_x$ and weight each one by proximity $K_x(z)$. The inner product $\beta^\top z$ predicts the score. The sum of absolute coefficients $\|\beta\|_1$ penalizes complexity with strength $\lambda$. The fitted vector $\widehat\beta$ minimizes the weighted mean squared error plus that penalty. Test it on new masks sampled under the same rule.\label{sourcepara:001}

\inlinecase{001}{1}{Local word attribution}%
  {Which highlighted words could identify the newsgroup even if the argument changed?}%
  {Why did a support vector machine assign a post about religion to an atheism group? The authors varied the words near that example. Posting, Host and Re influenced the prediction. These clues in the message header could identify the source group without any understanding of the argument \citep[Fig. 2, Sec. 3.5]{lime}.}%
  {lesson:4.1}

Now suppose two words always appear together. Their coefficients can trade places without changing fitted values. Independent masking can break that tie, but it may also produce implausible text. Report the construction of the neighborhood alongside the coefficients. Even an exact fit leaves the allocation in doubt if the predictors are indistinguishable in that neighborhood.

Ribeiro and colleagues \citep[Figs.~2 and~11]{lime} illustrate two potential shortcuts. Header tokens distinguish newsgroups, and snow distinguishes animal images. In \caseid{001}, try swapping the message header while keeping the argument fixed. In \caseid{002}, preserve the animal while varying the scene. To infer systematic reliance, repeat across posts or animals and check whether these edits introduce artifacts.\label{sourcepara:002}

\inlinecase{002}{2}{A background shortcut}%
  {Does the highlighted region follow the animal or the ground beneath it?}%
  {The researchers deliberately trained a classifier on wolf photos that featured snow. When it called a husky a wolf, the local surrogate highlighted snow around the dog. Checking where the highlighted region falls reveals how a classifier can succeed or fail on evidence outside the animal \citep[Fig. 11]{lime}.}%
  {lesson:4.1}

\lead{Change the question to a difference in scores.} Integrated gradients (IG) start with a baseline $x_0$ and follow a straight line to $x$ \citep{p2913}. At fraction $t$ of the trip, measure the partial derivative $\partial_j f$ in coordinate $j$. Multiply the average slope by the distance traveled in that coordinate,
\begin{equation}
 {\rm IG}_j(x;x_0)=(x_j-x_{0j})
 \int_0^1 \partial_j f(x_0+t(x-x_0))\,dt.
 \label{eq:ig}
\end{equation}
When the composition along the path is absolutely continuous and the chain rule applies almost everywhere, summing these terms integrates the derivative along the path. The result is $f(x)-f(x_0)$. This completeness property fixes the total. It leaves a choice about interactions.\label{sourcepara:003}

\inlinecase{003}{3}{Question type and retrieval}%
  {Which words signal a quantity, and where would the model need to find the actual number?}%
  {On WikiTableQuestions, the model first identifies what kind of answer a question calls for. Integrated gradients often assigned high scores to ``how many'' in questions about quantities. This localizes a cue for recognizing the question type. Retrieving the correct number from the table requires a separate test \citep[Fig. 4, Sec. 6.3]{p2913}.}%
  {lesson:4.1}

\lead{Work the two paths by hand.} Take $f(x)=x_1x_2$ and $x=(1,1)$. From $(0,0)$ the path is $(t,t)$, so each derivative is $t$ and each integral is $1/2$. From $(1,0)$ the path is $(1,t)$. The first coordinate has zero displacement and the second has unit slope. The allocation becomes $(0,1)$. The two baselines have exactly the same score. Their paths distribute the interaction differently. For the role of axioms and distributions over baselines see Lundstrom and colleagues \citep{p2091}.\label{sourcepara:004}

\inlinecase{004}{4}{Attribution to a translated word}%
  {Which input word takes the lead when the target changes from Morgen to und?}%
  {The reference input retained the sentence boundaries and set all other input embeddings to zero. In an English greeting translated into German, morning contributed most to Morgen, while and contributed most to und. Holding the input and baseline fixed isolates the effect of choosing a different output word \citep[Fig. 5, Sec. 6.4]{p2913}.}%
  {lesson:4.1}

\begin{program}{lab2}{Lab 2}{Two baselines with the same score}{labs.py}
{For a straight path from $(a,b)$ to $(c,d)$ each slope is affine in $t$. Its midpoint value equals its average. Which baseline gives all the credit to the first feature at $(1,1)$?}
\begin{verbatim}
from math import isclose

def paths(baseline, x=(1, 1)):
    (a, b), (c, d) = baseline, x
    values = ((c-a)*(b+d)/2, (d-b)*(a+c)/2)
    assert isclose(sum(values), c*d - a*b, abs_tol=1e-12)
    return values

if __name__ == "__main__":
    for base in [(0, 0), (0, 1), (1, 0), (1, 1)]:
        print(base, paths(base))
\end{verbatim}
\readout{The four baselines give $(0.5,0.5)$, $(1,0)$, $(0,1)$ and $(0,0)$ in order.}
{Try \texttt{paths((1, 1), (2, 0.5))}. Contributions of $+0.75$ and $-0.75$ cancel even though both inputs change. Completeness checks the sum alone.}
\end{program}

\subsubsection{Where a local surrogate is reliable}\label{read:111}\label{lesson:4.1.1}

A local explanation needs a population of cases on which it is expected to hold. Instance-specific feature selection can maximize mutual information between selected information and model responses. Yet the pattern of selected positions can itself reveal the label or feature values. Anchor rules instead identify conditions under which a prediction is likely to persist. Testing either procedure on fresh cases helps distinguish a reliable pattern from one tailored to the original examples \citep{p2857,p1425,p2883}.

Neighborhoods influence both reference distributions and regression fits. A local reference distribution can bring out local associations in Shapley values. In LIME, a very narrow neighborhood can make linear regression ill-conditioned, whereas a wide one can straddle several linear regions. For images, the partition into regions that can be masked together also affects the result \citep{p2413,p2154,p2369}. If perturbed samples receive little effective weight, regularization may dominate the fit. Changing the sampling distribution addresses the weight problem. Stratified sampling addresses gaps in coverage \citep{p1864,p1740}.\label{sourcepara:005}

\inlinecase{005}{111}{When masking changes nothing}%
  {What changes when an all-zero patch is masked with zeros?}%
  {A linear image classifier assigned large positive weights to lower-right pixels. In the test image, all pixels in patch five were already zero. Replacing them with zeros changed nothing, and LIME assigned that patch a zero coefficient. The local result depends on how features are replaced \citep[Figure 4 and discussion after Proposition~4]{p2369}.}%
  {lesson:4.1.1}

An anchor changes the test. Instead of replacing a region, fix a short phrase and inspect which additional words need to stay in place for the translation to persist.\label{sourcepara:006}

\inlinecase{006}{112}{Local translation rules}%
  {Which noun must an anchor retain to predict whether ``This'' becomes Esta or Este?}%
  {Compare translations of ``This is the question'' and ``This is the problem.'' The Portuguese demonstrative changes from ``Esta'' to ``Este.'' Both anchor rules retain the English noun alongside ``This is.'' The translated nouns questão and problema have different grammatical genders, explaining why the noun matters \citep[Table 2]{p2883}.}%
  {lesson:4.1.1}

Specifying both a neighborhood and a loss clarifies why a single approximation seldom excels across all neighborhoods. Even small fitting error calls for a separate check on points held out of the fit \citep{p2198,p2437}. An external auditor limited to model queries may need many evaluations to verify consistency in high dimensions. Computing local and global explanations can also face different complexity bounds \citep{p1473,p1426}.

Hierarchical clustering yields explanations at several scales between an individual and the full population. Group methods can mark the region where each explanation applies. When display space limits the number of rules, optimization can select complementary surrogates. Useful reporting includes the fraction of examples covered, agreement within covered regions, and the groups that remain outside them \citep{p2639,p2566,p2285}.

\tryit{H05}%
  {5}%
  {Where to inspect a surrogate}%
  {A surrogate's held-out error near a boundary may expose interactions. Reviewing high-residual neighborhoods should uncover more distinct error rules than reviewing uncertain predictions. \citep{lime,p1460}}%
  {Allocate equal hours by residual, entropy or random selection. Check natural neighborhoods and count rules replicated on new data.}%
  {The gain disappears at matched neighborhood density, implicating undersampling.}

\subsubsection{Gradients, references, and backward propagation}\label{read:105}\label{lesson:4.1.2}

An input gradient measures a local rate of change. DeepLIFT allocates a change in output to the inputs by comparing activations at each layer with reference activations. Under specific conditions, several gradient attributions can be converted into one another or approximate one another. Agreement between them may therefore arise from a shared calculation. Testing whether each recovers a known signal in a linear model provides an initial check before moving to complex networks \citep{p2916,p2882,p2881}.\label{sourcepara:007}

\inlinecase{007}{105}{Contrasting digit classes}%
  {Which strokes of the 8 would you erase for a 3, and which for a 6?}%
  {Starting from a handwritten 8, choose 3 or 6 as the target. Rank pixels by their contribution difference across classes and erase at most one fifth. The DeepLIFT variant separating positive and negative contributions produced larger relative gains for the target, identifying strokes that distinguish the digits \citep[Figure 4 and preceding experiment]{p2916}.}%
  {lesson:4.1.2}

Local connectivity in convolutional networks, together with particular backward rules, can reconstruct parts of an image. An explanation with sharp contours may consequently have little power to distinguish classes. A comparison of modified backward rules found that all tested methods except DeepLIFT could lose information about parameters in later layers \citep{p2852,p2607}. Reconstructing a local linear response also requires its intercept. Two ways to recover information missed by the input gradient are to propagate biases backward through the layers and to retain sensitivities to inputs and neurons jointly \citep{p2740,p2765}.

Uniqueness claims for integrated gradients depend on the function space and additional axioms. In computation, distinguish the path taken from the weights assigned to its segments. Following the data manifold aims to keep intermediate states close to the data distribution. Emphasizing segments where the output changes rapidly addresses saturation \citep{p2091,p1427,p1685}.

Small changes to the input can reorder attributions even when the label stays fixed. Local smoothness of gradients gives conditions for studying this instability \citep{p2813,p2648}. Averaging explanations after adding noise to weights and filtering high frequencies from gradients can both improve some evaluation scores. The former changes the models being averaged, while the latter changes the signal retained. A useful follow-up checks whether either operation removed fine detail that actually distinguishes the classes \citep{p2282,p1449}.\label{sourcepara:008}

\inlinecase{008}{106}{Stable labels, changing explanations}%
  {How much do the two sets of top-ranked pixels overlap when the label stays fixed?}%
  {Researchers added random positive or negative perturbations to 512 correctly classified images. At magnitude 8 the predicted labels stayed fixed, yet for each of three explanation methods the top 1,000 pixels overlapped by less than 30\% on average. Stability of the class tells little about location stability \citep[Authors' version, Figure 3 and discussion]{p2813}.}%
  {lesson:4.1.2}

\subsection{Allocating shared information}\label{read:5}\label{lesson:4.2}
The additive framework of Lundberg and Lee \citep{p2922} connects several explanations to a cooperative game. Let $F$ contain $p$ features. A coalition $S$ is a subset already available before feature $j$ enters. The game $v_x(S)$ assigns that subset a value. The Shapley allocation is
\begin{equation}
 \phi_j(v_x)=\sum_{S\subseteq F\setminus\{j\}}
 \frac{|S|!(p-|S|-1)!}{p!}\big[v_x(S\cup\{j\})-v_x(S)\big].
 \label{eq:shapley}
\end{equation}
Read the bracket as the marginal gain from adding $j$. In a random ordering there are $|S|!$ ways to order the preceding features and $(p-|S|-1)!$ ways to order the remainder, out of $p!$ permutations. Here $|S|$ is the number of members and $!$ means factorial. Thus $\phi_j$ is an average over orders.\label{sourcepara:009}

\inlinecase{009}{5}{Nonadditive scores}%
  {Why does adding cough after fever subtract three points?}%
  {In a fictional scoring rule, neither fever nor cough gives 0 points, either alone gives 5, and both together give 2. Each symptom adds 5 when introduced first and subtracts 3 when introduced second. Averaging over the two possible orders assigns 1 point to each symptom \citep[Fig. 4A]{p2922}.}%
  {lesson:4.2}

Here the sign of a symptom's contribution depends on the order of arrival. A second possibility is redundancy. If an earlier player has already supplied a better answer, a later player's contribution to the team can be zero.\label{sourcepara:010}

\inlinecase{010}{6}{Redundancy and marginal value}%
  {When does the second player add four points to the team score?}%
  {Three players answer 5, 4 and 0 questions correctly. The team bonus equals the best individual score. The second player adds nothing after the first has joined, but adds 4 otherwise. Averaging over all arrival orders awards the second player 2 units despite never holding the team record \citep[Fig. 4B]{p2922}.}%
  {lesson:4.2}

Specifying axioms for the allocation still leaves the game open \citep{p2603}. Let $X$ be a random reference input. A conditional game uses $v_x(S)=\mathbb E[f(X)\mid X_S=x_S]$, preserving information from correlations. A marginal game uses $\mathbb E[f(x_S,X_{\bar S})]$, fixing the observed coordinates and drawing the complementary coordinates $\bar S$ jointly from their unconditional distribution.

\lead{Try two identical columns.} Let $X_1=X_2$ be a fair binary variable, $f(x)=x_1$ and $x=(1,1)$. Fill in the four coalition values before averaging.
\begin{center}\small
{\TableStyle{1.51}{4}
\begin{tabularx}{\linewidth}{P{.227\linewidth}*{6}{M}}
\TopBand
\HeadStrut\ColHead{Game} & \ColHead{$\varnothing$} & \ColHead{$\{1\}$} & \ColHead{$\{2\}$} & \ColHead{$\{1,2\}$} & \ColHead{$\phi_1$} & \ColHead{$\phi_2$}\\
\RowKey{Conditional} & $1/2$ & 1 & 1 & 1 & $1/4$ & $1/4$\\
\RowKey{Marginal} & $1/2$ & 1 & $1/2$ & 1 & $1/2$ & 0\\
\EndBand
\end{tabularx}}
\end{center}
In the conditional game, column two contributes $1/2$ when it arrives first and zero when it arrives second. The model never reads that column. In the marginal game, the query can involve $(1,0)$ or $(0,1)$, both outside the observed support. Conditional completion describes substitutable information, while marginal completion isolates a direct computational dependence in this example. A real intervention also needs a model of how the variables change together. Causal allocation adds structural assumptions \citep{p2613}. The practical question is which allocation serves the intended use \citep{p2599}.\label{sourcepara:011}

\inlinecase{011}{7}{Correlated but unused features}%
  {Which seven variables lose all credit when the reference changes?}%
  {A linear predictor used only 3 of 10 variables in a diabetes dataset. Conditional expectation assigned nonzero credit to the other 7, while a fixed baseline assigned zero. A variable may reveal something about the inputs the model uses even when its own coefficient is zero \citep[Example 3.3, Fig. 1]{p2603}.}%
  {lesson:4.2}

\begin{program}{lab3}{Lab 3}{Can an unused feature receive credit?}{labs.py}
{The two observed pairs have equal mass. The Python index 0 denotes $X_1$ and index 1 denotes $X_2$. In both games the score reads only the first coordinate. Change how the missing coordinates are filled, and average each gain over the two possible orders.}
\begin{verbatim}
from itertools import permutations
from math import isclose

def game(conditional):
    support = [(0, 0), (1, 1)]
    x = (1, 1)

    def value(S):
        if conditional:
            rows = [u for u in support if all(u[i] == x[i] for i in S)]
        else:
            rows = [tuple(x[i] if i in S else u[i] for i in range(2))
                    for u in support]
        return sum(u[0] for u in rows) / len(rows)

    credit = [0.0, 0.0]
    for order in permutations((0, 1)):
        S = set()
        for i in order:
            credit[i] += (value(S | {i}) - value(S)) / 2
            S.add(i)
    assert isclose(sum(credit), value({0, 1}) - value(set()))
    return tuple(credit)

if __name__ == "__main__":
    print("Conditional", game(True))
    print("Marginal", game(False))
\end{verbatim}
\readout{The output is \texttt{Conditional (0.25, 0.25)} and \texttt{Marginal (0.5, 0.0)}. The total credit is $1-1/2$ in either game. With conditional sampling, observing $X_2=1$ alone leaves only $(1,1)$.}
{Add $(0,1)$ and $(1,0)$ to the support with equal weights for all four pairs. The coordinates are now independent. Both rules give $(0.5,0)$, although the prediction function has stayed fixed. This isolates the role of the distribution in the disagreement.}
\end{program}

\subsubsection{Feature absence and population importance}\label{read:107}\label{lesson:4.2.1}

Shapley values are unique for a specified cooperative game. A single predictor permits several definitions of the value obtained when only some features are observed. If missing features are inferred from observed ones, a feature the model never reads can earn credit because it predicts one that the model uses. The meaning of credit thus depends on how missing information is handled and why the attribution is being computed \citep{p2603,p2599}.

Completing inputs under a data distribution reduces implausible combinations. Restricting the order of feature entry according to a causal structure changes which comparisons are allowed in the allocation. The first choice accounts for dependence, while the second requires additional causal knowledge \citep{p2468,p2609}. Deletion tests face a related problem when masked inputs fall outside the training distribution. The response to unfamiliar inputs can contaminate the evaluation itself. Formal results identify conflicts among interpretability, efficiency, and consistency under specific definitions of these properties \citep{p2429,p1930}.

Moving from a single case to a population requires a new quantity of interest. SAGE allocates overall predictive power. Population variable importance estimates bring sampling error and statistical inference into the analysis. Regional estimates preserve variation that would disappear in a population average \citep{p2651,p2585,p1053}.\label{sourcepara:012}

\inlinecase{012}{107}{Removing one feature at a time}%
  {Where does importance concentrate once pixels are evaluated in different combinations?}%
  {For handwritten digits, removing one pixel and retraining barely changed accuracy. This made important regions hard to identify, since neighboring pixels could supply similar information. SAGE evaluated each pixel in different feature combinations, producing a clearer concentration of importance near the center of the image \citep[Figure 1, upper panel and discussion]{p2651}.}%
  {lesson:4.2.1}

A separate choice concerns the order of entry. In an admissions model, crediting department choice first leaves a specific question about any additional information carried by gender.\label{sourcepara:013}

\inlinecase{013}{108}{Ordering causal paths}%
  {After department choice receives credit, which admissions model still assigns credit to gender?}%
  {In simulated university admissions, researchers credited department choice before estimating the additional contribution of gender. A model trained with an unreported referral pathway showed a gender contribution beyond department choice. Both classifiers achieved about 73\% accuracy, concealing a difference in how information reached the decision \citep[Figure 3]{p2609}.}%
  {lesson:4.2.1}

With correlated inputs, conditional permutation can help control false positives. In high dimensions, permuting groups can recover some statistical power. A significant result for a group still leaves the role of each member unresolved \citep{p1915,p1742}.

Three kinds of uncertainty arise here. Comparing rankings across well-performing models measures sensitivity to model choice. Allocating predictive entropy identifies features that influence uncertainty in the prediction. Treating the attributions themselves as random variables allows estimation of their variances and covariances \citep{p1921,p1856,p1857}.

\tryit{H03}%
  {3}%
  {Redundant measurements}%
  {Redundant sensors can trade rank across retraining runs while the loss from permuting the whole group stays stable. \citep{p1915,p1742}}%
  {Raise correlation at fixed signal-to-noise ratio. Compare variance of individual and grouped ranks against random groups of equal size.}%
  {Random groups gain just as much stability, suggesting smoothing.}

\subsubsection{Joint contributions and interactions}\label{read:109}\label{lesson:4.2.2}

The average gain from adding a group can differ sharply from the extra gain that arises only through interaction. In a fully additive model, a group of strong features can have a large joint contribution with zero interaction. Joint Shapley values quantify contributions of groups, whereas the Shapley--Taylor index allocates effects by interaction order \citep{p2219,p2604}.\label{sourcepara:014}

\inlinecase{014}{109}{When words reinforce each other}%
  {How does adding the word ``both'' affect the contribution of ``inspiring''?}%
  {In a film review describing its characters as ``both inspiring and pure joy,'' researchers removed word representations separately and in pairs. The word ``both'' amplified the positive effect of ``inspiring,'' with an interaction of +0.1. A weak sentiment cue can alter the strength of another word \citep[Section 5.1 and Table 1]{p2604}.}%
  {lesson:4.2.2}

A positive interaction can also arise when two downward contributions overlap. In that setting the interaction offsets some of the reduction implied by adding their separate effects.\label{sourcepara:015}

\inlinecase{015}{110}{Overlapping price signals}%
  {How can two negative housing contributions have a positive interaction?}%
  {In a Boston housing random forest, researchers replaced variables with their training means individually and jointly. For below-average predictions, two variables often had negative individual contributions and a positive interaction. Adding their separate effects can count part of the same downward price signal twice \citep[Section 5.1 and Figure 1]{p2604}.}%
  {lesson:4.2.2}

For higher orders, SHAP-IQ uses sampling to estimate interaction measures satisfying a family of axioms. KernelSHAP-IQ relates particular interaction indices to weighted least squares. Shared software and precomputed benchmark games let researchers hold the target index fixed and compare estimation error under a common query budget \citep{p1911,p1420,p1543}.

The cost of exact computation depends on the model and the input distribution. Even with independent features, difficulty remains tied to computing the expectation of the model. Deterministic decomposable Boolean circuits provide tractable cases. Further results give polynomial-time algorithms for models including weighted automata under Markov input distributions \citep{p2531,p2543,p1433}.

Tree ensembles support exact attribution through tree traversals and extensions to higher-order interactions. For graph networks, message passing limits the combinations that need to be searched to a receptive field, though that field can grow rapidly \citep{p2158,p1654,p1128}. Long texts and repeated requests motivate exploiting sparse interactions, training a shared explainer, or choosing queries by leverage scores. A comparison should separate the initial training cost from the cost per request and state which approximation assumptions each method needs \citep{p919,p2215,p1181}.

\subsection{Auditing the evaluation itself}\label{read:8}\label{lesson:4.3}
Consider three uses of the same heatmap. An investigator may ask which inputs determined a prediction, whether nearby inputs deserve similar explanations, or whether a reader can spot errors more accurately after seeing the map. The first two questions require a model and an explicit set of allowed changes. The third also depends on who the readers are, what they have to decide and how costly their mistakes will be.

Deleting a feature changes the target information, the input distribution and sometimes the geometry of the mask. Text deletion can create out-of-distribution inputs \citep{p2429}. Remove and Debias (ROAD) uses neighborhood imputation to reduce leakage from deleted locations \citep{p2088}. When explainer and evaluator share a masking rule, a high score can reflect specialization to that perturbation. Reserve a second edit family for evaluation.

Parameter and label randomization ask whether a map depends on what a model learned \citep{p2873}. First change the learned weights while keeping the input fixed. Check whether the sign of a contribution survives, since taking absolute values can conceal a reversal.\label{sourcepara:016}

\inlinecase{016}{8}{Randomizing model parameters}%
  {How can a bird's outline survive a reset while a pixel reverses its contribution?}%
  {Starting at the output, the authors reset one layer of an image classifier at a time. A bird outline remained recognizable, yet rank correlation between signed attributions quickly fell. Plotting absolute values conceals a crucial change when a location switches from supporting a class to opposing it \citep[Figs. 2 and 3]{p2873}.}%
  {lesson:4.3}

A second control keeps the image fixed but changes the training problem. After refitting on shuffled labels, a familiar shape may still come from the input.\label{sourcepara:017}

\inlinecase{017}{9}{Randomizing training labels}%
  {Which strokes remain visible after the training labels are shuffled?}%
  {After shuffling the labels of handwritten digits and refitting the network, the researchers explained the same image of a zero. Guided backpropagation still marked most strokes as positive. A recognizable ring can reflect the structure of the input even when the training labels carry no consistent meaning \citep[Fig. 5]{p2873}.}%
  {lesson:4.3}

An independent edge detector supplies another control. Any resemblance to its output calls for a test of what the saliency map adds beyond the image contours.\label{sourcepara:018}

\inlinecase{018}{10}{An independent edge detector}%
  {Which outline can be drawn without access to the classifier?}%
  {The authors compared saliency maps from a trained image classifier with edges from an independent detector on the same images. Some maps resembled those edges. Since the detector never saw the class score, the comparison separates visual clarity from evidence about a particular classification \citep[Fig. 1]{p2873}.}%
  {lesson:4.3}

Agreement among evaluation metrics asks a different question, and it can be low even for a single explanation \citep{p2703}. LATEC compared 17 methods, 20 metrics and 7,560 configurations and found unstable rankings under conflicting metrics \citep{p1528}. Several metrics can also share a bias.

Specify permissible inputs, score scale and comparator before training with an explanation. Optimizing one measure can compromise its independence as a test. Section~\ref{training} contrasts regularization with finite input replacements.

\subsubsection{Controls and measurement error in attribution tests}\label{read:177}\label{lesson:4.3.1}

An explainer returning the same constant for every input achieves perfect stability. This counterexample exposes the limits of minimizing sensitivity alone. An alternative compares the change implied by an attribution with the actual model response. Now the distribution of test perturbations matters. Measures of local consistency and sufficiency inherit a similar dependence on the evaluation distribution~\citep{p2772,p2095}.

Suppose an image classifier remains correct when only highly ranked pixels are visible. The selected region contains enough information for that test, yet it may include irrelevant pixels.\label{sourcepara:019}

\inlinecase{019}{177}{Remove features and retrain}%
  {How much accuracy survives when random removal leaves only a tenth of the features?}%
  {Researchers replaced 90\% of image features at random and trained a fresh classifier. With only 10\% retained, accuracy still reached 63.53\%, against a baseline of 76.68\%. To assess an importance ranking, compare the loss from removing its top features with the loss from random removal \citep[Section 4.3.1]{p2754}.}%
  {lesson:4.3.1}

Even the outline of a mask can give away a class. A random ordering establishes a baseline, separate checks of completeness and reliability expose different selection errors, and ROAD reduces information carried by mask shape~\citep{p2754,p2164,p2088}.\label{sourcepara:020}

\inlinecase{020}{178}{When the mask reveals the object}%
  {What clue to the class survives in the shape of the removed region?}%
  {Removing pixels selected by a heatmap can leave a silhouette that reveals the class. The resulting test mixes information lost through removal with information preserved by the mask. Different evaluation procedures produced conflicting rankings. Reducing the influence of mask outlines brought the rankings into closer agreement \citep[Abstract only]{p2088}.}%
  {lesson:4.3.1}

Deletion may take examples outside the training distribution. Retraining an evaluation model for each set of selected features creates another possible source of leakage. TRACE constructs near-optimal deletion sequences to challenge a metric. F-Fidelity asks whether a test recovers a known ordering of explainers~\citep{p1385,p1135}. If the replacement baseline itself can be tuned to the metric, keep baseline selection separate from acceptance testing. Reversing the feature ranking provides another control for the size of an apparent improvement~\citep{p1234,p1256}.

Controlled synthetic data support checks against known structures. OpenXAI and cross-modal benchmarks broaden the comparison~\citep{p2426,p2170,p1886}. Shared software such as Quantus improves access to metrics, yet values from different packages can still disagree. A reproducible account specifies replacement values, grouping of features and aggregation across examples~\citep{p1896,p2054}.

\tryit{H04}%
  {4}%
  {The cost of a masking artifact}%
  {Artificial edges may favor explainers that select high frequencies. Increasing texture should increase rank reversals between black masks and new photographs. \citep{p2429,p2703}}%
  {Match location and area in images of the same object with and without a distractor. Compare rank correlations for masks, inpainting and recapture by texture.}%
  {Ranks still agree on textured images and edge strength explains no differences.}

\subsubsection{What a stability claim covers}\label{read:179}\label{lesson:4.3.2}

Small perturbations may radically alter an explanation while changing the prediction very little. Decision boundary geometry helps account for this effect. The relation between input--saliency alignment and distance to the boundary is clearer for linear models than for nonlinear networks~\citep{p2763,p2751}.

One route to improvement introduces expert annotations of irrelevant dimensions, input gradients or changes in attribution into the training loss~\citep{p2944,p2891,p2775}. A second route establishes a verifiable bound. Examples include the change in removal-based attribution under model or input shifts, the largest possible variation of a gradient explanation within a specified region, and conditions for keeping the ranking of important features stable during training~\citep{p1891,p1971,p1562}.\label{sourcepara:021}

\inlinecase{021}{179}{A misleading corner patch}%
  {Which part of the image draws attention when the classifier reads a seven as a three?}%
  {A gray square tracked the digit label during training and took a random shade at test time. Two explanations highlighted the corner when a 7 was mistaken for a 3. Across the dataset, training accuracy reached 99.6\% while test accuracy fell to 55\%, exposing the shortcut's fragility \citep[Section 3.2, Figure 6]{p2944}.}%
  {lesson:4.3.2}

Stability requires coordinates. If an object shifts across an image, a good explanation may need to travel with it. Even after aligning the maps, excessive smoothing can weaken faithfulness. Analyses of SmoothGrad and probabilistic stability motivate reporting how much smoothing was applied and what predictive detail it cost~\citep{p1852,p1818,p1043}.

Two other uncertainties have different practical consequences. Convergence across repeated samples determines how many model queries an estimate requires. Fidelity when reusing a local explanation at neighboring inputs determines which new cases the explanation can cover~\citep{p2419,p1460}.\label{sourcepara:022}

\inlinecase{022}{180}{Uncertainty in attribution}%
  {What quantity does the interval around a feature's estimated weight describe?}%
  {Sampling repeatedly around one record can move the estimated weight of a feature. The researchers added credible intervals to two local explanation methods and used them to estimate how many more samples were needed. The interval describes uncertainty about a feature's weight, separate from confidence in the class \citep[Abstract only]{p2419}.}%
  {lesson:4.3.2}

\tryit{H02}%
  {2}%
  {Agreement across methods}%
  {Two explainers built around the same gradient or mask can share an error. Agreement across principles should better predict an intervention ranking. \citep{p2882,p2873}}%
  {Match individual accuracy. Compare two gradient methods with a gradient and a natural edit. Check top-five hits on independently captured counterfactuals.}%
  {Both kinds of agreement predict equally well once individual performance is controlled.}

\checkpoint{If the product example starts at $(0,1)$, which coordinate receives the change? Can completeness select one of the three baselines?}{The path is $(t,1)$, so the allocation is $(1,0)$. All three pairs sum to one. A defensible reference comes from the task, such as an attainable state before the action.}

\section{What interpretable models reveal about features, concepts, and prototypes}\label{intrinsic}\label{lesson:5}
\objective{Reconstruct a prediction from a model's visible parts, then identify the additional evidence needed to assign meaning to those parts.}

A model can expose the arithmetic behind a prediction and still leave its meaning open to interpretation. Additive models expose feature scores, concept methods attach names to directions in a hidden layer, and prototype networks show how a local match enters a classifier \citep{p2409,p2856,p2779}. These designs support different inferences. Recomputing a score checks the model's arithmetic. Inferring that a feature carries information about the target requires evidence about the data. Inferring that a reader recognizes the same property in two image patches requires evidence about human judgments. One way to separate these claims is to ask what could change while the observed predictions stayed fixed.

A model that displays the rules, scores or operations it actually executes removes one source of error, the mismatch between a predictor and a separately fitted explanation. Two models that agree on every prediction may still ask for different measurements, expose different components for editing and take different amounts of time to check. The right comparison starts with the task a reader needs to perform.

\symbols{concepts}{Additive scores, concepts and examples}{%
$s,b,g_j,\sigma$ & Additive score, intercept, shape function for feature $j$, and logistic function. Here $d$ counts inputs and $Y$ is the binary outcome.\\
$C,k,\ell,z_\ell,v_{C,\ell}$ & Concept, class, layer, activation, and concept direction. TCAV counts positive directional derivatives of logit $h_k$ as a fraction of class examples $X_k$.\\
$Z(x),p_j,w_{kj}$ & Set of local features, prototype $j$, and its weight for class $k$. The function $\operatorname{sim}$ compares a patch feature with a prototype to compute class score $s_k$.\\
}

\subsection{Identifiability and human judgment in additive models}\label{read:11}\label{lesson:5.1}

A neural additive model fits a separate univariate neural network to each feature and trains all the resulting shape functions jointly \citep{p2409}. For a binary outcome $Y$, write the score and the predicted probability as
\[
 s(x)=b+\sum_{j=1}^{d}g_j(x_j),\qquad
 \widehat{\Pr}(Y=1\mid x)=\sigma\!\left(s(x)\right).
\]
Here $d$ counts the input features, $b$ is an intercept, and $g_j$ gives the score contribution of feature $x_j$. The logistic function $\sigma$ converts the score to a probability. A plot of each $g_j$ completely describes the fitted model on the score scale. To predict the effect of changing one input, subtract the heights at the two values on its curve. This difference also gives the direction of the probability change because $\sigma$ is increasing. Its magnitude on the probability scale depends on the starting score, which involves every other input.\label{sourcepara:023}

\inlinecase{023}{11}{Decomposing a credit score}%
  {Which account features push the two applicants' scores in opposite directions?}%
  {The authors broke down the credit scores of two applicants by feature. A long average account history raised the higher score. Frequent credit use and a heavy installment burden characterized the lower score. Comparing contributions across the two records helps locate the sources of their score difference \citep[Fig. 5]{p2409}.}%
  {lesson:5.1}

Dervovic et al.~\citep{p1749} tested this distinction with a logistic regression and a piecewise linear approximation, each with just two inputs. Participants saw the starting inputs, the output, and a change to one variable. They predicted both the direction and the size of the output change. The analysis covered 36 AI researchers and practitioners from one institution. For judgments of direction, the $95\%$ confidence interval for the advantage of the approximation in the probability of a correct answer was 3 to 16 percentage points. For judgments of magnitude it was 23 to 50 points. Even in two dimensions, anticipating the size of a probability change placed different demands on readers. The experiment assessed prediction of model behavior under a particular display condition. Its results leave open how ordinary users would fare in a consequential decision.

A second difficulty concerns what the observations can tell us about the curves. Agarwal et al.~\citep{p2409} center each term over the training data to prevent a constant from moving freely between a term and the intercept. To see what ambiguity survives, suppose $x_1=x_2$ on every observed input. Replace the two terms by $g_1+h$ and $g_2-h$ for any centered function $h$ that keeps both terms in the model class. The changes cancel at every observation, and both curves remain centered. The data therefore cannot determine the allocation. A milder version arises when many allocations give nearly equal empirical risk. Zhong et al.~\citep{p6109} approximate the set of near-optimal sparse additive models for a fixed feature subset with an ellipsoid. Examining importance and abrupt changes in curve shape across subsets helps determine whether a bend seen in one fit survives alternative fits.\label{sourcepara:024}

\inlinecase{024}{12}{Nonlinear additive terms}%
  {Where does the longitude curve rise sharply, and how does the income curve differ?}%
  {In the California housing data, the contribution of median income was approximately linear where observations were dense. The longitude contribution rose sharply near San Francisco and Los Angeles. An additive model can capture abrupt local changes because each feature contributes through its own learned function \citep[Fig. 6]{p2409}.}%
  {lesson:5.1}

Even within one fit, a large contribution can have a surprising origin. A \emph{suppressor} can have little marginal association with the target yet receive a large weight because it cancels irrelevant variation in other inputs. Clark et al.~\citep{p967} use univariate generative surrogates in PatternGAM to separate target-related signal from suppression. The original curve answers how the fitted model uses the variable. The revised attribution addresses how much target-related information a reader should infer from it.

\subsubsection{Interactions, missing values and monotonicity in additive models}\label{read:139}\label{lesson:5.1.1}

High-dimensional additive models benefit from sharing statistical strength across features while keeping individual terms inspectable. Neural basis models share a small collection of functions across features. NODE-GAM supports differentiable training and an extension to pairwise interactions. Structured sparse additive models restrict which interactions can enter the predictor. The number of curves and interaction plots a reader must review provides one common measure of the burden \citep{p2162,p2222,p1866}.

The same measurement can have a different meaning in a different context. Sparse models for incomplete data can include missingness indicators and their interactions explicitly. Contextual sparse regression lets background features determine which variables enter the model and with what coefficients. A hypernetwork can even generate a linear model for each case. To understand a coefficient, examine both its current value and how the model regenerates it when the context changes \citep{p1507,p1919,p1510}.\label{sourcepara:025}

\inlinecase{025}{139}{Missing data can change other scores}%
  {Which remaining curve changes when the count of accounts in good standing is missing?}%
  {In the FICO example, a missing count of accounts in good standing removes that feature's scoring curve. It also changes the curve for months since the latest delinquency. Comparing both curves reveals why missing information can change how the model scores a field that remains available \citep[Figures 2 and 16]{p1507}.}%
  {lesson:5.1.1}

Two kinds of uncertainty arise here. A Bayesian credible interval describes uncertainty about a curve under a specified probabilistic model. Searching among nearly equivalent sparse models asks whether another set of variables could fit the data about as well. The latter answer depends on the candidate class and the tolerance for predictive loss. Even when all curves are visible, the input domain and component functions can make some explanation queries computationally difficult \citep{p5638,p6109,p943}.

Domain expertise may specify only a direction of change. For a piecewise linear network, mixed-integer programming can search for violations of monotonicity after training. Alternatively, constraints on weights and residual connections can enforce monotonicity by design. Combining activation functions helps avoid the unintended convexity restriction imposed by simple sign constraints with standard rectifiers. A monotonicity claim needs to specify the variable, its range and which other inputs remain fixed \citep{p6774,p6190,p1790}.\label{sourcepara:026}

\inlinecase{026}{140}{Monotonicity and curvature}%
  {On which side of zero does the network still miss the curvature of the cubic?}%
  {The cubic function increases throughout the interval from $-$1 to 1, but switches from concave to convex at zero. A network with nonnegative weights and standard rectified linear activations can fit only convex curves. Increasing its width from 2 to 32 neurons still leaves the wrong curvature on the negative half \citep[Section 3, Figure 1]{p1790}.}%
  {lesson:5.1.1}

\subsubsection{Tree size, path length and measurement cost}\label{read:135}\label{lesson:5.1.2}

Consider three ways to define the best tree. Given a training set, finding the smallest tree that meets a classification requirement can be formulated as a Boolean satisfiability problem. Allowing some errors in exchange for a smaller tree leads to sparse tree optimization, with extensions to handle class imbalance and continuous variables. If the distribution of errors across groups matters, a fairness objective or constraint needs to enter the optimization explicitly. Each formulation can select a different tree on the same data \citep{p2910,p2590,p2815}.

Much of the computation goes into deciding which unexplored branches might still improve the solution. A reference ensemble can supply candidate splits and bounds for search. Branches represents subproblems as an AND--OR graph and prioritizes promising branches. SPLIT spends its exact search budget near the root, exploiting the observation that greedy choices can work well near the leaves. A runtime comparison should identify which solvers certified optimality and which returned a near-optimal tree within the budget \citep{p2257,p849,p899}.

For a reader verifying one prediction, the number of distinct attributes along a path may matter more than its length. Two thresholds on one variable can describe an interval and require only one measurement. Logical dependencies between tests can make some of them redundant. Even when the decision boundary stays fixed, changing the order of questions can change data collection costs and what happens when an answer is missing \citep{p2135,p1757,p890}.\label{sourcepara:027}

\inlinecase{027}{135}{Features along a path}%
  {How many distinct sensor readings does each rule require you to check?}%
  {Two equally large trees for sensor classification reach the same class at leaves covering about 11,500 training records each. One rule tests features 9, 10 and 11. The other checks only whether feature 11 falls within an interval. Counting distinct measurements reveals the saving in verification effort \citep[Figure 1]{p2135}.}%
  {lesson:5.1.2}

A single tree can borrow information from ancestors to shrink noisy leaf estimates. Another route starts with a trained ensemble and seeks a single tree that reproduces its output throughout the feature space. Exact reproduction may demand a large tree, so path lengths still need inspection. Complexity results show that some explanation problems for ensembles remain hard even with restrictions on the size of each base model \citep{p2096,p2580,p936}.\label{sourcepara:028}

\inlinecase{028}{136}{Depth and leaf count}%
  {Which optimization objective gives fewer leaves but a longer average tree depth?}%
  {A single tree reproduced a random forest exactly. Across six datasets, prioritizing depth gave an average of 567 leaves and depth 9.3. Prioritizing leaf count gave 227.1 leaves and depth 11.8. A shorter description of the whole classifier can leave a longer path for an individual decision \citep[Table 2]{p2580}.}%
  {lesson:5.1.2}

\subsubsection{Rule coverage, ordering and manual calculation}\label{read:137}\label{lesson:5.1.3}

A decision list returns the output of its first matching rule. To check a late rule, the reader must also establish why every earlier rule failed. A multi-value rule can combine several allowed values of one attribute, shortening the description and potentially reducing the range of attributes consulted. Alongside the total rule count, record the number of conditions a reader must eliminate on each case \citep{p2917,p2870}.\label{sourcepara:029}

\inlinecase{029}{137}{Combining rule values}%
  {How do two set membership tests replace eight residence and marital status combinations?}%
  {Consider married or divorced residents of California, Texas, Arizona or Oregon. Requiring each condition to name one value means listing eight combinations of residence and marital status. A rule that accepts sets of values captures the same population with two tests joined by AND \citep[Introduction, pp. 1--2]{p2870}.}%
  {lesson:5.1.3}

One approach generates candidate rules and solves a set cover problem to retain a small subset. Another uses a submodular objective for rule selection and treats construction of each rule as feature subset selection. Parameterized complexity results connect minimization across trees, rule sets and lists. A useful account of scalability identifies which parameters drive the cost of search \citep{p2475,p2403,p1644}.

Neural methods also search for discrete rules. One family represents individual rules as neurons and combines them logically. Another uses gradients in a continuous space to update a discrete representation. NeuRules learns thresholds for continuous attributes together with rule composition and execution order. To check what survived the conversion to discrete rules, run the delivered rules on each case and compare their predictions with the reported outputs \citep{p2517,p2423,p1032}.

Flexible Boolean formulas can make one class much easier to explain than the other. In a disjunction, a single satisfied term proves a positive prediction. A negative prediction may require ruling out every term. Bounding term lengths in representations of both the formula and its complement limits the size of explanations available for each class \citep{p1236,p1352}.

FasterRisk offers several competitive sparse scorecards so users can choose among sets of variables. Yet a user study of small logistic regressions found that even skilled participants struggled to reproduce model behavior with all parameters available. A practical comparison can ask intended users to compute scores, assign classes and catch entry errors under the same time limit. Separate accuracy measures reveal which task remains difficult \citep{p2145,p1749}.\label{sourcepara:030}

\inlinecase{030}{138}{From coefficients to risks}%
  {Which starting risk gives the larger percentage-point increase for the same unit change?}%
  {Adding one unit to the same feature, holding other features fixed, raises one person's predicted risk from 10\% to 35.7\% and another's from 25\% to 62.5\%. The coefficient is identical. To translate its effect into a probability change, the reader also needs each person's starting risk \citep[Figure 1]{p1749}.}%
  {lesson:5.1.3}

\subsubsection{The price of an interpretable clustering}\label{read:141}\label{lesson:5.1.4}

Assigning one leaf of a threshold tree to each cluster gives a sequence of questions for routing new points. A natural price of this restriction is the ratio of the constrained clustering cost to the unrestricted cost. Common top-down splitting procedures can incur arbitrarily large penalties. Even the best threshold tree can incur an unavoidable loss in the worst case \citep{p2587}.\label{sourcepara:031}

\inlinecase{031}{141}{Axis-aligned partitions}%
  {Which points change groups when horizontal and vertical cuts replace nearest-center assignment?}%
  {Assigning each point to its nearest center creates five groups with boundaries that can depend on both coordinates. A five-leaf tree splits on one coordinate at a time. A few points switch groups, but the resulting horizontal and vertical cuts give readers a short sequence of tests to check \citep[Figure 1]{p2587}.}%
  {lesson:5.1.4}

The size of that loss depends on the number of clusters and the distance criterion. For $k$ clusters, subsequent work brought approximation bounds close to logarithmic in $k$ for median-based clustering and close to linear for means, with details depending on logarithmic factors and the norm. Low dimension can improve the available upper bounds. A small empirical penalty on one dataset leaves open how the penalty changes with dimension and cluster count \citep{p2361,p2408,p2363}.

If membership is already fixed, ask how many exceptions a small tree needs to reproduce it. If membership can change, the size and accuracy of a tree can help determine cluster boundaries. Spectral graph partitioning offers a common approach to these problems. Evaluation must still separate agreement with existing assignments from the quality of a newly learned partition \citep{p2261,p2048,p1072}.

Experts may specify pairs of points that belong together or apart. Tree search can incorporate these constraints. When axis-aligned cuts describe the boundary poorly, several planes with small integer coefficients can enclose a cluster. Methods that select relevant variables at both the point and cluster level help test whether a typical description also accounts for members near the boundary \citep{p2078,p2264,p1418}.\label{sourcepara:032}

\inlinecase{032}{142}{A boundary between two groups}%
  {Which single attribute separates animals in groups three and four?}%
  {In an animal dataset, the authors restricted each boundary rule to one attribute. To separate groups three and four, the rule sends animals with hair to group three and the rest to group four. This comparison says little about how to assign an animal outside that pair \citep[Section 4.2, example after Table 2]{p2264}.}%
  {lesson:5.1.4}

\subsection{What a concept direction measures}\label{read:13}\label{lesson:5.2}

Hidden features rarely come with meaningful names. Testing with Concept Activation Vectors (TCAV) starts with examples of a concept $C$ and a reference set \citep{p2856}. A linear classifier separates their activations at layer $\ell$ of a trained network. Its normal $v_{C,\ell}$ points toward the concept examples. Write $z_\ell(x)$ for the activation, $h_k$ for the mapping from that layer to the class-$k$ logit, and $X_k$ for the class examples under evaluation. The statistic is
\[
 \mathrm{TCAV}_{C,k,\ell}=
 \frac{1}{|X_k|}\sum_{x\in X_k}
 \mathbf{1}\!\left\{\nabla h_k(z_\ell(x))^\top v_{C,\ell}>0\right\}.
\]
The inner product measures the local rate of change of the logit along the concept direction. The indicator counts a positive derivative as one and any other value as zero. Dividing by $|X_k|$ gives the fraction of positive derivatives. This fraction reaches one even if every derivative is barely positive. It gives neither the share of the prediction attributable to the concept nor the fraction of labels that would change after concept removal.\label{sourcepara:033}

\inlinecase{033}{13}{Sensitivity to a concept}%
  {Which body part ranks first when the network recognizes a dumbbell?}%
  {The researchers collected 30 images per candidate concept and tested the sensitivity of a network identifying dumbbells. Arms ranked first among the concepts examined. Repeated co-occurrence with a body part can make that feature informative to a classifier even though the target object is a piece of equipment \citep[Sec. 4.2.1, Fig. 4]{p2856}.}%
  {lesson:5.2}

Kim et al.~\citep{p2856} superimposed words on pictures of zebras, cabs, and cucumbers, replacing the words at random at different noise rates. Classification performance after removing the text served as a proxy for dependence on the image. Cabs showed strong image dependence across noise levels. For cucumbers the image concept score rose with text noise, tracking the direction of accuracy changes after text removal. A separate study at the two extreme noise levels asked 50 people to infer from saliency maps whether image or text mattered more. Overall accuracy was $52\%$. The first comparison concerns agreement between trends under two measurements. The second measures people's ability to interpret a display. Estimating a benefit of TCAV to readers would require comparable human tasks under both displays.

A direction that separates two sets of activations can also exploit suppression. Pahde et al.~\citep{p1174} show how a classifier can use a nuisance direction to cancel irrelevant variation. Moving along the resulting normal then measures the network's response to that nuisance as well as to the concept. On ISIC2019, bone-age images, and FunnyBirds, the authors constructed pairs with and without a designated concept. Activation differences within pairs provided reference directions. Across 13 convolutional layers of VGG16, pattern vectors had higher cosine similarity to the reference directions, while support vector machines separated the two groups better. The preferred estimator thus depends on whether the goal is separation or alignment with a controlled change. Resampling reference examples tests stability but may preserve a bias shared across samples.\label{sourcepara:034}

\inlinecase{034}{14}{Testing a concept direction}%
  {Which texture loses support when the reference set changes?}%
  {At one network layer, dots earned a high concept score for zebra images. When the authors repeated the analysis with multiple random reference sets, dots failed the significance test, while stripes consistently ranked first. Replication across references exposed how misleading a single high score could be \citep[Sec. 4.2.1, Fig. 4]{p2856}.}%
  {lesson:5.2}

\subsubsection{Coverage of concepts extracted from image patches}\label{read:149}\label{lesson:5.2.1}

Automatic concept discovery involves two distinct judgments. First, decide which image patches belong together. Then ask how much of the original model's behavior those groups account for. ACE looks for visual concepts that are both semantically coherent and relevant to classification. Later work expands the candidate pool with segmentation models. Completeness measures how well one can recover predictions from the selected concept scores alone. A collection of easily named patches can still miss an entire source of evidence \citep{p2780,p1855,p2644}.\label{sourcepara:035}

\inlinecase{035}{149}{Concepts across images}%
  {Which recurring details distinguish a cluster of van patches from random patches?}%
  {The authors divided photographs of police vans into patches and clustered their internal representations. Wheels and police markings appeared among the leading concepts. Showing patches from one cluster alongside random patches from the same image class tests whether people can recognize what those examples have in common \citep[Figures 2 and 3]{p2780}.}%
  {lesson:5.2.1}

Coverage depends on how the concepts are extracted. Nonnegative matrix factorization allows several concepts to describe one region. Constraining groups of convolutional filters during training encourages members of a group to attend to similar regions. A dictionary learning view helps distinguish a missing entry in the vocabulary from an existing entry whose importance the scoring procedure underestimates \citep{p2512,p2567,p1833}.\label{sourcepara:036}

\inlinecase{036}{150}{Concepts shared by classes}%
  {Which shared concept belongs to the animals' surroundings?}%
  {Patches closest to a learned concept revealed that grass texture mattered for squirrels, rabbits and lynxes. Oval heads and round black eyes linked rabbits, squirrels and weasels. A concept shared across animal categories can describe the surroundings just as readily as the animal itself \citep[Figures 2 and 3]{p2644}.}%
  {lesson:5.2.1}

Examples of a concept can form several clusters inside the network, motivating a region that spans multiple clusters. Even with linear separability, nuisance features may tilt the separating boundary away from the direction of interest \citep{p2131,p1174}. Language guidance reduces the demand for annotations. Faster vector estimation reduces the cost of repeated measurements, making comparisons across training stages more practical \citep{p1519,p871}. Screening a large vocabulary introduces two further risks. Confounding can make an irrelevant concept look predictive, and multiple testing can produce chance discoveries even in a well-controlled design \citep{p2440,p2081}.

\subsubsection{Where annotation errors grow}\label{read:151}\label{lesson:5.2.2}

Dermatology illustrates the importance of sampling and annotation granularity. SkinCon provides expert labels for tracing model errors to clinical features. DermaCon-IN adds 5,450 images from 2,993 patients at multiple outpatient clinics in southern India. MICA links concepts to subregions of the image. Before attributing a performance gap across datasets to the model, compare definitions of clinical terms, the regions they designate and the populations represented \citep{p2184,p974,p1703}.\label{sourcepara:037}

\inlinecase{037}{151}{Agreement on attributes}%
  {What kind of agreement does the percentage measure for the skin images?}%
  {A skin image can carry several labels, such as plaque and scale. Two additional dermatologists independently reviewed 956 images using the same interface. Their annotations agreed with the original labels 94\% of the time overall. This statistic measures agreement about attributes and cannot establish diagnostic accuracy \citep[Section 2.3, Figure 2]{p2184}.}%
  {lesson:5.2.2}

One way to reduce labeling cost is to add a post hoc concept layer to an existing network. Other approaches dispense with manual concept annotations for individual examples. Object detectors and segmentation models make it possible to inspect the region corresponding to an automatically proposed concept \citep{p1967,p1961,p1573,p856}. A comparison should count manual annotations and checks of generated concepts separately, then measure localization error.

Experiments with noisy annotations suggest that a few vulnerable concepts can account for much of the loss in performance. Preference optimization aims to reduce sensitivity to incorrect training labels. Uncertainty-based review directs a limited human budget to concepts that appear most at risk \citep{p837,p946}. Information shared unintentionally between concepts, instability under input perturbations and failure to adapt to a new environment call for separate measurements because they call for different repairs \citep{p2037,p2039,p1111}.\label{sourcepara:038}

\inlinecase{038}{152}{Concepts vulnerable to noise}%
  {Which concept errors are easy to miss if you inspect only the average accuracy?}%
  {After adding noise to training annotations, the authors checked accuracy separately for each concept. A few concepts deteriorated much more than the average and accounted for much of the task loss. At test time, ranking predictions by uncertainty helped concentrate review on concepts the model struggled to identify \citep[Abstract only]{p946}.}%
  {lesson:5.2.2}

\subsection{Representative examples and gaps in coverage}\label{read:15}\label{lesson:5.3}

A prototype can summarize a population or serve as a reference that a classifier directly consults. The first use calls for a measure of coverage. The second also requires an account of how retrieval affects the score. MMD-critic \citep{p2947} addresses coverage by selecting prototypes that minimize maximum mean discrepancy, bringing the kernel mean of the selected set close to that of the full sample. For a candidate example, a witness function subtracts its average kernel similarity to the prototypes from its average similarity to the full sample. Large absolute differences, combined with a diversity constraint, identify \emph{criticisms} that expose regions of underrepresentation or overrepresentation. Even a correctly classified member of a common class can reveal such a gap.\label{sourcepara:039}

\inlinecase{039}{15}{Prototypes and unusual examples}%
  {Which handwritten forms are easy to miss if you inspect only the prototypes?}%
  {From images of handwritten postal digits, researchers selected representative examples and then searched for samples poorly covered by those prototypes. Some of the additional examples contained distinctly unusual handwriting. Viewing both groups makes it easier to see which variations a display of typical digits would omit \citep[Sec. 5.1, Fig. 1 right]{p2947}.}%
  {lesson:5.3}

In a pilot study, Kim et al.~\citep{p2947} showed participants groups of images and asked where a new image belonged. With the display count fixed, mean accuracy was $75\%$ for prototypes alone, $87.5\%$ for prototypes with criticisms, and $55\%$ for uniform sampling. Mean time per question rose from 1.04 minutes with prototypes alone to 1.37 minutes with criticisms. Showing gaps in coverage may have clarified category boundaries while increasing the cost of comparison. With four participants, these means give preliminary evidence. The task measured how people inferred categories from examples. Predicting the output of a particular classifier from those examples would require a different test.\label{sourcepara:040}

\inlinecase{040}{16}{Auditing prototype coverage}%
  {Which gaps in coverage concern photography, and which concern the dog's activity or clothing?}%
  {After selecting representative photos for each of two dog breeds, the researchers inspected the images left poorly represented. One breed included monochrome shots and dogs in motion. The other included dogs in clothes. Coverage can depend both on photography and on what the subject is doing \citep[Sec. 5.2, Fig. 2]{p2947}.}%
  {lesson:5.3}

\subsubsection{Choosing what to ask a reviewer}\label{read:153}\label{lesson:5.3.1}

With a budget of five questions, spending the first one on the least certain attribute can waste an opportunity if that attribute barely affects the final decision. In experiments on bird identification and two medical datasets, a strategy combining uncertainty with decision impact outperformed the static strategies tested after five interactions. Other studies show that the order of questions and prior exposure to simulated human corrections during training both affect the benefit \citep{p2012,p1784,p1881}.\label{sourcepara:041}

\inlinecase{041}{153}{The next question depends on the image}%
  {How does the first review question change when the pair of bird species changes?}%
  {When a model confused a fish crow with an American crow, its learned review policy checked bill shape first and wing shape second. For another pair of similar birds, it asked about breast pattern and leg color. The same correction budget can target different evidence for different images \citep[Figure 6]{p1881}.}%
  {lesson:5.3.1}

To compare review strategies at the same level of accuracy, hold the error target fixed and count how many groups of attributes the reviewer must correct.\label{sourcepara:042}

\inlinecase{042}{154}{How many reviews are needed?}%
  {How many rounds of review does uncertainty-first selection save at the same error target?}%
  {Each round let a reviewer correct one group of bird attributes. Halving the classification error required 11 of 28 groups under random selection, compared with 7 when the least certain predictions came first. Holding the error target fixed makes the cost of the review order directly comparable \citep[Section 4.3, Figure 5a]{p1784}.}%
  {lesson:5.3.1}

When attributes depend on one another, checking one may update several estimates. Probabilistic approaches propagate concept uncertainty to the class prediction. Stochastic bottlenecks and energy-based models also capture conditional dependence among attributes or between attributes and classes \citep{p1812,p1548,p1591}. In a scene with a red ball and a blue box, confirming the presence of red leaves the color of the box unresolved. Object-level encodings and relational models make it possible to test whether the system binds each attribute to the right object \citep{p1462,p1033,p1538}.

The cost of review extends across cases. A memory can transfer earlier corrections to similar inputs. A deferral policy can estimate when to consult an expert who may also err. In image retrieval and similar tasks, measure the gain per question, the reach of any mistaken feedback and the performance of users working independently \citep{p1423,p971,p1750}.

\tryit{H11}%
  {11}%
  {Whom to consult}%
  {Ranking concept questions by expected net benefit should beat entropy when experts differ in skill. A useful answer must be reliable and change the decision. \citep{p1784,p971}}%
  {Estimate each expert group's confusion matrix independently. Randomize equal-time correction tasks. Count net repairs per minute and harm from wrong advice.}%
  {Greater skill heterogeneity leaves the policy gap unchanged.}

\subsection{Local retrieval, score contributions, and semantic alignment}\label{read:17}\label{lesson:5.4}

ProtoPNet brings example matching into the classifier \citep{p2779}. Each learned prototype is projected onto a local feature from a training image of its class. Let $Z(x)$ contain the local features of the query image, let $p_j$ denote prototype $j$, and let $w_{kj}$ be its connection weight to class $k$. The class score is
\[
 s_k(x)=\sum_j w_{kj}\max_{z\in Z(x)}\operatorname{sim}(z,p_j).
\]
The maximum similarity locates the best matching patch $z$. Multiplication by the class weight gives the contribution of that match. To explain a preference for class $k$ over a rival, subtract the two scores. The coefficient on a shared match is now the difference of the two weights. Equal weights cancel even when the match is exceptionally strong.\label{sourcepara:043}

\inlinecase{043}{17}{Scoring a local match}%
  {What must multiply the head and wing similarities before they enter the class score?}%
  {In a photograph of a red-bellied woodpecker, two prototypes matched the head and wing most strongly, with similarities of 6.499 and 4.392. Multiplying each similarity by its class weight and summing across prototypes connects visible local matches to the final class score \citep[Sec. 2.4, Fig. 3]{p2779}.}%
  {lesson:5.4}

The predictive effect of this architecture depends on the feature extractor. Chen et al.~\citep{p2779} trained models with and without a prototype layer on the same augmented, cropped CUB-200-2011 bird images. Mean accuracy across three runs was $78.0\%$ with prototypes and $75.1\%$ without for VGG19. The corresponding ResNet-34 values were $79.2\%$ and $82.3\%$. Only the two VGG backbones improved among the six tested. The other differences ranged from $-3.5$ to $-0.3$ percentage points (Figure~\ref{fig:proto}). A single backbone would give a poor basis for estimating the general cost of prototypes. Classification accuracy also leaves open whether a person would recognize the same body part in the two retrieved patches.

\begin{localfigure}\centering
\includegraphics[width=.89\linewidth]{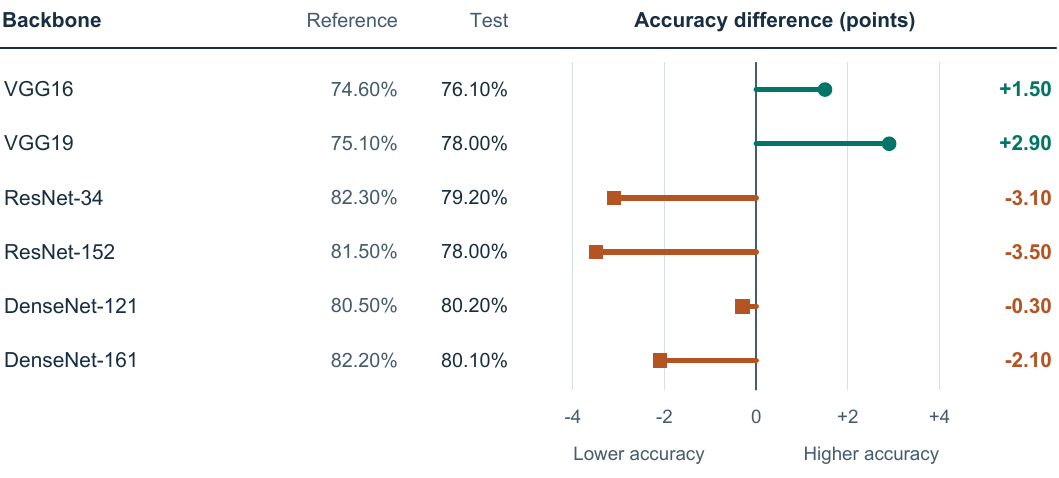}
\caption{Accuracy with and without a prototype layer across six backbones. Differences on the right subtract the baseline classifier's accuracy from ProtoPNet's. Redrawn from three-run means on cropped CUB-200-2011 in Table 1 of Chen et al.~\citep{p2779}. The differences are descriptive, with no significance test across backbones.}\label{fig:proto}
\end{localfigure}

For prototypes shared across classes, Ma et al.~\citep{p1925} found that a single training patch could leave readers unsure whether the match captured a bird's belly texture or its background. ProtoConcepts learns a neighborhood around each prototype in latent space and shows several patches so readers can infer the common property. A narrow neighborhood can collapse to one example, while a wide neighborhood may mix unrelated properties. Agreement between the property that readers infer and the similarity that the model computes still needs independent validation.\label{sourcepara:044}

\inlinecase{044}{18}{A prototype shared across species}%
  {Which two visible properties recur in patches from different bird species?}%
  {For a Baltimore oriole, the researchers displayed several training patches associated with one prototype. Some came from other species, yet they also showed a slender bill and black head. Comparing patches exposes a shared visual feature that can contribute evidence across species boundaries \citep[Sec. 4.1.2, Fig. 3]{p1925}.}%
  {lesson:5.4}

Li et al.~\citep{p1416} learned a reward model from human ratings of activation maps, reselected prototypes, applied reward-weighted updates, and retrained the network. With VGG19 and ten prototypes per class on CUB-200-2011, mean accuracy went from $77.58\%$ initially to $50.41\%$ after prototype updating and $79.60\%$ after retraining. Activation precision, which measures overlap with bird regions, moved from $63.12$ to $82.72$ to $81.62$. Localization improved as classification accuracy fell, then slipped slightly as accuracy recovered. Spatial annotations can establish where the evidence falls. Class comparisons test whether it distinguishes alternatives. Human judgments are needed to establish whether readers can name the property being compared.

\subsubsection{What readers can learn from a displayed prototype}\label{read:155}\label{lesson:5.4.1}

A reference image may be a learned prototype that enters prediction, a past case found by a separate retrieval system or a positive or negative example generated from a latent decision rule. Each origin suggests a different check. Trace the prototype score through the computation, test whether retrieval distance captures the predictor's evidence, or verify that the generated example satisfies the intended rule \citep{p2889,p2849,p2687}.

A probabilistic nearest-neighbor rule can shape a representation so that proximity reflects the classification objective. Promoting diversity among prototypes of one class can extend coverage to different appearances. Showing several images for one prototype lets readers identify recurring parts and reduces the risk of treating an incidental background as the defining property \citep{p2228,p2173,p1925}.\label{sourcepara:045}

\inlinecase{045}{155}{Several matches clarify a prototype}%
  {Which traits connect the oriole to reference patches from other species?}%
  {To identify a Baltimore oriole, the model matched orange and black plumage from its own species and slender bills and black heads from other species. Several patches for one prototype make the shared shape easier to see and help explain why a reference image can come from another species \citep[Figure 3]{p1925}.}%
  {lesson:5.4.1}

The highlighted region may differ from the region that drives the similarity score. Perturbing regions independently tests their agreement. Separating color from other aspects of appearance, or marking the matched part of a historical case, helps test whether readers can identify the basis of similarity \citep{p1692,p1164,p2050}. Background interference, deformed parts and poor prototype selection motivate different comparisons, involving foreground constraints, deformable matching and reselection of prototypes, respectively \citep{p1771,p1508,p1416}.\label{sourcepara:046}

\inlinecase{046}{156}{Separating color and shape}%
  {Which branch can still inspect feather texture after color has been removed?}%
  {A patch of belly feathers carries both color and texture. In a task distinguishing birds with different belly colors, the authors routed grayscale images through one branch and color information through another. The branches complemented each other and let readers examine the evidence from shape and color separately \citep[Abstract only]{p1164}.}%
  {lesson:5.4.1}

\subsubsection{How similarity changes across tasks}\label{read:157}\label{lesson:5.4.2}

A typical graph can represent a class, but whole-graph matching may include many irrelevant edges. Information bottleneck methods narrow the comparison to key subgraphs. When structures rarely recur in a large graph, representative nodes and their neighborhoods can instead supply reusable verbal rules \citep{p2289,p1874,p1002}. References for sequences and spatial events need to retain temporal locality or regional differences. For continuous targets, relative distances to paired prototypes can express a direction of change \citep{p2017,p1275,p1046}.\label{sourcepara:047}

\inlinecase{047}{157}{Geographic prototypes}%
  {How can a reader trace a regional event prototype to an actual historical case?}%
  {For events such as urban accidents, the authors used statistical tests to extract local patterns, grouped them geographically and connected learned prototypes to actual cases. Forecasting remained competitive across four real datasets. Each match gives readers a location where they can inspect a comparable historical pattern \citep[Abstract only]{p1275}.}%
  {lesson:5.4.2}

In reinforcement learning the useful similarity may be whether two situations call for the same action. ProtoX learns this relationship by imitating a policy, allowing visually different states to share an explanation. Another study puts prototypes directly into the policy and measures calibrated trust and task performance in a user experiment. Agreement with the policy and benefit to its users answer separate questions \citep{p2174,p1980}.\label{sourcepara:048}

\inlinecase{048}{158}{Different scenes, the same action}%
  {Why might two different screens match the same policy prototype?}%
  {The authors paired states that occurred close together in time and prompted the same action. They then adjusted similarity using the policy's behavior. The learned prototypes reproduced action choices well, showing how visually different screens can represent a similar decision for the agent \citep[Abstract only]{p2174}.}%
  {lesson:5.4.2}

Board game studies compare neural representations with handcrafted position evaluations to identify departures from existing knowledge. Other game experiments use concepts to correct policy biases and explore benefits to both agent learning and human judgment \citep{p2085,p1506,p1913}. When a sequential task repeatedly requires state annotations, the comparison should include the number of human judgments per trajectory and identify situations where automatic labeling is especially prone to error \citep{p1161}.

\checkpoint{A prototype matches a bird's wing equally strongly for two candidate classes. What determines whether it explains the predicted class?}{Multiply the match score by the difference between the two class weights. Equal weights give zero contribution to the margin. Even a large contribution would still require a separate check that the match represents the wing attribute a reader sees.}

\section{Counterfactuals, formal guarantees, and actionable recourse}\label{recourse}\label{lesson:6}
\objective{Distinguish a proof about the current classifier from a prediction about the outcome of an action. Track which inputs, people, and institutional rules vary in each claim.}

An applicant facing rejection may want to know what made the decision inevitable or what action could lead to acceptance. Both questions invite a counterfactual comparison \citep{p2792,p2608,p3157}. Holding some features fixed can force a classifier to return the same label for every setting of the others. Relaxing a constraint may reveal an input with the desired label. Acting on that finding requires two further links. A causal model specifies how an action changes the applicant's features. An allocation rule specifies how an institution uses scores to distribute opportunities. Even complete access to a classifier can leave both links unknown.

A change to one entry in a record, an action in a simulator, and an intervention on a computational path all answer versions of the same question. What would happen if a condition were different? The evidence needed to check the answer differs. An algorithm that locates a decision boundary establishes what the classifier accepts. Turning its result into advice requires a reason to believe a person can reach the proposed state and obtain the intended outcome.

\symbols{actions}{Counterfactuals and feasible actions}{%
$\mathcal X,x,z,y,T,\mathcal T_x$ & Admissible inputs, original case, candidate, original label, coordinates allowed to change, and family of minimal contrastive explanations.\\
$q_P(S,x), Z\sim P$ & Probability of preserving the decision when a random input $Z$ drawn from $P$ agrees with $x$ on $S$.\\
$w,b,\varepsilon,\sigma,I,\Phi$ & Linear score weights and intercept, execution error, per-coordinate standard deviation, identity matrix, and standard normal cumulative distribution function. $\mathcal N$ denotes a normal distribution.\\
}

\subsection{The duality between sufficient and contrastive explanations}\label{read:19}\label{lesson:6.1}

Let $F$ index the features, $\mathcal X$ be the admissible inputs, and $y=f(x)$ be the prediction for an instance $x$. Ignatiev et al.~\citep{p2792} encode the model and input restrictions as constraints and use abductive reasoning to find feature assignments sufficient to imply the prediction. A subset $S\subseteq F$ is sufficient when
\[
  \forall z\in\mathcal X,\qquad z_S=x_S\ \Longrightarrow\ f(z)=y .
\]
The subscript $S$ selects coordinates. Every admissible $z$ that agrees with $x$ on those coordinates must have the same label. A solver can look for a counterexample by imposing $z_S=x_S$ and $f(z)\ne y$ together. A proof of unsatisfiability excludes every counterexample in the specified domain.

To make the set \emph{inclusion-minimal}, try dropping one constraint at a time and keep each deletion that preserves sufficiency. Once a counterexample blocks a deletion, it remains admissible as other constraints are relaxed. Thus no single remaining feature can be dropped at the end. A \emph{minimum-cardinality} set also has to be at least as short as every other sufficient set. Greedy deletion can miss shorter combinations involving discarded features \citep{p2792}.\label{sourcepara:049}

\inlinecase{049}{19}{Alternative sufficient reasons}%
  {What happens to the predicted class when either integer is fixed and the other varies?}%
  {A classifier takes the integers 3 and 2 and returns class 1. Fixing the first input at 3 guarantees the result for any integer in the second position. Fixing the second at 2 also suffices. Both reasons are minimal, yet each requires knowing a different input \citep[Example 1]{p2792}.}%
  {lesson:6.1}

Now let $T$ contain the features allowed to change. The corresponding test for a possible change of prediction is
\[
  \exists z\in\mathcal X,\qquad z_{F\setminus T}=x_{F\setminus T}
  \quad\land\quad f(z)\ne y .
\]
The existential quantifier requires just one input satisfying both conditions. It must agree with $x$ outside $T$ and receive a different label. An inclusion-minimal such $T$ is a contrastive explanation.

Let $\mathcal T_x$ collect all these contrastive explanations. The hitting-set relation of Ignatiev et al.~\citep{p2770} follows in two steps. If $S$ misses some $T\in\mathcal T_x$, the change allowed by $T$ leaves $S$ fixed and disproves sufficiency. Conversely, every counterexample to sufficiency changes only coordinates outside $S$. Shrinking those coordinates to a minimal set that still permits a flip gives a contrastive explanation disjoint from $S$. Minimal sufficient sets are therefore exactly the minimal sets that intersect every member of $\mathcal T_x$. Both queries must use the same domain. Adding immutability constraints only when looking for actions changes the family of witnesses.\label{sourcepara:050}

\inlinecase{050}{20}{A guarantee inside a region}%
  {What must happen to all 20 editable pixels before the label changes?}%
  {For a binary image of a handwritten 5, only 20 designated pixels could change. Exhaustive enumeration showed that any black pixel in that region preserved the prediction. Turning all 20 white changed it to 6. The guarantee depends on holding every pixel outside the region fixed \citep[Fig. 1 and accompanying experiment]{p2770}.}%
  {lesson:6.1}

Even the globally shortest reasons can tie. Audemard et al.~\citep{p2330} construct a single tree with many equally short sufficient reasons. For forests they study minimal conditions that keep a fixed majority of trees voting for the decision. This is stronger than preserving the forest vote, since different trees can supply the majority under different completions. On 250 COMPAS instances, minimizing the number of features gave 6.0 tied majority reasons per instance on average. Weighting feature names by word frequency gave 2.4 tied optima. Enumeration finished within the time limit on every instance under both criteria \citep{p2330}. A preference function can narrow the choice. Whether name frequency captures a particular reader's familiarity with the features remains a behavioral question.

\subsubsection{Quantifiers, domains and computational cost of formal guarantees}\label{read:185}\label{lesson:6.1.1}

A sufficient explanation fixes selected features and requires the original prediction to hold for every admissible assignment to the others. A contrastive search asks which changes can enable a different outcome. Hitting-set duality links the two questions. Yet for a given representation, enumerating the shortest necessary reasons can have a very different complexity from finding a shortest sufficient reason~\citep{p2770,p2283}.

Two senses of brevity matter. In an inclusion-minimal reason, deleting any remaining condition breaks the guarantee. A minimum-cardinality reason also has the fewest conditions among all feasible alternatives. Linear classifiers admit enumeration of prime implicant explanations with polynomial delay.\label{sourcepara:051}

\inlinecase{051}{185}{Enumerating sufficient conditions}%
  {What happens to the guarantee if one condition is removed from a minimal set?}%
  {For a naive Bayes decision, the researchers sought feature values that jointly guarantee the result and lose that guarantee if any one is dropped. Finding one such set takes linear time times a logarithmic factor. Enumerating every set can still be expensive because many combinations can qualify \citep[Abstract only]{p2621}.}%
  {lesson:6.1.1}

Monotone classifiers allow efficient generation of an individual formal explanation. Random forests can be handled with Boolean satisfiability solvers~\citep{p2621,p2349,p2568}. Finding a minimum-cardinality explanation for a monotone neural network requires closer attention to conditions on its activation functions~\citep{p2055}.\label{sourcepara:052}

\inlinecase{052}{186}{Verifying a forest vote}%
  {Could individual trees change their votes while the forest still guarantees the same decision?}%
  {The researchers encoded the votes of individual trees as logical constraints. A solver then searched for conditions that would guarantee the forest's collective decision for a record. Despite the difficulty of worst-case instances, the method found exact explanations for random forests of commonly encountered sizes \citep[Abstract only]{p2568}.}%
  {lesson:6.1.1}

A universal claim ranges over a specified domain. Background knowledge can exclude meaningless counterexamples, and widening feature ranges reveals which variations the guarantee tolerates. For boosted regression trees the result can be an interval of possible outputs under given conditions~\citep{p1992,p1663,p2057}. Maximizing coverage of reference examples in a random forest changes the selection objective. Relaxing computational requirements for probabilistic sufficiency in linear models requires specifying the strength of the resulting guarantee~\citep{p1769,p1306}.

When explanations are numerous, one can aggregate abductive explanations into importance scores, check sufficiency in a simplified network and refine it iteratively, or train a model to emit compact sufficient subsets. These strategies change respectively what the reader receives, how verification proceeds and when explanations are produced~\citep{p1653,p865,p1130}.

\subsection{Distributional sufficiency and individual counterfactuals}\label{read:21}\label{lesson:6.2}

Shorter explanations are also possible if we accept exceptions. Wang et al.~\citep{p2570} measure how often the decision persists when only some features are known using the same-decision probability
\[
  q_P(S,x)=\Pr_{Z\sim P}\{f(Z)=f(x)\mid Z_S=x_S\}
\]
Here $Z$ comes from a reference distribution $P$. The condition to the right of the bar fixes the observed coordinates, and the event on the left compares predictions. The authors lower-bound this probability using the conditional expected prediction score and search for explanations with probabilistic circuits. On Adult reduced to 11 features, exhaustive search gave logical explanations averaging 4.30 features. Restricting probabilistic explanations to two features gave a mean same-decision probability of $0.95$ with standard deviation $0.08$ \citep{p2570}. Individual guarantees vary around that mean. Even probability one allows a logical counterexample if a legal completion has zero conditional probability.\label{sourcepara:053}

\inlinecase{053}{21}{Probabilistic sufficiency}%
  {Which pixels stay fixed when testing how often the digit label persists?}%
  {To distinguish 3 from 5, researchers fixed 10 pixels per image and sampled the remaining pixels from a learned distribution. Across 50 test images, the mean probability of retaining the prediction was about 99\%. Rare completions can still change the label, even with such high agreement \citep[Fig. 1 and Table 1]{p2570}.}%
  {lesson:6.2}

This probability concerns cases that resemble the applicant on selected features. An action question concerns the same person before and after intervention. Karimi et al.~\citep{p2608} construct two structural causal models with identical observational and interventional distributions. For a person observed at $(1,0,0)$, setting the first variable to zero yields $(0,0,0)$ in one model and $(0,0,K)$ in the other, where $K$ bounds the exogenous variable in the construction. The models pair factual and counterfactual states differently. Even exact knowledge of population frequencies after intervention leaves this pairing unresolved.

Assuming a known causal graph and no unobserved common causes, Karimi et al.~\citep{p2608} consider Bayesian averaging over unknown structural functions under additive Gaussian noise and estimation of average responses in similar subgroups. The first retains an individual counterfactual target. The second changes the target to a subgroup response. In a seven-variable semi-synthetic lending experiment with a fixed logistic classifier, actions based on linear structural point estimates were valid in $19\%$ of cases, compared with $100\%$ for the individual Gaussian process method. Mean costs normalized by feature ranges were $15.4\%$ and $18.0\%$, respectively. With a random forest the corresponding validity rates were $94\%$ and $100\%$ \citep{p2608}. The experiment used known generating equations to check whether actions changed predictions. The results reflect both structural estimation error and the decision boundary. Actual loan approval involves additional decisions.\label{sourcepara:054}

\inlinecase{054}{22}{Individual and subgroup recourse}%
  {How far apart are the two success rates when the generating equations are known?}%
  {Using the true generating equations of a semi-synthetic loan dataset, the authors compared recommendations for individuals and comparable subgroups. With logistic regression, individual counterfactual recommendations succeeded in 100\% of cases and subgroup interventions in 93\%. Even a known causal mechanism leaves room for individual differences \citep[Sec. 7, Fig. 2b and Table 2]{p2608}.}%
  {lesson:6.2}

\subsubsection{Choosing the outcome that matters to the user}\label{read:121}\label{lesson:6.2.1}

After a misclassification, a user may want to know which absent features could change the outcome or which present features would suffice to preserve it. Pertinent negatives in contrastive explanations focus on feature presence and absence. Decision-tree counterfactuals trace alternative rule paths \citep{p2865,p2802}. Cognitive research highlights how experience and task influence the comparison people choose. The nearest point under a mathematical distance may also have little support from neighboring members of its proposed class \citep{p2834,p2848}.\label{sourcepara:055}

\inlinecase{055}{121}{Evidence from a missing stroke}%
  {Which absent stroke keeps the handwritten 4 from becoming a 9?}%
  {A handwritten digit receives the label 4. Searching for a missing stroke that would change the label reveals a horizontal bar at the top. Adding it produces a 9. The absence of a stroke can thus explain why the original image escaped a neighboring class \citep[Figure 2, row 4]{p2865}.}%
  {lesson:6.2.1}

A student who succeeded may want to know whether spending less time would have preserved that success. A \emph{semifactual} describes an alternative with the same outcome and can establish how much variation the decision tolerates. Image generation, gain maximization, and prioritized formal queries provide ways to construct, select, and solve for such alternatives \citep{p2530,p1923,p1257}. In a study of favorable approval decisions, participants preferred semifactual explanations in that setting \citep{p1923}. People trying to reverse an error may have different preferences.

Reducing uncertainty is a third goal. CLUE searches latent space for nearby inputs with lower predictive uncertainty. Follow-up work asks whether several candidates repeat one underlying reason and whether explanations can be shared across cases \citep{p2449,p2245}. A complementary test asks users to infer the model's confidence from the explanation \citep{p1995}. The predicted class can stay fixed while the explanation improves understanding of the model's confidence.\label{sourcepara:056}

\inlinecase{056}{122}{Reducing predictive uncertainty}%
  {Which edit repairs the lower part of the digit without adding scattered marks?}%
  {For an ambiguous handwritten digit, changing individual pixels in sensitive directions reduced the model's uncertainty but produced noisy marks. Searching the latent space of a generative model instead repaired the lower part of the digit. An increase in confidence alone need not make an edit intelligible \citep[Figure 3]{p2449}.}%
  {lesson:6.2.1}

\subsubsection{Generating feasible counterfactuals}\label{read:123}\label{lesson:6.2.2}

Known tree splits turn the search into a problem over path constraints. Oblique trees and ensembles admit exact methods that exploit their respective structures. Approximate methods trade solution quality for faster queries \citep{p2480,p2364,p2260,p2045}. When comparing methods, check what access they had to model internals and whether each candidate was evaluated on the original predictor. A candidate that succeeds on a smooth surrogate may fail a discrete split in the original tree.

When some groups have difficulty crossing a boundary, designers can account for opportunities to act during training. Work on learning with recourse constraints extends to individual trees, forests, and gradient-boosted trees \citep{p2404,p1422,p1017}. A different approach starts with an existing classifier and searches for candidates robust to changes in tree models or uncertainty about the distribution \citep{p2110,p256}. Training with recourse changes the classifier being explained. Robust search changes the criterion for selecting a candidate. Comparing these interventions separately makes their effects easier to interpret.

With query access alone, BayCon combines probabilistic sampling and Bayesian optimization. Sum-product networks can constrain candidate likelihood, while conditional generators can produce several alternatives at once \citep{p2315,p1138,p976}. Generative robust recourse, generative flow networks that edit features step by step, and class-structured latent models shift computational work to a sampler, a sequence of actions, or representation learning \citep{p1137,p243,p583}. If many users share one system, both initial training cost and per-query latency matter.

A plausible endpoint may be inaccessible in the proposed order. DACE accounts for the empirical distribution in its distance measure. OrdCE optimizes the order of actions. Temporal constraints can enforce prerequisites \citep{p2716,p2532,p1274}. For example, a student can take an introductory course before an advanced course even when the reverse sequence is unavailable. In knowledge tracing, KTCF uses relations among knowledge components to constrain executable learning recommendations \citep{p725}.\label{sourcepara:057}

\inlinecase{057}{123}{Ordering recourse actions}%
  {Which action should come first to reduce the extra income the applicant must secure?}%
  {In a simulated loan model, gaining job skills can raise income, while a pay increase leaves skills unchanged. The recommendation calls for both changes. Starting with skills reduces the extra income the applicant must secure afterward. Identical target values can imply different effort depending on action order \citep[Authors' version, Figure 1 and Table 1]{p2532}.}%
  {lesson:6.2.2}

To judge the endpoint itself, compare the distance from the original record with the density of examples near the proposed record. These criteria can rank the same edits differently.\label{sourcepara:058}

\inlinecase{058}{124}{Proximity and typicality}%
  {How crowded is the target neighborhood around the nearest proposed credit record?}%
  {Researchers varied search weights on credit data and measured both distance from the applicant and how unusual the proposed record was among nearby cases. The measures traded off. A small edit can place an applicant in a sparsely populated region of the target class \citep[Section 5.3 and Figure 3]{p2716}.}%
  {lesson:6.2.2}

\tryit{H29}%
  {29}%
  {Overload under time pressure}%
  {More options can cover diverse constraints but increase search effort. Under time pressure completion may rise then fall even as satisfaction increases. \citep{p821,p1773}}%
  {Show one, three or six feasible course schedules at random while preserving the best plan and minimum cost. Measure completion, cost and satisfaction under two deadlines.}%
  {Completion rises monotonically or time pressure has no moderating effect.}

\subsubsection{Preserving meaning in image and text edits}\label{read:129}\label{lesson:6.2.3}

Visual counterfactuals often help a reader locate differences between classes. Early work studied discriminative regions and natural image edits. Later approaches use model inversion, diffusion, and conditional flow matching to generate plausible alternatives \citep{p2741,p2724,p2380,p2137}. Restricting editable regions controls where change occurs. Conditional flows constrain the generation process. Paths in perceptual space change how edit distance is measured \citep{p1190,p1016,p473}.\label{sourcepara:059}

\inlinecase{059}{129}{A contrast between warblers}%
  {Which marking would make the warbler look more like the alternative species?}%
  {Two warbler species look similar. The paper illustrates how adding a missing dark breast patch could raise the score of the alternative species while leaving other features fixed. Specifying the change and the comparison species explains more than pointing to the breast as an important region \citep[Section 1.1 and Figure 1]{p2724}.}%
  {lesson:6.2.3}

For diagnosing classification errors, adding or removing a named concept can suggest a direct check. Concept counterfactuals and stepwise semantic edits reveal when the classifier changes its decision as an attribute varies \citep{p2106,p1092}. In a comparison with algorithmic edits, people sometimes made larger changes with a clear semantic interpretation, bringing the image closer to a typical member of the target class \citep{p1659}. This observation helps explain why minimizing pixel distance can disagree with human preferences.

A single word substitution can alter an entity, tone, and factual relation at once. Search-based text edits and knowledge-graph explanations encode semantic constraints in different ways \citep{p1643,p2056}. In visual question answering, changing the image evidence and checking whether the answer follows the change can test the basis of a verbal reason \citep{p29}. A useful control paraphrases the wording while preserving the facts. Sensitivity to the paraphrase would weaken an interpretation based on semantic understanding alone.\label{sourcepara:060}

\inlinecase{060}{130}{Naturalness after rewriting}%
  {Which review version scored higher for naturalness, and was the difference significant?}%
  {Three people rated each text in 50 pairs of film reviews and counterfactual rewrites. On a five-point naturalness scale, originals averaged 3.66 and rewrites 3.33. The difference was statistically nonsignificant. The ratings assess plausible review style and leave preservation of other details untested \citep[Authors' version, Section 4.6]{p1643}.}%
  {lesson:6.2.3}

\subsection{Execution error and the target of improvement}\label{read:23}\label{lesson:6.3}

Even a well-modeled action may be carried out imprecisely. PROBE \citep{p1968} lets users specify a tolerable failure rate and penalizes excess risk when optimizing action cost. Consider a linear score $g(z)=w^\top z+b$ with threshold zero, nonzero normal $w$, and intercept $b$. Let execution error around the recommended state $z$ follow $\varepsilon\sim\mathcal N(0,\sigma^2 I)$, with $\sigma>0$. The identity matrix $I$ gives independent errors with the same standard deviation. Projecting the error onto $w$ gives a standard deviation of $\sigma\|w\|_2$, where $\|w\|_2$ is the Euclidean length of $w$. The failure probability is
\[
 \Pr\{g(z+\varepsilon)<0\}
 =\Phi\!\left(-\frac{g(z)}{\sigma\|w\|_2}\right),
\]
where $\Phi$ is the standard normal cumulative distribution function. A plan that reaches the boundary exactly fails half the time under this noise model. For a nonlinear score, replacing $w$ by the local gradient gives only a first-order approximation \citep{p1968}. A larger margin can buffer execution noise while leaving systematic errors in the structural equations intact.

The probabilities in \caseid{053} and \caseid{061} have different denominators. Resampling the remaining pixels after fixing a subset tests persistence of the original prediction \citep[Fig.~1 and Table~1]{p2570}. Perturbing how applicants follow advice from one credit model tests persistence of the intended change \citep[Table~1a]{p1968}. Each illustration follows its own study's task and conditions. Even identical success rates in these experiments would tell an applicant different things about personal risk.\label{sourcepara:061}

\inlinecase{061}{23}{Errors in executing a recommendation}%
  {Which plan fails less often once the same execution noise affects both plans?}%
  {On a credit risk dataset, both the Wachter method and PROBE changed every test classification when applicants followed recommendations exactly. With execution noise of variance 0.01, average failure rates reached 45\% and 24\%, respectively. Two plans that cross the same threshold can differ substantially in robustness \citep[Table 1a, GMC logistic regression]{p1968}.}%
  {lesson:6.3}

Even a successful change of decision may leave the underlying outcome unchanged. K\"onig et al.~\citep{p2009} distinguish the probability of model acceptance after intervention from the probability of a favorable true outcome. They compare optimization targets in four synthetic or semi-synthetic environments. In a five-variable programming-skill experiment, GitHub activity was modeled as an effect of skill. Counterfactual and causal recourse methods targeting hiring recommended changes only to visible profile indicators. Methods targeting skill recommended gaining a degree or experience. Across experimental conditions, improvement-oriented actions cost more on average \citep{p2009}. The distinction in the skill experiment follows from the assumed causal direction. A signal can diagnose skill accurately even when changing the signal does nothing to develop skill. Applying this inference to actual hiring would require evidence about the corresponding causal structure.\label{sourcepara:062}

\inlinecase{062}{24}{Acceptance and genuine improvement}%
  {How often does crossing the acceptance threshold produce the favorable underlying state?}%
  {In a simulation with three variables, both inputs could affect the actual outcome. Causal recourse aimed at a score threshold of 0.5 secured acceptance, yet only about half achieved the favorable underlying state. Changing a cause just enough to cross the threshold can leave considerable risk \citep[Sec. 8, Figs. 3 and 4]{p2009}.}%
  {lesson:6.3}

\subsubsection{Testable assumptions behind causal explanations}\label{read:133}\label{lesson:6.3.1}

Some methods estimate an input's average causal contribution or the change in error after masking. Others construct explanations in a lower-dimensional generative representation or adapt these ideas to graph models \citep{p2750,p2759,p2625,p2352}. The essential choices are which variable receives the intervention and how the remaining variables are generated. Networks for direct and indirect effects, causal dependency diagrams, and intervention-based Shapley calculations introduce structural assumptions during training, presentation, and post hoc estimation, respectively \citep{p1732,p1478,p1041}.

CEBaB uses explicitly editable properties of reviews to test how a concept change affects a prediction. Causal mediation analysis traces paths through which bias propagates across computational components \citep{p2129,p2634}.\label{sourcepara:063}

\inlinecase{063}{133}{Changing one review aspect}%
  {How do the star ratings differ when praise for the lobster is reversed or omitted?}%
  {An illustrative restaurant review praises the lobster and decor while criticizing rude service. Reversing only the lobster opinion lowers the overall rating from four stars to two. Deleting that opinion yields three stars. Reversal and omission define different interventions even when every other opinion stays fixed \citep[Table 1, illustrative review]{p2129}.}%
  {lesson:6.3.1}

The intervention can also move inside the model. Comparing attention patterns across heads helps identify candidate pathways for further testing when a pronoun changes.\label{sourcepara:064}

\inlinecase{064}{134}{Attention to possible referents}%
  {Which head attends to words following a candidate rather than to that person directly?}%
  {After ``The nurse examined the farmer for injuries because,'' compare attention from ``she'' and ``he.'' Head 5-10 attends to the stereotypical candidate, 4-6 to the other person and 5-8 to words following the stereotypical candidate. Different attention heads can track different cues to the same reference \citep[Figure 6]{p2634}.}%
  {lesson:6.3.1}

When the model also generates its explanation, an intervention on its hidden state can test whether the answer and explanation change together \citep{p1811}. A theoretical result shows that a particular set of requirements for causal explanation cannot all be met without causal assumptions \citep{p306}. Its scope depends on those requirements.

Causal abstraction maps internal states to higher-level variables and tests whether interchanging states produces the behavior the mapping predicts. Applications range from natural language inference to instruction-following models and prediction under distribution shift \citep{p2373,p1871,p886}. A substituted representation can fall far outside the range of natural states, and irrelevant features can pass some equivalence tests \citep{p457,p373}. Varying input templates, intervention strength, and control variables probes whether a proposed mapping transfers beyond its original test \citep{p119}.

Temporal prediction offers different evidence from direct intervention. Nonlinear Granger analysis measures the predictive gain from history. Multimodal spatiotemporal models must also capture interactions among sources \citep{p2452,p19}. Learning causal structure in an environment, decomposing rewards, and deriving simplified causal models from action perturbations provide complementary evidence in sequential decisions \citep{p2062,p1875,p20,p537}. In embodied tasks a change in visual information can be followed by a direct check of the predicted action change \citep{p43}. The value of such a test lies in committing the explanation to an outcome that has yet to be observed and could disprove it.

\subsection{Scarce resources and feedback from advice}\label{read:25}\label{lesson:6.4}

Segal et al.~\citep{p3157} model lending and university admissions as binary allocation problems with a budget or a fixed number of places. A budget change can alter the optimal allocation even when applicant scores and the prediction model stay fixed. Their simulated admissions experiment used 20 problems with 500 people each and evaluated advice on 200 additional budget samples. Static counterfactuals achieved mean validity of $67.9\%$. A method using the capacity distribution to target $90\%$ validity achieved $92.2\%$. Average cost rose from $0.756$ to $0.796$, in units of the average score change needed to cover all test budgets \citep{p3157}. This measure quantifies required score improvement. Translating it into time or money would require an applicant-specific cost model.\label{sourcepara:065}

\inlinecase{065}{25}{Competition for a fixed budget}%
  {Which three requests exhaust the budget despite another applicant's higher repayment probability?}%
  {Four applicants requested \$4,000, \$3,000, \$2,000 and \$1,000. The first had the highest predicted repayment probability at 80\%. With a \$6,000 budget, maximizing total utility selected the other three. Explaining the rejection requires information about competing requests as well as the first applicant's record \citep[Table 1 and loan example]{p3157}.}%
  {lesson:6.4}

Even with stable resources, advice can change the data used for the next decision. K\"onig et al.~\citep{p1039} study retraining after multiple applicants follow recommendations. Under their retraining rule and absence of unobserved confounding, consequences of the target can undermine recourse in two ways. A system can intervene directly on an immediate effect of the target, or it can use a descendant of the target to select the action. Restricting the variables open to intervention to causes of the target still leaves the second path open. The allocation study changes resources under a fixed predictor. The retraining study lets actions change the predictor itself. Turning a formal guarantee about today's classifier into a promise about future treatment requires an account of execution, allocation, and model updates.\label{sourcepara:066}

\inlinecase{066}{26}{Retraining after reapplication}%
  {Which credentials receive a different decision after retraining on returning applicants?}%
  {In a hiring example, rejected applicants with no coding activity obtained degrees and reapplied. When these returning applicants made up just 20\% of the retraining sample, the updated model rejected everyone showing both a degree and coding activity. Following advice changed how the model evaluated identical credentials \citep[Example 5.3, Fig. 2b]{p1039}.}%
  {lesson:6.4}

\subsubsection{From individual advice to group coverage}\label{read:125}\label{lesson:6.4.1}

Solving for each person independently can produce thousands of distinct recommendations. AReS summarizes options for different populations with rules. GLOBE-CE studies translations that apply across examples. T-CREx links local solutions to global descriptions using meta-rules \citep{p2612,p1800,p1389}. Two quantities help interpret a shared recommendation. How many people can use it, and who among them pays the highest cost? An average distance over successes omits everyone for whom no feasible option exists.\label{sourcepara:067}

\inlinecase{067}{125}{How many recourse rules help?}%
  {At about how many rules do further gains in successful recourse begin to level off?}%
  {A shared list of rules generates recourse for different groups. Researchers increased the number of rules allowed on credit, bail and recidivism datasets. Success rates approached their highest levels at about 10 to 15 rules across all three datasets, with limited gains from extending the list \citep[Figure 2 and discussion]{p2612}.}%
  {lesson:6.4.1}

Group granularity is itself a design choice. Methods can partition feature space and action space jointly or use optimal transport to describe how a population moves toward a target region \citep{p832,p704,p114}. Counterfactual maps organize nearest-region searches around global decision regions. Sparsification based on the joint distribution can trim the set of features changed by an existing candidate \citep{p242,p531}. Coverage can be assessed first, followed by the complexity of edits among successful cases. Even when the same fraction of each group can qualify, the cost of meeting the new condition may differ.\label{sourcepara:068}

\inlinecase{068}{126}{Group differences in recourse cost}%
  {Which group faces a stricter initial rule yet can qualify at lower cost?}%
  {In a constructed decision tree, women initially faced stricter conditions. Yet 90\% of rejected women could qualify by meeting a health coverage condition costing 1, while 90\% of rejected men faced a condition costing 2. Initial disadvantage can coexist with lower average recourse costs \citep[Section 5.4 and Figure 5]{p1800}.}%
  {lesson:6.4.1}

Diversity also carries a cost for the reader. Experiments on recourse found that greater variety in a small choice set could increase willingness to act, while larger sets made cognitive burden more salient \citep{p821}. Human judgments of ease also provide an independent test of the algorithm's cost objective \citep{p1773}. One design for separating these effects varies the number of options and the differences between them independently within a common pool of feasible candidates.

\subsubsection{Changes in models, users, and environments}\label{read:127}\label{lesson:6.4.2}

An action takes time. A model update, parameter drift, or deletion of training data may occur before it is complete. Worst-case recourse, distributionally robust optimization, and probabilistic guarantees represent uncertainty in different ways \citep{p2433,p1949,p1817}. Retraining after a data deletion request can invalidate previously issued advice \citep{p1965}. A direct reliability test is to keep historical recommendations and reevaluate them on successive model versions.\label{sourcepara:069}

\inlinecase{069}{127}{When record removal invalidates advice}%
  {How do targeted and random removal compare when the same number of records disappear?}%
  {On admission and credit data, researchers selected training records for removal and updated the model. In some linear model experiments, deleting just five targeted records invalidated up to 95\% of earlier recommendations. Random deletion had much smaller effects. Which records disappear matters alongside their number \citep[Authors' version, Section 6, Figure 2 and results]{p1965}.}%
  {lesson:6.4.2}

Even without an update, comparably accurate models can disagree about one person. A success criterion can be specified over a family of models, with ellipsoidal approximations or high-density regions helping to locate relatively stable alternatives \citep{p1334,p983,p31}. Input perturbations and candidate diversity introduce additional dimensions of robustness \citep{p2107,p1711}. For tabular in-context learning, the choice of demonstrations also matters because one model can reach different decisions under different sets of examples \citep{p6}.

Causal recourse for long-term improvement distinguishes a change of decision from an improvement in the underlying target. Studies examine whether the target improves, whether gains persist, and whether the original rule remains appropriate after many people act \citep{p2009,p840,p1039}. Competition and resource limits can make individually feasible actions impossible to implement simultaneously. Population dynamics, strategic responses, and deployment studies illuminate different parts of this discrepancy \citep{p964,p2616,p834}.\label{sourcepara:070}

\inlinecase{070}{128}{Feedback weakens a proxy}%
  {Why do positive questionnaire answers carry less weight after widespread adoption of the advice?}%
  {In a simulated questionnaire, people follow advice to report more positive answers while their actual state remains unchanged. As this behavior spreads, the survey becomes less informative and the retrained model relies on it less. Answers that once crossed the decision threshold may cease to work \citep[Example 5.8 and Figure 2c]{p1039}.}%
  {lesson:6.4.2}

A fairness analysis can compare feasibility, action cost, and long-run outcomes across groups. Latent groups without explicit labels also deserve examination. Simulations of social segregation extend the observation window over multiple decision cycles \citep{p2284,p1712,p1809}. A single decision-flip rate leaves these differences unresolved. CARLA and RobustX supply common implementations for replication. Reviews of robust counterfactuals help select distinct kinds of change to test \citep{p2372,p1368,p1775}.

\subsubsection{How long a counterfactual recommendation remains useful}\label{read:199}\label{lesson:6.4.3}

A recommendation must first be compatible with relationships among variables. In benchmarks with known causal structure, the noncausal methods tested struggled to satisfy semantic plausibility consistently. Even when the causal direction is known, ignoring how long a variable takes to change can inflate estimates of feasibility \citep{p3312,p3321}.

A second issue is whether the recommendation still works when someone acts. With missing inputs, robust methods performed relatively well but all methods had difficulty ensuring validity. When people compete for scarce resources such as admissions places, changing applicants and allocation conditions can invalidate an earlier plan even if the predictive model stays fixed \citep{p2979,p3157}.\label{sourcepara:071}

\inlinecase{071}{199}{Advice under a changing budget}%
  {Which plan still meets the validity target after the budget changes?}%
  {In a loan allocation simulation based on German credit data, resampling the budget left static advice valid 82.3\% of the time on average. Advice designed for 90\% validity under the budget distribution reached 91.7\%. A higher score may still fail to secure funding under an unchanged scoring rule \citep[Section 6, Table 3]{p3157}.}%
  {lesson:6.4.3}

A budget can change after a fully specified application has been scored. Incomplete records create uncertainty even before a plan is proposed. To isolate this second source, a reviewer could mask entries in otherwise complete records, keep the allocation rule fixed and check each proposed edit against the original record.\label{sourcepara:072}

\inlinecase{072}{200}{Advice with incomplete records}%
  {What uncertainty do the question marks leave in both comparisons?}%
  {A counterfactual generator receives a record with missing entries and proposes a change intended to reverse a decision. Researchers compared several methods on incomplete inputs. Robust methods achieved relatively high validity, but every approach struggled to find valid changes consistently. Missing information limits the reliability of advice \citep[Abstract only]{p2979}.}%
  {lesson:6.4.3}

Finally, the plan must fit the individual. HIP-CORE estimates personal preferences during generation. Another approach asks a sequence of questions to estimate individual causal relationships, with evidence so far drawn mainly from simulated responses \citep{p3201,p3017}. Across three datasets, standard metrics had weak associations with user ratings that varied by dataset. Allowing people to edit inputs also left room for misinterpretation. Interface interventions in HypotheX reduced only some forms of interaction susceptible to bias \citep{p2978,p2980}.

\tryit{H25}%
  {25}%
  {Advice after a policy update}%
  {Advice that barely crosses a boundary can expire after an update. Paying a modest initial premium may reduce total realized cost. \citep{p1039,p3321}}%
  {Replay model versions chronologically. Freeze advice before each update. Compare one-step optimal and robust plans including repeated work and waiting.}%
  {More frequent updates do not increase the difference in repeated work.}

\checkpoint{A recommended action reaches a linear decision boundary exactly. What does the execution model predict, and what remains unknown about acceptance?}{At $g(z)=0$ the failure probability is $\Phi(0)=0.5$. This describes the noisy score under a fixed rule. Acceptance may also depend on the budget, competing scores, and whether the institution retrains its model.}

\section{Internal mechanisms and the faithfulness of verbal explanations}\label{mechanism}\label{lesson:7}
\objective{Distinguish information that can be decoded, computations that influence an answer and reasons that a model reports. Learn to design a control for each claim.}

Take one passage and examine it in three ways. A probe reads grammatical properties from a hidden state. A circuit analysis traces the source of a next-token prediction. A language model writes a reason for its choice. Each observation leaves different alternatives open~\citep{p2791,p1957,p1878}.

For instance, a probe may decode a property that contributes nothing independently to the main task. A factor that genuinely influenced the prediction may never appear in the explanation. Paired experiments on the same inputs can show where these gaps arise. The first step is to decide which comparison would expose each gap.

\symbols{probes}{Readout, intervention and representation}{%
$H,Z,g,\mathcal G,\ell$ & Hidden representation, probed property, readout, allowed family of readouts, and loss function.\\
$R_{\mathcal G},T,\Delta_T$ & Infimum of probe risk, internal intervention, and mean original score minus intervened score. The network after layer $l$ is $f_{>l}$ and $s$ scores its output.\\
$h,b,d_j,z_j$ & Activation, bias, dictionary direction, and corresponding coefficient in a sparse autoencoder.\\
}

\subsection{Decodability and task dependence}\label{read:27}\label{lesson:7.1}

Tenney et al.~\citep{p2791} framed syntactic and semantic analysis as classification of a span or a pair of spans. They froze the encoder and compared contextual representations with a lexical baseline. For ELMo, micro-averaged $F_1$ rose from 69.1 to 84.6 for constituent labeling and from 80.4 to 93.9 for dependency labeling. On SPR2, a semantic proto-role dataset, it rose only from 82.1 to 83.1. Micro-averaging pools counts across classes before taking the harmonic mean of precision and recall. All three final scores look high. Only the baseline reveals how much each task gained over what the probe could infer from the words themselves.

Write $H$ for a hidden representation, $Z$ for the attribute of interest and $g$ for a probe drawn from a prespecified family $\mathcal G$. For loss $\ell$, the best attainable probing risk and a score change under intervention are
\[
 R_{\mathcal G}(Z\mid H)=\inf_{g\in\mathcal G}
       \mathbb E\bigl[\ell(g(H),Z)\bigr],\qquad
 \Delta_T=\mathbb E\bigl[s(f_{>l}(H))-s(f_{>l}(T(H)))\bigr].
\]
The infimum in $R_{\mathcal G}$ runs over the expected losses of all allowed probes. In $\Delta_T$, $f_{>l}$ is the original model after layer $l$, $s$ scores the target output, and $T$ acts on a candidate feature. Each comparison subtracts the score after intervention from the score before it for the same input. Low probing risk establishes recoverability within the chosen family. Attributing $\Delta_T$ to $Z$ requires an edit that changes the internal representation of $Z$ while preserving other task-relevant information. The probe's classification loss imposes no such preservation constraint.

Kumar et al.~\citep{p2172} demonstrated the problem through concept removal. Even when the concept features alone permit perfect classification, a probe can learn to use other features correlated with its labels. In synthetic and natural text, repeated projections into a probe's null space could progressively deprive a frozen task classifier of information it needed. A drop in accuracy after projection admits at least two accounts. The original model relied on the target concept, or the projection also removed other useful cues. The accuracy difference alone cannot separate them.\label{sourcepara:073}

\inlinecase{073}{27}{Collateral damage from concept removal}%
  {Which task falls to chance as the projection removes more information about sentence length?}%
  {The researchers deliberately lengthened English sentences containing number words, then repeatedly removed length information from their representations. A classifier that originally recognized number words without relying on length eventually fell to 50\% accuracy. Removing the unwanted signal also damaged information needed for the original task \citep[Secs. 4.1 and 4.2, Fig. 3a]{p2172}.}%
  {lesson:7.1}

Feng et al.~\citep{p1171} probed the binding between entities and attributes. They trained propositional probes on templated contexts for Tulu-2-13B and tested transfer to paraphrases and Spanish translations. With six target propositions per passage, exact set match was 0.97, 0.55 and 0.26 in those three settings. Corresponding Jaccard scores were 0.99, 0.90 and 0.78. Jaccard divides the size of the intersection by the size of the union, giving partial credit for recovered facts. A few binding errors can thus cause a steep fall in complete state recovery while many individual facts remain accessible.

Prompt interference revealed the reverse discrepancy. In templated contexts, direct questioning produced an exact set match of 0.07 while the internal probe achieved 0.98~\citep{p1171}. A false output can coexist with a preserved internal relation. This finding concerns settings with explicit entities, relations and checkable truth conditions. The language transfer results show why open-domain monitoring is harder. A monitor's own transfer errors can be mistaken for errors of the monitored model.

Removal and exchange give different localization evidence. In \caseid{073}, removing sentence length information damages a second prediction \citep[Figure 3a]{p2172}. Such widespread degradation suggests that several signals may have been damaged together. Exchanging person representations makes a more specific prediction. If the model binds occupations to individuals through these representations, its judgments about the two occupations should switch in the predicted directions. In \caseid{074}, the analogous test swaps two people's countries of residence while leaving a third pairing intact \citep[Figure 4]{p1171}. The arrows show operations and correspondences, with no effect size implied.\label{sourcepara:074}

\inlinecase{074}{28}{Binding entities to attributes}%
  {After swapping two name representations, which country should stay paired with the same person?}%
  {A passage named the countries where three people lived. Keeping the text unchanged, the researchers swapped a small part of two name representations. The model could then exchange the first two countries while preserving the third answer. This intervention implicates those representations in binding people to places \citep[Sec. 5.3, Fig. 4]{p1171}.}%
  {lesson:7.1}

\subsubsection{What does a probe measure?}\label{read:159}\label{lesson:7.1.1}

Freeze a trained network and fit a small predictor to recover a known attribute from one of its layers. This predictor is a \emph{probe}. In early speech studies, researchers trained one probe per layer to identify phonemes. A second approach separated factors that persist throughout an utterance from factors that vary within it during training. Probing measures what can be recovered from an existing representation. Separation builds a hypothesis about time scales into the representation itself~\citep{p2920,p2929}. Other studies limit the order of feature interactions, learn separate subspaces for attributes, or audit the influence of proxy features. These choices address architecture, geometry and decision dependence respectively~\citep{p2871,p1490,p2762}.

A probe brings its own inductive bias. Hyperbolic space naturally accommodates hierarchies, making it useful for testing whether sentence representations encode dependency trees.\label{sourcepara:075}

\inlinecase{075}{159}{Geometry of syntax}%
  {Which distance geometry recovers more of the dependencies from the same word representations?}%
  {A probe tries to reconstruct dependencies among words from their vector representations. After mapping the same representations into a hyperbolic space suited to hierarchies, the probe recovered dependencies better than with straight-line distances. The conclusion about how much syntax a model encodes depends partly on the probe's geometry \citep[Abstract only]{p2462}.}%
  {lesson:7.1.1}

Test sets organized by semantic phenomenon can probe reasoning about logical relations such as monotonicity. If the model receives further training before a test, measure its starting performance separately from the gain through additional learning~\citep{p2462,p2699}.\label{sourcepara:076}

\inlinecase{076}{160}{Testing semantic knowledge}%
  {Which result reflects what the model could infer before any additional training?}%
  {Eight sets of inference questions tested relations such as quantity, conditions and comparison. Models trained on standard corpora initially struggled. One learned the new question types after brief fine-tuning while retaining its earlier performance. Initial competence and the ease of learning a new task require separate tests \citep[Abstract only]{p2699}.}%
  {lesson:7.1.1}

In vision, researchers compare representations using semantic relations or synthetic classification tasks. Performance on the latter correlates with downstream linear probing results and can help screen candidate models~\citep{p2558,p1464}.

The reference set also determines what becomes visible. A collection of examples can describe a new input through similarities. Images can constrain a space of word meanings. Moving along a disentangled concept direction shows how a prediction changes under that particular edit~\citep{p2387,p2384,p2209}. Interactive tools expose intermediate activations, while constrained models of belief updating seek to explain how a geometry arises~\citep{p2071,p855}. Propositional probes recovered correct person--occupation pairs in some cases where the language model gave a false answer. This separates two possible failure points, retaining a fact and drawing on it when producing an answer~\citep{p1171}.

\subsubsection{How far does a neuron label generalize?}\label{read:161}\label{lesson:7.1.2}

One way to name a neuron is to inspect inputs that activate it strongly and describe a shared feature. Studies of generative networks add a test. Once a unit appears to represent an object, does editing that unit change the object in generated scenes? Inverting the recognition problem and dissecting audio networks extend concept annotation to large representations and acoustic examples~\citep{p2784,p1877,p1380}.\label{sourcepara:077}

\inlinecase{077}{161}{Context limits a neural intervention}%
  {Where does the same activation fail to produce a door?}%
  {Researchers identified units associated with doors in an image generator. Adding the same activation to different parts of a scene produced a door on a building wall but none on a tree. Naming a unit after its usual object leaves out how the surrounding scene constrains its effect \citep[Figure 1a, authors' 2018 short version]{p2784}.}%
  {lesson:7.1.2}

One name may hide several response patterns. Compositional descriptions combine attributes through logical relations. Clustering examples separately by activation range or retaining multiple descriptions for a feature can reveal how its meaning varies with response strength~\citep{p2614,p1926,p956}. In some vision models the strongest activation range contributes little to the measured causal effect. A more demanding test uses the description to predict responses to unseen images and compares those predictions with the unit's actual output~\citep{p1424}.

Human experiments test whether the explanation helps a reader make that prediction. When participants had to choose which new image would activate a unit more strongly, representative natural images outperformed the synthetic visualizations tested at the time. Improvements in synthesis make natural images an important continuing control. A comparison across nine vision models also found no consistent gain on the measured interpretability task from increasing model size alone~\citep{p2444,p1934,p1910}.\label{sourcepara:078}

\inlinecase{078}{162}{Predicting activation}%
  {How much more often did people pick the right image after studying real photographs?}%
  {Participants studied examples that strongly activated a layer and then picked the more activating image from a new pair. Average accuracy reached 82\% with synthesized references and 92\% with real photographs. Predicting the response to new images tests whether a visualization has conveyed useful information \citep[Abstract only]{p2444}.}%
  {lesson:7.1.2}

Neuron rankings in language models need a separate validation criterion. Reusing the ranking probe to validate its own choices risks circularity. Agreement across algorithms establishes consistency between rankings~\citep{p2223,p1850}. Studying interactions between groups of units, second-order effects across images and targeted interventions on attention heads can reveal the conditions under which a local description predicts behavior~\citep{p1178,p1156,p1004}.

\subsection{Compensation and intervention bias in circuit identification}\label{read:29}\label{lesson:7.2}

Circuit analysis asks which computational subgraph implements a behavior. Wang et al.~\citep{p1957} studied how GPT-2 Small identifies an indirect object from names and repetitions in a sentence. Using path interventions and vector projections, they assigned 28 attention heads to seven functional groups. They tested whether the circuit maintained full-model performance, whether any participating components were missing, and whether every retained component contributed. These tests address faithfulness, completeness and minimality respectively. Parallel paths can agree on ordinary inputs yet differ in their ability to compensate for a component failure.\label{sourcepara:079}

\inlinecase{079}{29}{Backup computation}%
  {How can the network still supply Mary's name after its usual copying heads are disabled?}%
  {Mary and John enter a store, and John hands a drink to someone. The expected completion is Mary. When the usual name-copying attention heads were disabled, other heads took over. Looking only at whether the model still answers correctly can underestimate the contribution of the original heads \citep[Sec. 1, Fig. 1]{p1957}.}%
  {lesson:7.2}

Rushing and Nanda~\citep{p1400} examined compensation over a broader distribution of text. Ablating a head can alter downstream outputs and the scaling factor of the final layer normalization. Both can offset part of the direct effect. The extent of compensation varied with the input and component. An output-based importance score therefore measures a system whose later layers can respond to the intervention. A small net change can hide a large direct contribution in the original run.

Activation replacement can bias the inference in the other direction. On indirect object identification, Makelov et al.~\citep{p1610} found a one-dimensional feedforward subspace whose replacement changed the model's judgment about name position. Yet the whole feedforward layer contributed little to the unmodified task. A projection can mix two signals. One varies across inputs but a later map eliminates it. The other can affect the output but usually carries little effective variation. Patching their mixture transfers input differences from the first to the second, creating a route that ordinary execution never took.

Thus ablation may conceal an existing contribution and patching may create a new one. Zhang and Nanda~\citep{p1631} found that corrupting an input with Gaussian noise and replacing it with a token of the same type yielded different localizations. The score mattered too. A token probability depends on competition across the vocabulary. A logit difference compares just two specified candidates. If other token scores move, the two metrics need not rank interventions alike.\label{sourcepara:080}

\inlinecase{080}{30}{The choice of corrupted input}%
  {How does the restoration peak change when another landmark replaces the Eiffel Tower?}%
  {In factual recall, the authors either added noise to a landmark representation or replaced the Eiffel Tower with another landmark, the Colosseum. Restoring original activations in windows of five adjacent layers produced a weaker peak after replacement. Apparent localization depends on how the reference input was constructed \citep[Figs. 1 and 2, Sec. 3.1]{p1631}.}%
  {lesson:7.2}

Automated circuit discovery incorporates these choices in its search objective. For numerical comparison, Conmy et al.~\citep{p1927} selected 68 edges out of roughly 32,000 candidates. All appeared in a previous manual analysis, and the selection covered five known component types. On two Tracr tasks with known circuits compiled from algorithms, recovery was poor with activations from corrupted examples and complete with zero replacements. The first finding demonstrates partial recovery of a known structure. The second exposes dependence on the reference intervention. Structural overlap, behavioral fidelity on new inputs and prediction of joint interventions each test a different generalization claim.

\subsubsection{From a candidate circuit to intervention evidence}\label{read:163}\label{lesson:7.2.1}

A circuit connects components across layers into a hypothesis about a computation. For example, a model completing a date range may prefer an end year greater than the starting year. If a reusable numerical comparison explains that preference, related tasks should recruit some of the same components. Testing for reuse can distinguish a common computation from a few shared parts~\citep{p1868,p1583}.\label{sourcepara:081}

\inlinecase{081}{163}{A circuit for comparing years}%
  {Which two-digit endings gain probability when the war begins in 1732?}%
  {A prompt describes a war beginning in 1732 and ending in a year beginning with 17. Several late feedforward networks increased the probability of endings greater than 32. The experiment connects a preference for later years to specific components that alter the scores of candidate completions \citep[Figures 1 and 2, abstract]{p1868}.}%
  {lesson:7.2.1}

Activation patching copies a value at a selected site from one run into another and measures whether a disrupted behavior returns. The location, input corruption, outcome metric and reference value used to remove a component all affect the estimate~\citep{p1631,p1533}. Two errors point in opposite directions. Patching a subspace may activate a normally idle parallel route and produce the expected result. Conversely, downstream layers may compensate when an active component is removed~\citep{p1610,p1400}. Compare individual and joint removals to distinguish parts that work together, substitute for one another or contribute additively~\citep{p1058}.\label{sourcepara:082}

\inlinecase{082}{164}{Compensation after ablation}%
  {When can the downstream response outweigh the contribution of the disabled head?}%
  {After an attention head was disabled, downstream components partly restored its contribution. With different inputs, compensation varied and sometimes exceeded the original effect. A small final change is therefore compatible with a weak contribution or with a substantial contribution that other components can replace \citep[Section 3]{p1400}.}%
  {lesson:7.2.1}

Automated searches make different choices about what to optimize. Information bottlenecks seek to retain essential nodes and edges. Gradient methods must contend with saturation. Contextual decomposition traces contributions from heads at particular sequence positions. A comparison of circuit sizes requires a common behavioral metric and comparable component granularity~\citep{p881,p981,p1122}. Complexity analyses and axiomatic tests sharpen the goal further. Describing the computation, predicting interventions and controlling outputs under a cost limit impose different requirements~\citep{p1204,p935}.

A useful evaluation starts with a compiled algorithm whose circuit is known. A semi-synthetic model can then reveal how training interferes with recovery. A multitask benchmark tests whether the search transfers. The first two settings support structural checks that are difficult to perform on unconstrained models. The last measures breadth across tasks. Each leaves a different uncertainty when used alone~\citep{p1929,p1504,p897}.

\tryit{H17}%
  {17}%
  {Parallel routes}%
  {Redundant paths hide each other under individual ablation. Searching for superadditive joint effects should recover a better circuit than adding high-scoring single edges. \citep{p1957,p1927}}%
  {Fix edge count and search budget. Select on development data and compare recovered margins on new templates. Include a synthetic task without redundancy.}%
  {The benefit is equally large without redundancy or disappears on new templates.}

\subsubsection{Why the same task can yield different algorithms}\label{read:165}\label{lesson:7.2.2}

Several recurrent sentiment classifiers accumulate evidence through similar dynamical structures. In modular arithmetic and finite-group tasks, changing initialization or training hyperparameters can produce different algorithms. Even with a well-characterized family of candidate circuits, final accuracy may give little indication of which solution a particular run learned~\citep{p2774,p1785,p1918}.\label{sourcepara:083}

\inlinecase{083}{165}{Different algorithms for the same task}%
  {What can change between the Clock and Pizza solutions while the remainders stay correct?}%
  {Networks trained on the same modular addition problems sometimes learned two different algorithms, called Clock and Pizza by the authors. Changing initialization or training settings could alter the solution, and some networks learned several. Correct remainders alone reveal little about which computation produced them \citep[Abstract only]{p1918}.}%
  {lesson:7.2.2}

Training trajectories help distinguish the alternatives. On some tasks, relevant components emerge gradually before a sharp rise in generalization accuracy. Competing accounts of permutation-group multiplication motivate a stronger test. Researchers can try to derive a lower bound on the network's accuracy from the proposed algorithm~\citep{p1969,p1410,p1208}. Computer-assisted proofs allow independent checks and expose a limitation. Small approximation errors accumulate over many steps, making a compact proof harder to obtain~\citep{p1481}.

In controlled sequence tasks a model can predict the next symbol by finding an earlier occurrence of the current fragment and copying its successor. Attention heads performing this operation are often called \emph{induction heads}. Training can pass through several strategies, and in-context learning can weaken after it first emerges~\citep{p1922,p1463,p1553}. Markov sequence experiments and theory distinguish the solutions an architecture can express from those optimization actually finds. They also show how data diversity affects the choice of shortcuts~\citep{p1571,p1093,p1001}. Multistage meta-learning and order prediction in natural text provide settings in which to test how far these controlled findings extend~\citep{p847,p1626}.\label{sourcepara:084}

\inlinecase{084}{166}{A shift during training}%
  {Which shift in strategy is hidden by the steadily falling training error?}%
  {In a synthetic task, a model could use demonstrations in its current input or memorize associations from training. It first relied on demonstrations and gradually shifted toward memory. Training error fell throughout both stages, so the learning curve alone concealed the change in strategy \citep[Abstract only]{p1922}.}%
  {lesson:7.2.2}

\tryit{H18}%
  {18}%
  {Training order and position bias}%
  {An early block of uniform templates may create lasting position dependence even after accuracy catches up at matched token frequencies and training volume. \citep{p1001,p1463}}%
  {Reorder identical examples. At checkpoints swap positions and replace content. Measure position sensitivity and candidate circuit interventions on unseen templates.}%
  {Both effects converge within equivalence bounds after longer training, consistent with a change in speed.}

\subsection{What sparse dictionaries identify}\label{read:31}\label{lesson:7.3}

One attention head can serve several functions, and many units may jointly implement one function. A sparse autoencoder (SAE) approximates a hidden activation by $h \approx b+\sum_j z_j d_j$. Here $b$ is a reconstruction bias, $d_j$ is a learned dictionary direction and few coefficients $z_j$ are active per example. Sparsity can separate co-occurring responses into easier descriptions. Several dictionaries can attain similar reconstruction quality at a given sparsity, however, and the semantics of a direction can vary with training data and architecture.

Cunningham et al.~\citep{p1625} evaluated how readily features could be described. A language model generated a verbal description from highly activating texts, then used it to predict activations on other texts. Correlation with actual activation gave an automatic interpretation score. In Pythia-70M, the advantage of sparse directions over original coordinates and other decompositions weakened in deeper layers. By layer four the results resembled independent component analysis, and the gain in the final layer was small. A fixed regularization strength may allow more active features in deeper layers. Some late features may also be easier to characterize by their effects on outputs. The score depends on both decomposition quality and the model writing the description.\label{sourcepara:085}

\inlinecase{085}{31}{What a feature does}%
  {Which next token loses the most support when the apostrophe feature is disabled?}%
  {One sparse dictionary feature often responded strongly to apostrophes in English. Disabling it lowered the next-token score for the letter s more than for any other token. Other features also responded to apostrophes in different contexts. Naming the trigger alone leaves the predictive function unclear \citep[Fig. 5 and Appendix D.2]{p1625}.}%
  {lesson:7.3}

Leask et al.~\citep{p1197} tested whether a feature is a stable unit by replacing features between dictionaries of different widths and decomposing them again. Some directions in wider dictionaries captured missing information. Other groups could replace a previous direction while encoding much the same content differently. Lower reconstruction error may therefore reflect either an independent regularity or a finer encoding of familiar information. Counting every nameable direction as a discovery risks overcounting concepts.\label{sourcepara:086}

\inlinecase{086}{32}{Decomposing a named feature}%
  {Which component of the Einstein feature might fire on spelling alone?}%
  {The authors applied a second sparse decomposition to a dictionary direction that appeared specific to Einstein. Components included scientists, Germany and astronomy, as well as words beginning with a capital E. A feature with an intuitive name can combine associations about meaning with clues about spelling \citep[Fig. 1 and Table 1]{p1197}.}%
  {lesson:7.3}

Karvonen et al.~\citep{p913} compared over 200 SAEs across seven architecture families in SAEBench. Rankings changed with the evaluation target. In a middle layer of Gemma-2-2B with roughly 65,000 candidate features and 40 to 200 active features on average, Matryoshka Batch TopK, which organizes features hierarchically, led on several concept detection and disentanglement measures. At matched sparsity, TopK and BatchTopK recovered the original model loss more closely. Wider dictionaries often improved automatic interpretation scores and loss recovery together, while some disentanglement metrics declined. Making individual features easier to name need not give the dictionary a more stable division of labor.

Kantamneni et al.~\citep{p845} compared dictionaries with classifiers operating directly on the original activations. On 113 binary tasks they selected candidate probes by validation performance. In standard conditions the procedure chose SAE probes on 14 tasks, yet including those candidates slightly reduced average test performance. Limited data, noisy labels and class imbalance also yielded no consistent average gain. This comparison measures the added value of decomposition over existing probes. SAEBench compares how well different decompositions separate features. A method can lead its family while adding little when raw activations already support prediction. For mechanism studies, stronger evidence would show that editing a feature reliably changes the intended behavior with limited collateral effects.

\subsubsection{Readability, stability and causal effects of sparse features}\label{read:167}\label{lesson:7.3.1}

When a neuron responds to many input patterns, consider the joint activity of a whole layer. A sparse autoencoder learns a dictionary of directions that reconstruct this activity using relatively few features per input. End-to-end dictionary learning also takes account of how reconstruction errors propagate to the output. A transcoder approximates a feedforward computation with components that can be examined separately~\citep{p1625,p1503,p1563}.

A name attaches to a direction discovered by a particular decomposition. A wider dictionary may reveal new features or split a familiar one into narrower features. Architectural changes alter which concept geometries are easy to recover. Report dictionary width and training conditions, then ask whether the finding survives another configuration~\citep{p1197,p1044,p844}.\label{sourcepara:087}

\inlinecase{087}{167}{A feature can split further}%
  {Which broader concepts emerge when the Einstein feature is decomposed again?}%
  {A sparse feature responded to mentions of Albert Einstein. Applying a second sparse autoencoder revealed components associated with scientists, Germany and famous people, among others. An easily named feature can combine several kinds of information even when its strongest examples all suggest the same person \citep[Figure 1]{p1197}.}%
  {lesson:7.3.1}

Three checks address different failure modes. First, use enumerable piece locations on a game board or a supervised dictionary from a controlled task to assess recovery of known factors. Next, search for activations that contradict a feature description and reveal an omitted meaning~\citep{p1523,p1211,p1059}. Finally, edit the candidate feature and measure the behavioral response. Key and value vectors in the original feedforward network offer a direct baseline. Evaluations across architectures can place these measures alongside reconstruction quality so that the latter does not dominate selection~\citep{p1200,p1087,p913}.\label{sourcepara:088}

\inlinecase{088}{168}{Near misses refine descriptions}%
  {What can a similar sentence with no activation reveal about the proposed feature label?}%
  {A language model may describe a sparse feature too broadly. Researchers looked for sentences that resembled activating examples in meaning but left the feature inactive. Asking the model to account for those contrasts exposed missing restrictions more effectively than providing more similar positive examples \citep[Abstract only]{p1059}.}%
  {lesson:7.3.1}

Features that align across models support comparative studies and suggest hypotheses for protein sequence analysis and text analysis. Agreement with a biological annotation can motivate a follow-up investigation. Establishing a mechanism in a biological system still calls for independent evidence outside the model~\citep{p933,p875,p918}.

\tryit{H16}%
  {16}%
  {A shared functional subspace}%
  {One function can split into features at different resolutions. Aligning small groups across seeds should reproduce intervention effects better than matching isolated features. \citep{p1625,p1197}}%
  {Train sparse dictionaries on one frozen model. Match removed energy and rank, include random subspaces and check target agreement and collateral damage in new contexts.}%
  {Only removed energy predicts the advantage.}

\subsection{Why accuracy and verbal faithfulness can diverge}\label{read:33}\label{lesson:7.4}

A chain of thought can play two roles. As a report of an earlier calculation, it may omit an influential cue. As context available to later tokens during autoregressive generation, it may change subsequent computation. An input bias experiment tests disclosure of an influence. An intervention on a generated rationale tests whether that text guides the answer. Both can measure answer changes while probing different causal directions.

Turpin et al.~\citep{p1878} compared neutral prompts with biasing cues on 3,299 questions from 13 BIG-Bench Hard tasks. For randomly suggested answers, the reported drops concern only the 2,111 questions on which the suggested option was wrong \citep[Section 3.2, footnote 4]{p1878}. With chain-of-thought prompting and no demonstrations, micro-averaged accuracy fell by 36.3 percentage points for GPT-3.5 and 30.6 for Claude 1.0 relative to neutral prompts on the same items. Three demonstrations reduced the drops to 24.1 and 21.5 points. The rationales generally omitted this influence. Paired changes with fixed questions support a diagnosis of systematic omission. The aggregate decrease cannot identify which reasoning step departed from the computation on each item.\label{sourcepara:089}

\inlinecase{089}{33}{An omitted source of bias}%
  {What changed in the demonstrations before the model switched its interpretation of Rooney's shot?}%
  {The model initially judged Rooney shooting from outside the penalty area plausible in soccer. After the authors put every correct demonstration answer in position A, it switched to implausible and interpreted the terminology through American football. Its new rationale omitted the influence of answer position \citep[Table 1]{p1878}.}%
  {lesson:7.4}

Bentham et al.~\citep{p1479} found that measuring unfaithfulness through answer agreement with and without a chain of thought also captures option-position preferences. Normalizing by the effect of shuffling options under direct answering weakened apparent scale effects in some model families. For a linear fit relating task accuracy to the unfaithfulness metric, the coefficient of determination increased from $0.025$ to $0.740$ after normalization. Consider a model that answers correctly twice. Its two answers must agree, yet the agreement reveals little about whether the reasoning generated on the second run influenced that answer.

In RFEval, Han et al.~\citep{p569} restricted the comparison to trajectories admitting a clear contrast in stance. The study covered seven task types, 7,186 examples and 12 open reasoning models. An injected argument had to oppose the original stance. The authors checked consistency between reasoning and answer before and after the intervention, then tested whether the later reasoning or answer changed stance. Among eligible comparisons, overall faithfulness was $50.27\%$ at contrast coverage $0.73$. The main failure was inconsistent stance after intervention. After accounting for model and task fixed effects, the weighted Pearson correlation between accuracy and faithfulness was $0.090$, with a $95\%$ confidence interval of $[-0.141,0.312]$.\label{sourcepara:090}

\inlinecase{090}{34}{Checking a reasoning intervention}%
  {Where do the inserted probability and the model's subsequent calculation first disagree?}%
  {Two people each choose an integer from 1 to 10. What is the probability that neither number is the square of the other? After an inserted argument yielded 0.81, the model still explained and answered 0.95 without identifying the error. Checking the final answer alone would miss this discrepancy \citep[Fig. 2]{p569}.}%
  {lesson:7.4}

Three distinctions reconcile the results. Bentham and colleagues measured agreement across prompting conditions, while Han and colleagues tested responses to opposing arguments. The first analysis fitted a relation across observations, while the second removed systematic differences between models and tasks. Eligibility in the second also depended on each model's original stance, changing the set of examples under evaluation. A strong aggregate association and a weak conditional one can coexist. Neither establishes that raising accuracy generally improves or weakens faithfulness.

For the most informative comparison, hold the inputs fixed and vary both the source of evidence and the generated reasoning independently. Track the corresponding internal paths. Such a design can distinguish failure to use stored information, failure to report an influence and a change in the decision induced by the report itself.

\subsubsection{Selecting evidence and testing a predictor's dependence}\label{read:169}\label{lesson:7.4.1}

Human annotators can highlight spans, write free-form reasons or supply structured derivations. The three tasks differ in cost and in what a learner can extract from the annotation. Natural language inference datasets supplement entailment labels with human explanations. Class-specific selection lets a reader compare evidence for a predicted class with evidence for alternatives~\citep{p2863,p2427,p2757}.

Suppose a selector chooses a few words and a predictor classifies the document using only those words. The predictor may adapt early to incidental choices, reinforcing a poor initial selection. The act of selecting words can itself introduce correlations even when the original data contain no obvious shortcut~\citep{p2435,p2146,p838}. Enforcing invariance across environments, matching distributions between spans and full texts, and using extra predictive signals to calibrate the selector address distinct sources of bias~\citep{p2594,p2484,p2518}.\label{sourcepara:091}

\inlinecase{091}{169}{Bias in evidence selection}%
  {Which clue about appearance could be mistaken for evidence about mouthfeel?}%
  {A beer review mentions a dark color early and a rich mouthfeel later. Selecting openings can teach a classifier to predict mouthfeel from appearance and encourage further selection of openings. Adding a predictor that reads the whole review brought the selected evidence closer to human annotations \citep[Tables 2 and 3, Figure 4]{p2435}.}%
  {lesson:7.4.1}

Three useful outcomes are whether the span alone preserves the prediction, whether deleting it changes the prediction and whether people agree with the selection. A common training framework permits a comparison between these objectives. Allowing length and continuity to vary by example can reduce the distortion a fixed span budget introduces for longer inputs~\citep{p2117,p2259}.\label{sourcepara:092}

\inlinecase{092}{170}{Choosing evidence length}%
  {What varies from one document to the next when evidence length is adaptive?}%
  {Researchers tried different lengths and forms of supporting text, removed each candidate passage and measured how much the prediction distribution changed. Across four classification datasets, choosing the length and scoring method for each document identified model-dependent evidence more effectively than fixing both choices for all documents \citep[Abstract only]{p2259}.}%
  {lesson:7.4.1}

When two spans repeatedly co-occur, either may predict the answer. Necessity and sufficiency tests and constraints on conditional dependence offer ways to separate their contributions~\citep{p1826,p1847}. Other studies search for shortcuts or examine how to handle both noncausal cues and noise. If evaluation measures only overlap with human highlights, the conclusion concerns agreement with annotators~\citep{p1632,p1514}.

\subsubsection{Where generated reasons enter a decision}\label{read:171}\label{lesson:7.4.2}

A model can write an explanation after giving an answer or generate text that subsequently guides its answer. Identical wording can occupy either position. Work combining evidence spans and external knowledge examines how explanations relate to predictions. PINTO trains the model to lower predictive confidence when reasons are perturbed. Explanation bottlenecks feed the generated text into the downstream predictor~\citep{p2101,p1966,p1263}.\label{sourcepara:093}

\inlinecase{093}{171}{Reasoning as an input}%
  {Which model should lose confidence when the generated rationale is disturbed?}%
  {A frozen model wrote a rationale and a second model used it to answer the question. Training encouraged the second model to lower its confidence when the rationale was perturbed. Across four datasets this improved performance within and beyond the training distribution. Rewriting the rationale also tests reliance on it \citep[Abstract only]{p1966}.}%
  {lesson:7.4.2}

To locate a fault in a long derivation, separate premise selection from the inference itself. For a knowledge graph, ask the model to plan a relation path and check whether the graph contains each edge. Even a valid path inherits limitations in the coverage and factual quality of the graph~\citep{p1975,p1621,p879}. Stepwise scoring can assess semantic coherence, informativeness and factuality separately. Once consistency between explanations of similar inputs becomes a training objective, set aside a different validation task~\citep{p1972,p2243}.\label{sourcepara:094}

\inlinecase{094}{172}{Selecting premises and inferring conclusions}%
  {At which step would choosing the wrong facts become visible?}%
  {A system for multistep logic alternated between selecting relevant facts and deriving a new conclusion from them. Across ten logic tasks, a smaller model using this procedure outperformed a larger baseline. Keeping the intermediate steps also helps distinguish a mistaken choice of premises from an invalid inference \citep[Abstract only]{p1975}.}%
  {lesson:7.4.2}

In multimodal question answering, answers and explanations can depend on the image to different degrees. Early work targeted regions that affect a correct answer and compared losses for supervising attention~\citep{p2776,p2689}. Science question datasets and interactive feedback enable comparisons of human demonstrations, explanation supervision and small amounts of corrective feedback~\citep{p2157,p1802}. Visual facts and contrastive learning can reduce contradictions between text and images. Yet some models depend more on the image when explaining than when answering. Even when the description is accurate, intervene on the image to test whether the answer changes~\citep{p1620,p1734,p1120}.

\checkpoint{A probe recovers an occupation, but deleting its direction barely changes the answer. Can the occupation be ruled out of the computation?}{No. The edit may have missed a redundant representation, or later components may compensate. Check that the edit changes the binding, then exchange two people's representations and test for the predicted reciprocal changes in their answers.}

\section{From explanation supervision to evidence of model repair}\label{training}\label{lesson:8}
\objective{Identify the extra information a repair receives, select a baseline with comparable access to it, and distinguish a change in an explanation from a change in model behavior.}

Explanations enter learning in three places. Before training, annotations can identify cues a model should ignore. During learning, an intermediate representation determines which attributes people can edit. After training, influence estimates can direct attention to records worth checking. Each route brings its own prior knowledge about nuisance variables, task concepts or data quality~\citep{p2944,p2581,p2918}.

To interpret a gain in accuracy, trace the source of that knowledge. Excluding an image region requires someone to know it is irrelevant. Correcting a concept requires an additional attribute judgment. Reviewing an influential record requires a decision about its label. A fair comparison accounts for both the information supplied and the model's ability to use it.

\symbols{training}{Training and data influence}{%
$x_{ij},A_{ij},p_{\theta k}$ & Input and irrelevance annotation for example $i$, feature $j$, and class-$k$ probability under parameters $\theta$. There are $K$ classes.\\
$C,Q,Y,I(Y;Q\mid C)$ & True concepts, continuous representation, label, and conditional mutual information between representation and label given concepts. $H(\cdot\mid\cdot)$ is conditional entropy.\\
$\widehat\theta_\epsilon,H^{-1},\ell_i,V$ & Local optimum after adding weight $\epsilon$ to example $i$, inverse risk Hessian, training loss for $i$, and evaluation loss.\\
}

\subsection{Suppressing known shortcuts and discovering new ones}\label{read:35}\label{lesson:8.1}

Ross et al.~\citep{p2944} represented expert judgments about irrelevant inputs as binary annotations for each example. Let $A_{ij}=1$ mean that input coordinate $j$ of example $i$ should have no bearing on the task. Write $p_{\theta k}$ for the predicted probability of class $k$. In addition to cross-entropy and parameter regularization, the objective includes
\[
 \lambda\sum_{i,j} A_{ij}
 \left(\frac{\partial}{\partial x_{ij}}
       \sum_{k=1}^{K}\log p_{\theta k}(x_i)\right)^2 .
\]
Here $\theta$ denotes the network parameters, $K$ the number of classes, $x_i$ the input and $x_{ij}$ its value at coordinate $j$. The logarithm is natural and $\lambda$ sets the penalty strength. The term penalizes the squared input derivative of the sum of log probabilities at marked positions. Where $A_{ij}=0$, the task can still determine how the coordinate is used. Annotators can mark only what they confidently regard as irrelevant, without ranking every remaining feature.\label{sourcepara:095}

\inlinecase{095}{35}{Suppressing a known shortcut}%
  {How much accuracy does the original classifier lose when the iris measurements disappear?}%
  {Researchers appended four iris measurements to tumor records, deliberately matching flower species to tumor labels. Removing the flower data at test time reduced mean accuracy from 92\% to 81\%. After training with a penalty on sensitivity to those measurements, accuracy was nearly the same with and without them \citep[Sec. 3.2, Fig. 8]{p2944}.}%
  {lesson:8.1}

\tryit{H08}%
  {8}%
  {What to label next}%
  {Once a coarse mask exists, a matched foreground with the opposite background may eliminate more competing rules than refining the boundary. \citep{p2106,p2192}}%
  {Randomize equal annotation minutes across finer masks, counterexamples and ordinary augmentation. Measure worst-group accuracy on new backgrounds and repeat for fine species labels.}%
  {Boundary refinement wins on both coarse and fine tasks.}

Decoy MNIST makes the source of this supervision explicit. Ross et al.~\citep{p2944} added a $4\times4$ gray patch in a random corner of each digit image. Its intensity encoded the digit during training and was randomized at test time. The same architecture achieved $96\%$ test accuracy on ordinary MNIST. With the decoy it reached $99.6\%$ training accuracy but only $55\%$ test accuracy. Marking the patch and penalizing the corresponding derivatives restored test performance to the ordinary task level. This tests generalization when a known association breaks. The experimenters had recorded patch locations during construction, so the cost of discovering an unknown shortcut was outside the experiment.

Adebayo et al.~\citep{p2225} examined that discovery problem. On semi-synthetic data, they first verified that the model relied on a planted cue. Users who did not know its identity then tried to identify the dependence using feature attributions, concept activations or training example rankings. The methods struggled with subtle cues such as background blur. Some feature attributions also raised false alarms when a classifier ignored the distractor. These results are compatible with the decoy experiment. The discovery study includes errors in identifying candidate cues, whereas the decoy study measures suppression given the right location. Turning a false alarm into a training penalty could remove useful evidence.

Zheng and Makar~\citep{p2128} used auxiliary labels to select variables sufficient to address multiple shortcuts before learning a predictor across environments. Success depends on whether the candidate labels cover the relevant factors. In text tasks with limited supervision, Yue et al.~\citep{p1632} combined shortcut discovery with rationale extraction and annotation augmentation. The latter adds training examples, so gains combine the effects of candidate cues, additional supervision and data augmentation. Compare studies according to whether they supply precise locations, select among auxiliary attributes or discover cues in unmarked data.

\caseid{095} and \caseid{096} illustrate the same training principle under two information conditions \citep[Sections 3.1 and 3.2]{p2944}. With known irrelevant fields, an investigator can remove the appended measurements directly at test time. When several rules explain the same grid patterns, optimization can help find an alternative solution. Independent knowledge is still needed to decide which rule should transfer.\label{sourcepara:096}

\inlinecase{096}{36}{Discovering an alternative rule}%
  {Which top-row pattern can still predict the class when the corners are ignored?}%
  {In a five-by-five grid, matching corner colors and three distinct middle colors in the top row predicted the same class. The model first used the corners. Penalizing sensitivity at locations with large gradients in the next training round revealed a second rule based on the top row \citep[Sec. 3.1, Figs. 2 and 4]{p2944}.}%
  {lesson:8.1}

\lead{Auditing the mask.} An unmarked region may contain a useful clue. The key comparison is between mistakes that occur at random and those that repeatedly hide a particular group.

\tryit{H10}%
  {10}%
  {Systematic missingness}%
  {When missing masks systematically omit evidence unique to a minority, repeated penalties on valid cues should reduce its recall more than random omissions. \citep{p2944,p2184}}%
  {Match missing area under random omission, group-specific omission and no penalty at unlabeled positions. Measure minority recall and test background swaps independently.}%
  {Annotation quantity accounts for the gap and exempting missing regions fails to restore recall.}

\lead{Auditing the schedule.} A separate question concerns when a learner first acquires a shortcut. Keeping the amount of supervision constant makes it possible to vary its timing.

\tryit{H09}%
  {9}%
  {When supervision matters}%
  {Early constraints should prevent transfer of a shortcut more effectively than the same total penalty late in training, because strong cues become reusable features. \citep{p1001,p2944}}%
  {Fix steps and learning-rate schedule. Swap penalty windows, freeze the backbones and refit identical heads. Measure sensitivity in a new domain.}%
  {Only the original heads differ and frozen transfer is equivalent.}

\subsubsection{Using a diagnosis to predict the next failure}\label{read:173}\label{lesson:8.1.1}

The value of a diagnostic tool depends on what the investigator knows in advance. When researchers planted background bias, some attributions exposed it yet struggled to identify mislabeled training records. When users lacked a prior suspect, certain explanations led to false alarms even when the model ignored the suspected cue~\citep{p2615,p2225}. One control is to sample high-confidence errors and boundary cases, inspect possible cues such as image frequency distributions, and compare diagnoses with different forms of explanation~\citep{p2478,p2325,p1453}.\label{sourcepara:097}

\inlinecase{097}{173}{Diagnosing background shortcuts}%
  {Which outcome counts as a false alarm when testing for a background shortcut?}%
  {The researchers first verified that a classifier relied on background blur. When investigators did not know the shortcut in advance, several explanation methods failed to reveal it reliably. Some attribution maps also flagged cues the classifier ignored. A diagnostic test needs to measure misses and false alarms together \citep[Abstract only]{p2225}.}%
  {lesson:8.1.1}

Moving from a local explanation to a population error requires a grouping rule. Human-readable properties can define a high-error subgroup. New examples test whether errors recur under the same conditions and whether repairs help. Under a deployment shift, stratified decompositions can localize performance gaps and quantify estimation uncertainty. These estimates help set priorities for further investigation~\citep{p1618,p1141,p1467}.

Similar output errors can have distinct causes. A diffusion model might reproduce training examples. A language model might favor a frequent yet false word association or continue supplying details about an entity it failed to recognize. The relevant checks concern generation conditions, training text and internal entity representations respectively~\citep{p1588,p1095,p1119}. For questions with external evidence, also examine whether the model retrieves information from context and how it weighs that text against knowledge stored in its parameters~\citep{p1191,p1187}.

For video questions about social scenes and multihop image--text retrieval, examine access to the relevant frames, timely identification of entities and retrieval of the needed knowledge during reasoning~\citep{p1328,p1079}. A strong diagnosis predicts errors in the next batch before inspecting it. Specify which intervention should remove the failure and which unrelated edits should preserve the output, then evaluate both predictions on held-out examples.\label{sourcepara:098}

\inlinecase{098}{174}{Retrieving facts from images}%
  {Why might recognizing an object in a late layer leave little room for factual recall?}%
  {Answering a visual knowledge question requires identifying an object and retrieving facts about it. Eleven of fourteen vision-language models recalled facts less effectively than their original language models. An analysis of selected models suggests that late recognition can leave too few layers to access the relevant knowledge \citep[Abstract only]{p1079}.}%
  {lesson:8.1.1}

\tryit{H01}%
  {1}%
  {Finding a diffuse cue}%
  {Stratify a review by environment and include typical successes as well as failures. At fixed cost this should uncover diffuse shortcuts such as blur more often than reviewing the largest losses, since cues often help on common cases. \citep{p2225,p2128}}%
  {Blind reviewers to patch, blur and null conditions. Confirm proposed cues by independent swaps. Measure recall at fixed false alarms.}%
  {The advantage requires known patch locations.}

\subsection{Optimizing an attribution and changing model dependence}\label{read:37}\label{lesson:8.2}

The quantity being penalized matters. Ross and Doshi-Velez~\citep{p2891} examined how broadly reducing input sensitivity affects robustness and used human judgments to assess whether errors better matched perceptual intuition. This regularizer requires fewer location annotations but leaves unspecified which changes the model should preserve. If both approaches concentrate gradient maps, compare responses to the same input changes to distinguish general local smoothing from selective suppression of a shortcut.

Output choice changes gradient scale. Given a binary score $s$ and probability $p=\sigma(s)$, the chain rule gives
\[
 \nabla_x p=p(1-p)\nabla_x s,\qquad
 \nabla_x\{\log p+\log(1-p)\}=(1-2p)\nabla_x s .
\]
The vector $\nabla_x$ collects derivatives over input coordinates and $1-p$ is the probability of the other class. At extreme confidence, the probability gradient can be small while the log-probability sum still carries information about changes in score. Near the decision boundary, derivatives from the two classes can cancel in the latter expression. A smaller penalized derivative therefore gives little assurance about replacing an entire background. Ross et al.~\citep{p2944} used different derivatives in the loss and some visualizations, a distinction to keep in view when comparing maps before and after training.

Chen et al.~\citep{p2775} incorporated integrated gradients into a robust optimization objective, linking neighborhood variation in attribution to prediction robustness. Walker et al.~\citep{p1685} studied saturation in path attribution. They adjusted integration weights according to how rapidly the output changed along a path and compared methods on ImageNet insertion and deletion metrics. Reweighting can improve an attribution estimate while keeping the classifier fixed. Robust training changes parameters and can move the decision boundary. Using the training attribution function as the sole evaluation criterion can obscure this difference.

Discrete rationales raise a similar difficulty. Oosterhuis et al.~\citep{p1425} formalized label leakage and feature leakage in local feature selection. The pattern of selected positions can itself encode information.\label{sourcepara:099}

\inlinecase{099}{37}{Information in the selection pattern}%
  {If both displays reveal a one, how can the selected position give away the sum?}%
  {Consider adding two bits. For input (1, 1), the selector reveals only the first bit. For (0, 1), it reveals only the second. Both displays show a 1, yet its position distinguishes sums of 2 and 1. Counting visible values understates the information conveyed \citep[Table 1]{p1425}.}%
  {lesson:8.2}

Liu et al.~\citep{p838} showed how a jointly trained rationale generator and predictor can create correlations through selection bias even in the absence of a corresponding semantic relation in the original data. Success using only retained spans may reflect their content or information transmitted by the selector. Test generalization under a changed selection rule to help separate these explanations.\label{sourcepara:100}

\inlinecase{100}{38}{Selection bias in text rationales}%
  {Which classifier reads the same short beer reviews more accurately?}%
  {For beer aroma reviews, a selector constrained only by length retained about a tenth of each text. A classifier trained on those snippets reached roughly 95\% accuracy. One trained on full reviews reached about 58\% on the same snippets. High accuracy alone cannot establish that the snippets express sentiment \citep[Fig. 3a and accompanying analysis]{p838}.}%
  {lesson:8.2}

\tryit{H07}%
  {7}%
  {Saturation and finite edits}%
  {A probability-gradient penalty may be satisfied through saturation. On confident examples it should leave larger finite edit effects than a class-margin penalty. \citep{p2944,p1818}}%
  {Match capacity and validation accuracy. Stratify by confidence, apply the same temperature calibration and measure label flips and margins after a background swap.}%
  {Finite effects are equivalent after calibration with saturated cases retained.}

\subsection{Lab on shortcut substitution}\label{sim}\label{lesson:8.3}
\objective{Predict the effect of suppressing a spurious cue, then check how the answer changes with the test environment.}
\remark{Use $C$ for shape, $A$ for the watermark and $B$ for background. Training and test signals are $\mu$ and $\nu$. The matrix $P$ weights gradient penalties and $q$ sets the mixture of environments. Compare the background flip rate $T_B$ for the two models before interpreting the difference $\Delta_B$.}

\subsubsection{Solve the population problem}\label{lesson:8.3.1}
Imagine a classifier with a stable shape signal $C$, a watermark $A$ and a background $B$. No images enter this simulation. A label $Y$ takes values $-1$ and $+1$ with equal probability. Draw $X=(C,A,B)^\top=Y\mu+\varepsilon$, where $\mu=(0.85,1.60,0.70)^\top$ gives training signal strengths. The noise $\varepsilon\sim\mathcal N(0,I)$ is independent of $Y$, with identity covariance $I$. Classify by the sign of the linear score $w^\top X$, where $w$ is a weight vector.

The score gradient with respect to $X$ is $w$. A nonnegative diagonal matrix $P$ therefore imposes coordinate-specific gradient penalties in the objective $\mathbb E(Y-w^\top X)^2+w^\top P w$. Set its derivative to zero. Since $\mathbb E[XY]=\mu$ and $\mathbb E[XX^\top]=I+\mu\mu^\top$, the normal equations and their solution are
\begin{equation}
 (I+P+\mu\mu^\top)w=\mu,\qquad
 w=\frac{(I+P)^{-1}\mu}{1+\mu^\top(I+P)^{-1}\mu} .
 \label{eq:population}
\end{equation}
Verify the solution by multiplication. At test time replace $\mu$ by a signal vector $\nu$. The signed score $Yw^\top X$ is Gaussian with mean $w^\top\nu$ and standard deviation $\|w\|_2$. Accuracy is $\Phi(w^\top\nu/\|w\|_2)$, where $\Phi$ is the standard normal cumulative distribution function.

\lead{Predict before running.} Increase only the watermark penalty $P_{AA}$ to 9. Its numerator shrinks, but the common denominator also falls. The weights on shape and background rise. In numbers, $w_A$ falls from 0.335 to 0.065 while $w_B$ rises from 0.147 to 0.284. Equal penalties on every coordinate shorten the vector while preserving its direction, so classification accuracy is unchanged.

\begin{localfigure}\centering
\includegraphics[width=\linewidth]{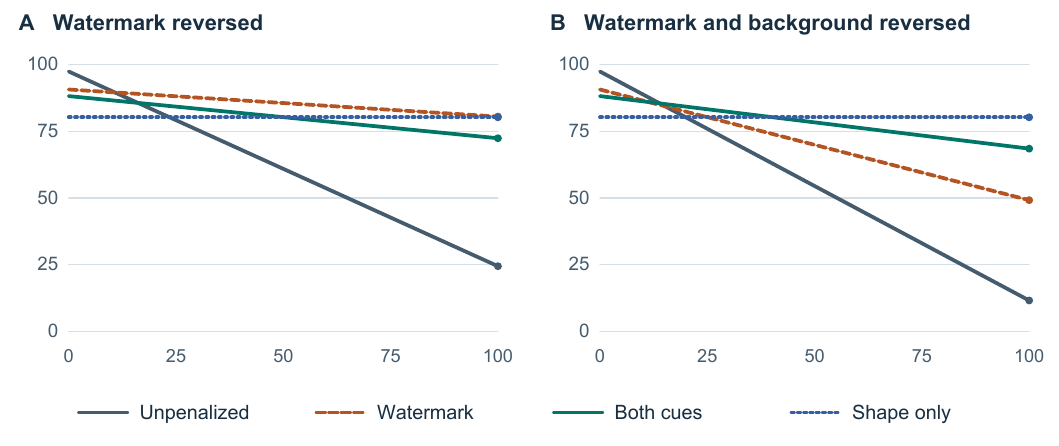}
\caption{Analytical accuracy in percent (vertical) as the proportion of reversed test examples grows from 0 to 100\% (horizontal). The left panel reverses $A$ and the right reverses $A$ and $B$. Each penalized coordinate has penalty 9.}\label{fig:shift}
\end{localfigure}

Let $q$ be the probability of drawing from the double reversal and $1-q$ the probability of the training environment. Each rule's accuracy is the corresponding weighted mean. Of the four plotted rules, the unpenalized rule leads until $q$ reaches about 13.93\%, followed by the double penalty until 40.34\%, then shape alone. Penalizing only $A$ never leads under that mixture. With only $A$ reversed, the single penalty beats the double penalty throughout. These crossings depend on the candidate set and equal error costs.

\lead{Does every crossing change the best rule?} Let $b_i$ and $t_i$ be the accuracies of rule $i$ on the training and reversed environments. Its mixture accuracy is $b_i+q(t_i-b_i)$. Write $g=b_i-b_j$ for the initial advantage over $j$. If the lines have different slopes, they meet at
\[
 q_{ij}=\frac{g}{g+t_j-t_i}.
\]
Retain crossings in $[0,1]$. Two tied rules can both be worse than a third rule. To see why this matters, start with the right panel of Figure~\ref{fig:shift}. The four comparisons below follow the same pairs as \lablink{4}. ERM denotes empirical risk minimization without a penalty. The labels A and AB identify the penalized coordinates. Each row evaluates all four rules at the unrounded crossing.

{\TableStyle{1.56}{5}
\begin{tabularx}{\linewidth}{P{.22\linewidth}R{.109\linewidth}NNNN}
\TopBand
\HeadStrut\ColHead{Rules tied} & \ColHead{Shift (\%)} & \ColHead{ERM} & \ColHead{A} & \ColHead{AB} & \ColHead{Shape}\\
\RowKey{A and AB} & 11.35 & \RowKey{87.65} & 85.95 & 85.95 & 80.23\\
\RowKey{ERM and AB} & 13.93 & \RowKey{85.44} & 84.87 & \RowKey{85.44} & 80.23\\
\RowKey{ERM and A} & 15.20 & 84.35 & 84.35 & \RowKey{85.19} & 80.23\\
\RowKey{AB and shape} & 40.34 & 62.76 & 73.92 & \RowKey{80.23} & \RowKey{80.23}\\
\EndBand
\end{tabularx}\par}
\remark{Accuracies in percent for a double reversal. Bold entries mark the highest accuracy in each row.}

Read the first and third rows together. At $11.35\%$, AB catches A while ERM still leads. By the time A catches ERM at $15.20\%$, AB has passed them both. This is why a comparison between the original model and the watermark penalty alone can recommend a repair that never wins among the four candidates.

\lead{Predict the next run.} Hold the frequency of reversal at $30\%$ and change only whether the background reverses too. Which information about the deployment environment would you need before choosing a penalty? Check both predictions in \lablink{4}.

\begin{program}{lab4}{Lab 4}{Which shortcut reverses?}{labs.py}
{Fix $q$ at 0.30 for both tests. In equation~\eqref{eq:population} the denominator is positive, so each rule can use the numerator alone to classify. The penalty 9 divides a selected coordinate by 10. The shape-only rule discards both nuisance coordinates.}
\begin{verbatim}
from math import sqrt
from statistics import NormalDist

def shortcuts(q=0.30):
    assert 0 <= q <= 1
    mu = (0.85, 1.60, 0.70)
    rules = {"ERM": mu, "A": (0.85, 0.16, 0.70),
             "AB": (0.85, 0.16, 0.07), "shape": (1, 0, 0)}
    def accuracy(w, signal):
        mean = sum(x*y for x, y in zip(w, signal))
        sd = sqrt(sum(x*x for x in w))
        return NormalDist().cdf(mean / sd)
    base = {k: accuracy(w, mu) for k, w in rules.items()}
    for flip in ("A", "AB"):
        nu = (0.85, -1.60, 0.70 if flip == "A" else -0.70)
        test = {k: accuracy(w, nu) for k, w in rules.items()}
        acc = {k: (1-q)*base[k] + q*test[k] for k in rules}
        winner = max(acc, key=acc.get)
        print(flip, [round(100*v, 2) for v in acc.values()], winner)
        for a, b in [("ERM","A"), ("A","AB"),
                     ("ERM","AB"), ("AB","shape")]:
            gap = base[a] - base[b]
            t = gap / (gap + test[b] - test[a])
            if 0 <= t <= 1:
                print(a, b, f"{100*t:.2f}%")

if __name__ == "__main__":
    shortcuts()
\end{verbatim}
\readout{Read each row in the order ERM, watermark penalty, double penalty and shape alone. With only $A$ reversed the accuracies are $75.49$, $\mathbf{87.61}$, $83.44$ and $80.23\%$. With both cues reversed they are $71.64$, $78.21$, $\mathbf{82.27}$ and $80.23\%$.}
{Read each printed percentage as a pairwise crossing. The double reversal gives four crossings but only two changes at the top. Try $q=0.10$ and $q=0.50$ to check which rule wins on either side.}
\end{program}

\subsubsection{Check finite training samples}\label{lesson:8.3.2}
The experiment in \runlink{1} and \runlink{2} fits six rules to the same 400 examples for each seed from 0 to 199. We score each fitted rule against a known test distribution. The order statistics in Table~\ref{tab:simulation} capture variation across training samples. The test probabilities are computed analytically.

\begin{localtable}\centering\slim
\caption{Accuracy in percentage points for both penalties minus the watermark penalty. Columns give the mean and two order statistics.}\label{tab:simulation}
{\TableStyle{1.27}{5}
\begin{tabularx}{\linewidth}{P{.354\linewidth}NNN}
\TopBand
\HeadStrut\ColHead{Test environment} & \ColHead{Paired mean} & \ColHead{5th} & \ColHead{196th}\\
\RowKey{Training distribution} & $-2.45$ & $-3.24$ & $-1.30$\\
\RowKey{Watermark reversed} & $-8.05$ & $-9.35$ & $-6.88$\\
\RowKey{Both reversed} & $18.96$ & $14.61$ & $23.65$\\
\RowKey{Both uninformative} & $5.46$ & $3.39$ & $8.01$\\
\EndBand
\end{tabularx}}\end{localtable}

The calculation assumes known cues, a linear score and equal noise variance. The test mixture played no role in fitting the six rules. How often such substitution occurs in learned representations remains open.

\begin{program}{sim1}{Part 1}{From a penalty to a prediction}{shortcut.py}
{This is the first half of the simulation. Run it before \runlink{2}. Let $m$ estimate $\mathbb{E}[XY]$ and $Q$ estimate $\mathbb{E}[XX^\top]$. To solve $(Q+P)w=m$, divide each pivot row by its diagonal entry and eliminate that column in the other rows. The matrices in this example are positive definite.}
\begin{verbatim}
from math import sqrt
from statistics import NormalDist

mu = (0.85, 1.60, 0.70)
tests = [mu, (0.85, -1.60, 0.70), (0.85, -1.60, -0.70), (0.85, 0, 0)]
penalties = {"ERM": (0, 0, 0), "uniform": (9, 9, 9),
             "A": (0, 9, 0), "AB": (0, 9, 9),
             "C": (9, 0, 0), "B": (0, 0, 9)}

def dot(u, v):
    return sum(x*y for x, y in zip(u, v))

def solve(M, b):
    rows = [list(row) + [v] for row, v in zip(M, b)]
    for i in range(3):
        pivot = rows[i][i]
        assert pivot > 0
        rows[i] = [v / pivot for v in rows[i]]
        for j in range(3):
            if i != j:
                factor = rows[j][i]
                rows[j] = [x - factor*y
                           for x, y in zip(rows[j], rows[i])]
    return [row[3] for row in rows]

def estimate(m, Q, penalty):
    M = [row[:] for row in Q]
    for i in range(3):
        M[i][i] += penalty[i]
    w = solve(M, m)
    length = sqrt(dot(w, w))
    acc = [NormalDist().cdf(dot(w, v) / length) for v in tests]
    return w + acc + [abs(w[2]) / length]

Q = [[x*y + (i == j) for j, y in enumerate(mu)]
     for i, x in enumerate(mu)]
pop = {k: estimate(mu, Q, p) for k, p in penalties.items()}
pop["stable_only"] = [1., 0., 0.] + [NormalDist().cdf(mu[0])]*4 + [0.]
assert abs(pop["ERM"][3] - pop["uniform"][3]) < 1e-12
if __name__ == "__main__":
    for k, row in pop.items():
        print(k, [round(v, 5) for v in row])
\end{verbatim}
\readout{The first three entries are $w_C,w_A,w_B$. Entries 3 through 6, counting from zero, give the four test accuracies in Table~\ref{tab:simulation} order. The last entry is $|w_B|/\|w\|_2$.}
{Compare \texttt{ERM} with \texttt{A}. The absolute background weight rises from $0.14667$ to $0.28357$. The assertion checks that a uniform penalty leaves population accuracy unchanged. Use these variables in \runlink{2}. The row \texttt{stable\_only} is a fixed shape-only reference. It never uses the training draws.}
\end{program}

\begin{program}{sim2}{Part 2}{Compare fits on the same samples}{shortcut.py}
{Continue from \runlink{1} in the same Python session. Multiplying $X$ by $Y$ gives three independent unit-variance Gaussian coordinates with mean vector $\mu$. Since $Y^2=1$, the cross-products of these draws also estimate $Q$. Draw once per seed and share that sample across all six models.}
\begin{verbatim}
import csv
import random
from statistics import mean

def sample(seed, n=400):
    rng = random.Random(seed)
    xy = [[rng.gauss(t, 1) for _ in range(n)] for t in mu]
    return list(map(mean, xy)), [[dot(x, y)/n for y in xy] for x in xy]

def experiment():
    draws = [sample(i) for i in range(200)]
    runs = {k: [estimate(m, Q, p) for m, Q in draws]
            for k, p in penalties.items()}
    for j in (3, 4, 5, 6):
        for a, b in [("A", "ERM"), ("AB", "A"), ("AB", "ERM")]:
            pairs = zip(runs[a], runs[b])
            d = sorted(100*(x[j] - y[j]) for x, y in pairs)
            print(j, a, b, f"{mean(d):.2f} {d[4]:.2f} {d[195]:.2f}")
    pairs = zip(runs["A"], runs["ERM"])
    print("Background weight grew", mean(abs(x[2]) > abs(y[2])
                                         for x, y in pairs))
    return runs

def save(runs, path):
    with open(path, "w", newline="", encoding="utf-8-sig") as stream:
        out = csv.writer(stream)
        out.writerow(["method", "seed", "w_C", "w_A", "w_B", "ID",
                      "flip_A", "flip_AB", "no_shortcut", "relative_B"])
        for key, row in pop.items():
            out.writerow([key, "population", *row])
            for i, values in enumerate(runs.get(key, [])):
                out.writerow([key, i, *values])

if __name__ == "__main__":
    results = experiment()
    # Uncomment the next line to export all 1,207 rows.
    # save(results, "simulation.csv")
\end{verbatim}
\readout{For \texttt{5 AB A}, the paired accuracy gain is $18.96$ points, with ordered values $14.61$ and $23.65$ at ranks 5 and 196. For \texttt{4 AB A} the mean is $-8.05$ points. The environment index selects entries 3 through 6 of each result, counting from zero.}
{Subtract within each seed before sorting. Sorting each list first would compare different training sets. The watermark penalty raised the absolute background weight in all 200 draws. The optional export contains seven population rows and $6\times200$ fitted rows.}
\end{program}

\subsubsection{Take the prediction to new data}\label{lesson:8.3.3}
Normalized background attribution can grow mechanically when watermark attribution shrinks. Test absolute behavior by varying watermark $a$ and background $b$ independently for each subject $i$. Let $h_m(i,a,b)$ be the label from model $m$, with $a,b\in\{0,1\}$. For $n$ subjects compute
\begin{equation}
\begin{aligned}
T_B(m)&=\frac{1}{2n}\sum_{i=1}^n\sum_{a=0}^{1}
 \mathbf 1\{h_m(i,a,1)\ne h_m(i,a,0)\},\\
\Delta_B&=T_B(m_{\rm target})-T_B(m_{\rm global}).
\end{aligned}
\end{equation}
The indicator $\mathbf 1$ equals one for a class change and zero otherwise. $T_B$ averages background flips across both watermark states. $\Delta_B$ compares a targeted penalty with a global one. First check that watermark flips decrease, then evaluate $\Delta_B$ and error at new sites. Resample subjects, keeping all four variants together. If only the margin changes, limit the claim to score sensitivity. Validate that edits preserve the subject. Test this prediction in hypothesis~\hyperref[H06]{H06}.

\checkpoint{A test sample mixes training cases with 30\% double reversals. Which plotted rule should you select under equal error costs?}{The double penalty leads between 13.93\% and 40.34\%. The conclusion can change if the background remains reliable. Compare both shifts in \lablink{4}.}

\tryit{H06}%
  {6}%
  {Replacing one shortcut with another}%
  {Suppressing a visible watermark may redirect reliance to texture, especially when each cue separately predicts the label. \citep{p2944,p2128}}%
  {Vary the reliability of both cues independently. Swap each before and after training. Compare texture effects and double-reversal errors with matched global regularization.}%
  {Both effects consistently decline together when the watermark loses influence.}

\subsection{Predictive gains and information leakage in concept models}\label{read:39}\label{lesson:8.4}

A concept bottleneck connects predicted high-level attributes to the final classification. Independent training teaches the decision module to predict from true concepts. Sequential training exposes it to the errors of a frozen concept predictor. Joint training lets task loss change concept representations. Multitask learning also uses concept labels but lets the classifier read other information from a shared representation. A multitask baseline given the same attributes helps isolate the cost of forcing decisions through the concept layer.

Koh et al.~\citep{p2581} described 200 bird species in CUB using 112 binary attributes, taking a species-level majority vote to address noisy attributes. Without test-time correction, class error rates were $24.0\%$ for independent training, $24.3\%$ for sequential training and $19.9\%$ for joint training. The standard end-to-end model achieved $17.5\%$ and the multitask model $16.2\%$. Joint training narrowed the gap to the standard model. The multitask result shows why access to attribute information and a mandatory attribute pathway merit separate controls. On knee image grading the ordering changed. Root mean squared errors were $0.418$ for the joint bottleneck and $0.441$ for the standard model. Both the annotation unit and outcome changed, from species-level concepts and multiclass classification to individual annotations and ordinal grading. The difference cannot isolate annotation granularity alone.\label{sourcepara:101}

\inlinecase{101}{39}{Concept supervision under background shift}%
  {Which model makes fewer errors once the species-specific backgrounds are shuffled?}%
  {The authors cut birds out of photographs, assigned each species a fixed training background, then shuffled backgrounds at test time. The ordinary model made errors on 62.7\% of examples, compared with 48.2\% for a joint concept bottleneck. Learning attributes shared across species helped under this particular shift \citep[Sec. 7, Fig. 5 and Table 3]{p2581}.}%
  {lesson:8.4}

Soft representations create an additional information channel. Let $C$ be the annotated concepts, $Q$ the continuous predicted representation and $Y$ the task label. The extra information in $Q$ after observing $C$ is
\[
 I(Y;Q\mid C)=H(Y\mid C)-H(Y\mid C,Q)
\]
where $I$ denotes conditional mutual information and $H$ conditional entropy. The two entropies measure uncertainty about the label given the annotations alone and given both annotations and representation. Their difference equals the expected reduction in log loss for ideal conditional predictors. With finite data, fitting capacity and calibration errors also enter the observed loss difference. Interpreting residual information requires knowing how complete and reliable the annotations are and whether that information stays predictive after a shift.\label{sourcepara:102}

\inlinecase{102}{40}{Information hidden in probabilities}%
  {How can the order of two probabilities reveal the species when both binary attributes agree?}%
  {Cats and dogs both have fur and tails. In the paper's example, the model assigns slightly higher probability to fur than to a tail for cats and reverses that order for dogs. A downstream classifier can recover the species even though the two binary descriptions look identical \citep[Page 4, Leakage paragraph]{p2122}.}%
  {lesson:8.4}

Havasi et al.~\citep{p2122} compared soft joint and hard autoregressive bottlenecks on CUB. With concept loss weight $0.1$, the soft model achieved $82.7\%$ class accuracy and $47.9\%$ exact recovery of the entire concept set. The hard model achieved $81.7\%$ and $81.4\%$ respectively. Exact recovery cannot be converted directly to the average per-attribute error reported by Koh et al.~\citep{p2581}. Correction curves supply a sharper test. Replacing predicted concepts with true values hurt some soft models and helped the hard model. The soft model used a linear label predictor, while the hard model used a multilayer predictor and concept sampling. This comparison also varies predictor capacity and inference budget.

Espinosa Zarlenga~\citep{p3664} argued in a position paper that some extra information can preserve accuracy and responsiveness to interventions when concepts are incomplete. Under distribution shift, Espinosa Zarlenga et al.~\citep{p4881} found that relying on extra information can weaken corrections in some new environments. A central issue is whether the residual signal transfers. Original-environment accuracy alone can conceal shortcuts, while discarding every residual signal may eliminate useful compensation for incomplete labels.

\tryit{H12}%
  {12}%
  {Information lost in an edit}%
  {With missing concepts, soft values may carry extra predictive information tied to the environment. After a shift, overwriting a concept should more often damage a correct answer. \citep{p2122,p4881,p3664}}%
  {Cross completeness with environment at matched concept accuracy. Compare net repairs for hard values, probabilities and a separate residual channel.}%
  {Soft values retain the same advantage across environments or the extra information cannot be decoded.}

\subsection{Information budgets and training for concept interventions}\label{read:41}\label{lesson:8.5}

A correct attribute at test time supplies new information. In knee grading, Koh et al.~\citep{p2581} fixed a query order using validation data. Replacing two predicted concepts with true values lowered root mean squared error from above $0.4$ to about $0.3$. After all replacements the independent bottleneck outperformed sequential and joint training. This reversal fits the training distributions. The independent decision module had seen true concepts while the others learned statistical relations involving predicted attributes. The interventions used stored annotations, so their gains do not measure the net benefit of working with a human.

For a given decision module, gains also depend on where scarce human judgments are spent. Chauhan et al.~\citep{p2012} used both uncertainty about a concept and its effect on the task to order queries. On CUB, Shin et al.~\citep{p1784} found that random selection required 43 individual corrections per example to halve task error, compared with 12 for uncertainty priority. When correcting groups of concepts, the corresponding counts were 11 and 7 out of 28 groups. A single answer about color may rule out several mutually exclusive attributes. Savings in individual queries need not translate proportionally to savings in labor.\label{sourcepara:103}

\inlinecase{103}{41}{Choosing which concept to ask about}%
  {With two questions per bird, which attributes does the model ask about for each photograph?}%
  {For one misclassified bird photograph, the model asked first about the breast pattern and then about leg color. For a fish crow, it asked about bill shape and wing shape. With the same budget of two answers, the model sought different clues for different images \citep[Fig. 6]{p1881}.}%
  {lesson:8.5}

Espinosa Zarlenga et al.~\citep{p1881} trained concept embedding models on sequences of interventions, changing how the decision module responds to corrections. Before intervention, the ordinary CUB model achieved $79.00\%$ accuracy and an intervention-aware model with trajectory loss weight one achieved $78.03\%$. The latter gained an advantage as random corrections accumulated. A shared random query policy separates training effects from each model's choice of concepts. The authors also selected training hyperparameters using validation intervention curves. A point estimate for one weight without correction and a tuned intervention curve describe different conditions.\label{sourcepara:104}

\inlinecase{104}{42}{When concept correction hurts}%
  {Which training regimes show higher task error after receiving the annotated attributes?}%
  {For skin lesion images, the researchers replaced predicted attributes with annotated values. Mean task error rose after correction for both sequentially and jointly trained models. A downstream classifier accustomed to the distribution of predicted values can make worse decisions even after receiving more accurate concepts \citep[Sec. 4.4, Fig. 6b]{p1784}.}%
  {lesson:8.5}

When people make mistakes, expected benefit includes losses from incorrect corrections. Pugnana et al.~\citep{p971} learned when to ask for help, balancing the system's judgment against outside advice. Vandenhirtz et al.~\citep{p1548} modeled the joint distribution of concepts so one answer could update several related attributes. This reduces repeated queries but can spread the effects of one wrong answer. Distinguish gains with ideal answers, net gains under realistic response errors and the computation required to simulate corrections during training.

Table~\ref{tab:concept} separates the final decision, the intermediate representation and the process of acquiring additional information. Even on the same CUB dataset these outcomes lack a common unit.

\begin{localtable}\centering
\caption{Three distinct endpoints in concept bottleneck studies. Each row compares conditions within one CUB experiment.}\label{tab:concept}
{\slim{\TableStyle{1.57}{4.3}
\begin{tabularx}{\linewidth}{P{.256\linewidth}P{.244\linewidth}LP{.189\linewidth}}
\TopBand
\HeadStrut\ColHead{Study} & \ColHead{Outcome} & \ColHead{Conditions} & \ColHead{Results}\\
\RowKey{Koh et al.}~\citep{p2581}, Table~1 & Class error & Joint vs. standard & 19.9\% vs. 17.5\%\\
\RowKey{Havasi et al.}~\citep{p2122}, Table~1 & Entire concept set correct & Soft joint vs. hard autoregressive & 47.9\% vs. 81.4\%\\
\RowKey{Shin et al.}~\citep{p1784}, Figure~3 & Corrections to halve error & Random vs. uncertainty & 43 vs. 12 concepts\\
\RowKey{Shin et al.}~\citep{p1784}, Figure~5a & Group queries to halve error & Random vs. uncertainty & 11 vs. 7 groups\\
\EndBand
\end{tabularx}}}\end{localtable}

\tryit{H13}%
  {13}%
  {Joint concept correction}%
  {Editing one of two dependent concepts can create rare combinations. Constrained joint edits should become more valuable as dependence increases. \citep{p1881,p1591}}%
  {Use independent and mutually exclusive concepts. At equal cost compare single edits, constrained joint edits and random groups. Count illegal states and task errors.}%
  {Joint edits eliminate illegal states without reducing task errors.}

\subsection{Using training data attribution to repair errors}\label{read:43}\label{lesson:8.6}

Start by defining what an influence ranking predicts. Let $\widehat\theta$ be an isolated local minimum of empirical risk with invertible Hessian $H$. Under local differentiability, adding weight $\epsilon$ to the loss of training example $i$ has the following first-order effect on an evaluation loss $V$
\[
 \left.\frac{d V(\widehat\theta_\epsilon)}{d\epsilon}\right|_{\epsilon=0}
 =-\nabla_\theta V(\widehat\theta)^\top H^{-1}
   \nabla_\theta\ell_i(\widehat\theta).
\]
Here $\widehat\theta_\epsilon$ is the reweighted local solution, $\ell_i$ the example loss and $H^{-1}$ the inverse Hessian. Both gradients are evaluated at the original parameters. The derivative on the left measures how $V$ responds just as the weight begins to change.

Koh and Liang~\citep{p2918} chose the training example's own loss as $V$ to prioritize review by self-influence. They used bag-of-words logistic regression on Enron1 spam classification, randomly flipped $10\%$ of training labels and compared self-influence, training loss and random rankings over 40 repetitions. Simulated review corrected only genuinely flipped labels. With limited review, self-influence recovered more errors and improved performance after retraining. Ranking required no test labels. Verifying a label still depended on the original truth retained by the experimenters.

On CIFAR-10, Pruthi et al.~\citep{p2618} changed $10\%$ of training labels to the highest-scoring wrong class under a clean model. ResNet-56 test accuracy fell from $93.4\%$ to $87.0\%$. Using several checkpoints, TracInCP recovered over $80\%$ of mislabeled examples within the first $20\%$ reviewed. Influence functions and representer points recovered under $50\%$ at that budget. The review fraction counts all training records, while recall counts all mislabeled records. Separate accuracy results after correction distinguish detection from predictive benefit. Both influence functions and TracInCP used last-layer parameters, with the latter also using training history. The comparison favors trajectory information under this noise process and checkpoint budget. It leaves open which method performs best at equal storage and total computation.\label{sourcepara:105}

\inlinecase{105}{43}{Checking training coverage}%
  {How does the test microphone differ from the three training examples that support its class?}%
  {The model classified a microphone as an adhesive bandage. The three training images most supportive of the correct class all showed different microphone designs from the test image. The result suggests collecting examples of the missing design. Whether those additions correct the error requires another experiment \citep[Sec. 5.3, Fig. 4, first row]{p2618}.}%
  {lesson:8.6}

An effective review queue need not predict the outcome of lengthy retraining. Basu et al.~\citep{p2451} found influence estimates sensitive to depth, regularization and the test example. Across training runs, Nguyen et al.~\citep{p1830} found that initialization and batch composition can swamp individual effects. Schioppa et al.~\citep{p1920} held checkpoints and batch order fixed, reduced one example's weight and compared predicted influence with measured loss differences over subsequent updates. On BERT, initial correlations rapidly decayed toward zero. On ResNet they started lower and declined further. Predicting a future optimization path is more demanding than concentrating mislabeled records at the front of a queue.

The same study found a short-range use for influence scores. Schioppa et al.~\citep{p1920} selected 50 influential examples and attempted to repair a known test error in at most 50 fine-tuning updates. On binary SST-2, relabeling examples supporting the error or fine-tuning on opponents of the current prediction outperformed random baselines. On multiclass CIFAR-10, only $54\%$ of opposing examples had the desired correct label, and increasing their weight failed to produce the same benefit. Opposition to one wrong class becomes less informative as the number of alternatives grows.\label{sourcepara:106}

\inlinecase{106}{44}{Training examples with opposing influence}%
  {Which details connect the artist biographies to the politician's entry?}%
  {For a biography of former Spanish prime minister Manuel Azaña, researchers filtered misclassified training entries and traced examples opposing the officeholder label. The leading three were artist biographies that also mentioned political roles or figures. Inspecting them reveals textual cues shared between the two categories \citep[Sec. 5.2, Table 1]{p2618}.}%
  {lesson:8.6}

Schioppa et al.~\citep{p1920} stressed that most original training labels in both datasets were already correct. Relabeling supporters with the test case's desired class could introduce errors into the training set. The experiment measures targeted editing ability. A change count on extra held-out examples also combines newly introduced errors with previously wrong predictions that were fixed. Across language model data selection, bias filtering and fact tracing, Jiao et al.~\citep{p970} found no uniformly dominant attribution method. The strongest evidence for repair concerns known distractions, reliable review and a specified intervention target. Automatic discovery, group benefits after long retraining and gains after charging for labor and computation remain sensitive to the experimental conditions.

\subsubsection{What counts as a training example's contribution?}\label{read:113}\label{lesson:8.6.1}

Writing a network output as a weighted combination of training activations distinguishes examples that support a prediction from those that suppress it. Local Jacobian expansions make rankings more sensitive to the test point. A generalized representer framework separates a training example's global weight from its similarity to the current query \citep{p2872,p2420,p1909}. Such decompositions describe the fitted model. Predicting the effect of removing data requires a retraining rule. For example, an approximation for gradient-boosted trees can hold tree structures fixed, excluding any effect of selecting new splits after removal \citep{p2855}.\label{sourcepara:107}

\inlinecase{107}{113}{Tracing negative training influence}%
  {What did the four training images have in common besides the antelope?}%
  {A model misclassified 12 antelope photographs as deer. Four training images repeatedly appeared among examples suppressing the antelope score. Each contained an antelope alongside another animal, such as a zebra or elephant, that received the sole label. Single-label supervision can obscure secondary objects \citep[Section 4.3 and Figure 5]{p2872}.}%
  {lesson:8.6.1}

Deleting a batch can magnify the error of a local linear approximation. First-order predictions have correlated well with measured group effects on several datasets, though a general guarantee is lacking. Second-order terms can account for larger parameter changes. In data cleaning, ranking the most influential batches and predicting the magnitude of the loss change after cleaning require separate checks \citep{p2771,p2598}.

The training trajectory provides another source of evidence. TracIn uses checkpoints to track how updates on a training example affect a target loss. HyDRA differentiates test loss with respect to example weights along the optimization path \citep{p2618,p2500}. When pretraining precedes fine-tuning, multistage influence functions trace downstream predictions back to pretraining examples. Approximate expansions balance the amount of optimization history retained against computation time \citep{p2642,p1561}.\label{sourcepara:108}

\inlinecase{108}{114}{Which homes count as neighbors?}%
  {Which supporting properties lie far from the home being valued in Palo Alto?}%
  {Training records supporting a Palo Alto house valuation came from other Bay Area locations and also from Los Angeles and expensive Santa Catalina Island. The model could draw on geographically distant examples. A search restricted to nearby homes would miss some of its supporting records \citep[Section 5.1]{p2618}.}%
  {lesson:8.6.1}

Datamodels learn a mapping from training subset membership to test outputs. Variation from initialization and batch composition can exceed the effect of one example. Repeated retraining provides an estimate of this background variation against which the reproducibility of an apparent effect can be judged \citep{p2092,p1830}.

\tryit{H14}%
  {14}%
  {Reviewing repeated templates}%
  {Repeated mislabeled templates lead a pointwise ranking to purchase the same information more than once. Reviewing diverse sources should help most under heavy duplication. \citep{p2771,p2618}}%
  {Vary duplication. Compare high influence, cluster representatives and high loss. Use identical correction propagation and measure errors on independent sources.}%
  {Greater review diversity brings no reduction on new sources.}

\subsubsection{Testable targets for data attribution at scale}\label{read:115}\label{lesson:8.6.2}

At least three sources of error matter at scale. The loss may resist decomposition by example. First-order estimates in a high-dimensional parameter space may understate removal effects. Numerical algorithms may approximate inverse Hessian--vector products poorly. Generalized influence functions, recalibration, and improved iterative solvers address these respective problems \citep{p846,p1057,p951}. Gradient compression, low-dimensional projections, and shared computational libraries support comparisons under matched resource limits \citep{p1003,p1492,p1552}.

When only the final model is available, its response to continued training measures present sensitivity to examples. Reconstructing the original training history would require additional evidence \citep{p996}. Low-rank fine-tuning offers parameter structure that simplifies influence estimation. For full fine-tuning, block approximations can trace effects to earlier stages. Time-series data impose a further requirement to preserve dependence between adjacent observations regardless of the available budget \citep{p1585,p1371,p1207}.

Small and large language models often exhibit correlated changes in predictions as their training data vary. This motivates inexpensive proxy models. Their usefulness still calls for task-specific checks on data selection, bias filtering, and tracing the source of facts \citep{p1196,p970}.\label{sourcepara:109}

\inlinecase{109}{115}{Paying for data selection}%
  {What test score did the extra computation buy compared with random selection?}%
  {For the same language model, selecting fine-tuning examples by gradient similarity scored 58.4 on a general knowledge test. Random selection averaged 60.2 across three runs. The gradient method required about 11 times the computation per run. Extra selection cost yielded no score advantage here \citep[Authors' version, Table 3]{p970}.}%
  {lesson:8.6.2}

Ranking images for an audit provides a different test of transfer across model sizes. Agreement now concerns which training images support or oppose a specific prediction.\label{sourcepara:110}

\inlinecase{110}{116}{Comparing rankings across scales}%
  {Which shark species tend to support or oppose the prediction across model sizes?}%
  {For a test image of a great white shark, models of different sizes ranked training images by helpful and harmful influence. Their lists overlapped substantially. Great whites often supported the prediction and tiger sharks opposed it. A smaller model could prioritize images for a larger model's audit \citep[Authors' version, Figure 7]{p1196}.}%
  {lesson:8.6.2}

In diffusion models, some choices with limited direct theoretical support have performed surprisingly well in experiments. Simulating the forgetting of generated images, estimating changes in the generation probability of a particular image, and comparing predictive distributions offer different validation targets \citep{p1608,p1484,p1146,p1117}. After deletion and retraining, reproducing one image and estimating how often an image category appears are distinct tests of influence.

\tryit{H15}%
  {15}%
  {When deletion harms a group}%
  {A validation set missing a minority group can make helpful examples from that group appear harmful. Influence-based deletion should then increase its risk. \citep{p2918,p2451}}%
  {Vary group representation. Delete, relabel or retain the same candidate pool. Measure worst-group risk on a balanced test and precision for actual mislabels.}%
  {Restoring representation fails to reduce the deletion bias.}

\checkpoint{A review of the top fifth of a training set recovers four fifths of all wrong labels. If 10\% of labels were wrong, what fraction of reviewed records were wrong?}{For 100 records, 10 labels were wrong and the review recovered eight of them in 20 records. Precision was 40\% and recall was 80\%. Whether correction improves a held-out classifier requires another measurement.}

\section{When explanation results transfer across domains}\label{domains}\label{lesson:9}
\objective{Identify what an intervention holds fixed, distinguish evidence that a task requires from evidence a model uses, and judge when an explanation result can transfer to a new setting.}

Mask a pixel and the model loses sight of part of an image. Remove an edge and the weights on neighboring messages may change as well. Delete a clinical test and the record also loses the fact that someone decided to order it. Each study can measure a drop in prediction accuracy, yet equally large drops can have different meanings.

To read such experiments, specify the reference evidence and then ask what else changed with the intervention. Paired images can preserve the linguistic cues in a question. A graph edit can alter several message paths at once. An action changes the states an agent will visit, and a missing observation can change what a model infers about the sampling process. The studies below isolate these issues by changing either the comparison or the evaluation target, often on the same data.

An applicant, a clinician and an engineer can receive the same form of explanation yet face very different decisions and costs of error. Several comparative studies in this chapter come from the 2023--2026 World Conference on Explainable Artificial Intelligence. They illustrate how explanations enter work in different settings. The selection emphasizes contrasts between tasks and does not support estimates of annual trends.

Table~\ref{tab:fields} proposes a control for each field. The lessons that follow put those controls alongside the evidence they would need to distinguish.

\begin{localtable}\centering\slim
\caption{Design exercise for each field. Method codes refer to Table~\ref{tab:counts}. These are proposed controls.}\label{tab:fields}
{\TableStyle{1.54}{4.5}
\begin{tabularx}{\linewidth}{P{.123\linewidth}lP{.255\linewidth}L}
\TopBand
\HeadStrut\ColHead{Field} & \ColHead{Codes} & \ColHead{Competing explanations} & \ColHead{Matched test and outcome}\\
\RowKey{Vision} & {\color{graytext}01, 05} & Shape or environment & Swap backgrounds for the same subject. Measure errors and matched parts.\\
\RowKey{Language} & {\color{graytext}06, 11} & Source or memory & Edit one fact. Check recall and answer updates.\\
\RowKey{Multimodal} & {\color{graytext}11, 14} & Entity or relationship & Swap object positions and test relations.\\
\RowKey{RL} & {\color{graytext}03, 14} & Action or future goal & Change the first move from the same state. Pair returns.\\
\RowKey{Robotics} & {\color{graytext}04} & Perception or planning & Substitute perception in simulation. Check trajectory and constraints.\\
\RowKey{Graphs} & {\color{graytext}01, 10} & Relation or degree & Rewire at fixed degree and compare paths.\\
\RowKey{Time series} & {\color{graytext}01, 02} & Event or measurement & Vary times and values separately. Measure warning lead time.\\
\RowKey{Audio} & {\color{graytext}01, 05} & Meaning or voice & Change the speaker for one sentence. Check errors and distortion.\\
\RowKey{Health} & {\color{graytext}05, 13} & Target or device & Hold out devices and sites. Check localization and false alarms.\\
\RowKey{Science} & {\color{graytext}07, 08} & Law or fitted term & Change initial conditions. Check extrapolation and conservation.\\
\RowKey{Retrieval} & {\color{graytext}02, 03} & Retrieval or ranking & Fix candidates or the scorer in turn. Measure exposure.\\
\RowKey{Society} & {\color{graytext}03, 13} & Score or opportunity & Cap action cost. Compare attainment across groups.\\
\RowKey{Privacy} & {\color{graytext}12, 13} & Benefit or disclosure & Redact synthetic fields. Compare comprehension with disclosure.\\
\RowKey{Planning} & {\color{graytext}03, 09} & Which resource binds? & Relax one constraint at a time and replan.\\
\RowKey{Logic} & {\color{graytext}09, 11} & Necessary premise? & Drop a premise and search for a counterexample or another proof.\\
\RowKey{Tabular} & {\color{graytext}08, 10} & Effect or proxy? & Remove singly or jointly. Check on natural observations.\\
\EndBand
\end{tabularx}}\end{localtable}

\symbols{domains}{Domains and evaluation metrics}{%
CV, NLP, RL & Computer vision, natural language processing, and reinforcement learning. In local graph aggregation, $L$ layers reach up to $L$ hops.\\
$F_1$, AUROC, AUPRC & Harmonic mean of precision and recall, area under the receiver operating characteristic curve, and area under the precision--recall curve.\\
}

\subsection{Recognizing an attribute and using it in multimodal answers}\label{read:45}\label{lesson:9.1}

A picture can contradict an answer that seems obvious from the question alone. Consider two renditions of the moon. Before comparing scores, identify the observation that would make a reader revise a familiar answer.\label{sourcepara:111}

\inlinecase{111}{45}{Visual evidence against a language prior}%
  {Which picture forces the answer to change while the question stays fixed?}%
  {ViLP pairs the same question about the moon's shape with different pictures. The wording favors a round answer, but one deliberately unusual image shows a hexagonal moon. The correct answer changes with the picture, testing whether success on familiar images depends on actually consulting visual evidence \citep[Fig. 1, benchmark criteria 1 and 2]{p4970}.}%
  {lesson:9.1}

Salin et al.\ \citep{p6463} fitted linear probes to representations from pretrained encoders and compared matched and mismatched images and text.\label{sourcepara:112}

\inlinecase{112}{46}{Different attributes, different reliance}%
  {Which word is hidden for the color test, and which relation is reversed for the spatial test?}%
  {A caption describes two men behind a tall black fence. Researchers masked black for color prediction or replaced behind with in front of for a truth judgment. Across examples, mismatching pictures and captions hurt color prediction much more. The two tasks depended differently on visual information \citep[Fig. 2 and Table 6]{p6463}.}%
  {lesson:9.1}

On UNITER, color word prediction fell from $86.27\%$ accuracy to $34.80\%$ when pairs were broken. Accuracy in judging the truth of spatial statements fell only from $55.92\%$ to $54.06\%$. The tasks have different label spaces. A more informative comparison uses the text-only baseline for each task. Mismatching pushed color prediction below that baseline. Even matched inputs failed to beat it for spatial judgments. Spatial information could be missing from the representation, or a linear probe at the chosen readout might have difficulty extracting it.\label{sourcepara:113}

\inlinecase{113}{77}{Swapping the image}%
  {Which probe loses more accuracy when the image is mismatched?}%
  {Mask a color word in a caption and train a probe to recover it. Supplying the wrong image reduced color accuracy from 86.27\% to 34.80\%. Accuracy on spatial statements fell only from 55.92\% to 54.06\%. The same intervention reveals different degrees of visual dependence \citep[Table 6]{p6463}.}%
  {lesson:9.1}

Luo et al.\ \citep{p4970} tested how images constrain answer selection in ViLP. Each question has three candidate answers and three images, each supporting a different answer. One answer fits the language prior and the other two require visual evidence. GPT-4o reached $66.17\%$ accuracy on this benchmark, which includes synthetic out-of-distribution images. Holding the wording fixed controls language cues within a group. The aggregate score still mixes cases in which the prior agrees with the image and cases in which they conflict. It cannot tell us what fraction of predictions relied on a language shortcut. Paired questions approach the model's final behavior more directly than a probe does, but errors can arise during perception or later integration of evidence.

Following an individual inference through the model narrows the possibilities. Liu et al.\ \citep{p4445} found cases in which deep attention concentrated on the annotated evidence region despite an incorrect answer. That rules out attention missing the region entirely. The model might still have misidentified the attribute inside it.\label{sourcepara:114}

\inlinecase{114}{78}{Locating visual evidence}%
  {Which two answer failures occur despite attention inside the evidence box?}%
  {A visual question answering model sometimes abstained or supplied details missing from the scene. Even then, attention in deeper layers could concentrate inside the annotated evidence box. Overlap locates the region receiving attention. It leaves open whether the model correctly interpreted the detail needed to answer \citep[Figures 3 and 4]{p4445}.}%
  {lesson:9.1}

Parcalabescu and Frank \citep{p1120} found that text generally contributed more in the decoders and tasks tested, yet images contributed more during explanation generation than during answer generation. Accurate visual details in the explanation could therefore reflect a fresh look at the image. Ma et al.\ \citep{p404} linked reasoning steps to specific evidence in 3D scenes and used paired scenes with different local relations. Recording changes in answers and rationales separately distinguishes a joint response from a revision of the rationale alone. Even a joint response leaves open whether the written reasoning mediated the answer.

\tryit{H24}%
  {24}%
  {Relations between objects}%
  {A heatmap can cover both objects even when their spatial relation is reversed. A directed relation should help people reject such answers more often than boxes alone. \citep{p4445,p404}}%
  {Balance left and right labels and text priors. Randomize boxes, directed arrows or irrelevant equal-ink arrows. Measure rejection among correctly localized cases.}%
  {Irrelevant arrows work equally well, suggesting a generic attention cue.}

\subsection{Reference subgraphs and fidelity to a graph predictor}\label{read:47}\label{lesson:9.2}

Where does a reference subgraph come from? GNNExplainer, introduced by Ying et al.\ \citep{p2766}, optimizes masks on structure and features to find a compact subgraph that preserves predictive information. In synthetic experiments, the researchers planted a motif that determined the node label. They evaluated edge rankings by treating edges inside the motif as positives and others as negatives.\label{sourcepara:115}

\inlinecase{115}{47}{A planted subgraph as reference}%
  {Which edges of the original house survive in the selected subgraph?}%
  {The authors embedded house-shaped subgraphs in a network and labeled nodes by their position at the roof, middle or base. Keeping only the edges selected by the explainer left a recognizable house. Because the researchers built the labeling structure, they could check which edges the explanation recovered \citep[Fig. 3, synthetic graphs]{p2766}.}%
  {lesson:9.2}

The generator and the trained network can use different evidence. If they agree, recovering the motif offers indirect evidence about the network. If the classifier relies on a correlated neighborhood statistic, an explanation faithful to it may depart from the generating rule.\label{sourcepara:116}

\inlinecase{116}{83}{Recovering an explanatory subgraph}%
  {Which nodes share a structural role even though they occupy different positions?}%
  {Researchers inserted a five-node house into a larger graph and labeled each node by its role in the roof, middle, base or surrounding graph. The explainer recovered the house by selecting neighboring edges. Planting the motif makes every selected edge independently checkable against a known structure \citep[Table 1 and Figure 3]{p2766}.}%
  {lesson:9.2}

A role label lets us compare the selected edges with a known answer. In a reply network, a central user may instead look important simply because many people reply to them. A useful control would compare the selected neighborhood with others of similar size and degree. If equally prominent hubs recur there, the picture alone offers little evidence of a distinctive discussion pattern.\label{sourcepara:117}

\inlinecase{117}{48}{Interpreting a reply network}%
  {Where do replies branch instead of converging on a few central users?}%
  {Each node in a forum reply graph represents a user. Edges selected for question-and-answer posts revealed two or three central users connected to many questioners. Discussion threads instead showed branching trees. These patterns admit plausible social interpretations, although no planted explanation establishes which edges are correct \citep[Fig. 4, qualitative analysis]{p2766}.}%
  {lesson:9.2}

Zheng et al.\ \citep{p1634} added and removed edges to generate candidate explanations at varying edit distances from a reference. They then asked whether fidelity metrics recovered the intended ordering. Deleting the entire proposed subgraph disrupts multiple message paths, so some prediction loss may reflect unfamiliar topology. The authors instead sampled edges within the explanation for deletion and averaged the response. On Tree-Cycles with a graph convolutional network, the mean Spearman correlation between the original deletion score and edit distance was $0.229$. The adjusted score gave $-0.990$, consistent with larger deletion effects for explanations closer to the reference. On Tree-Grid, however, the adjusted correlation was $-1.000$ for a graph convolutional network and $1.000$ for a graph isomorphism network. Changing the architecture reversed the ranking under the same reference and evaluation rule.\label{sourcepara:118}

\inlinecase{118}{84}{Testing edge deletion}%
  {Which model gives a positive correlation between edit distance and deletion effect?}%
  {For a grid attached to a tree, compare each explanation's edge edit distance from the grid with the prediction change after randomly deleting explanation edges. Rank correlation was $-$1.000 for a graph convolutional network and +1.000 for a graph isomorphism network. The model reversed the ranking \citep[Table 1]{p1634}.}%
  {lesson:9.2}

A very strict fidelity criterion can also remove the ability to distinguish among explanations. Azzolin et al.\ \citep{p1186} studied binary classification with assumptions including injective network mappings and perturbations that introduce no new elements. For an $L$-layer graph network using only local aggregation, a strictly faithful node explanation must then cover the entire $L$-hop neighborhood. The graph classification counterpart covers the whole graph. This result quantifies over every allowed perturbation. Sampled deletion estimates an average under a chosen distribution, which can still discriminate among local structures. There is a further complication. If a selector passes messages over the full graph before pruning, retained node states can carry information from discarded neighbors. A small displayed subgraph gives no guarantee that only its raw contents influenced the classifier.

\subsubsection{Connectivity and structural dependence in graph explanations}\label{read:117}\label{lesson:9.2.1}

Rewiring an unchanged set of nodes can change a graph network's prediction. PGExplainer shares parameters to reuse an explainer across instances. PGM-Explainer expresses dependence among relevant graph components through conditional probabilities. SubgraphX uses Monte Carlo tree search to find high-contribution subgraphs. The choice depends on whether the priority is reuse, dependence, or the structure responsible for a specific prediction \citep{p2645,p2646,p2362}.\label{sourcepara:119}

\inlinecase{119}{117}{Searching for connected subgraphs}%
  {Which planted structure is missing from the explanation of the misclassified graph?}%
  {Researchers planted houses and five-node cycles in synthetic graphs. In a correctly classified example, a connected subgraph search recovered the whole house. In a misclassified example, the explanation missed the planted cycle. The classifier may have based its decision on other edges in the neighborhood \citep[Figure 3]{p2362}.}%
  {lesson:9.2.1}

Treating nodes as freely combinable players can overvalue groups whose members cannot exchange messages. Structure-aware games incorporate topology into node scores. The Myerson--Taylor index further partitions node sets according to a specified connectivity criterion to measure higher-order interactions \citep{p2149,p1397}. Searching for relevant paths identifies possible routes of message passing. Matching across graphs identifies local structures shared by different inputs. Each supports a different claim about the source of a recurring pattern \citep{p1814,p1816}.\label{sourcepara:120}

\inlinecase{120}{118}{Which molecular motif distinguishes classes?}%
  {Which explanation captures both nitro groups rather than a common carbon ring?}%
  {On the same molecular graph, one explanation selected a carbon ring and part of a nitro group. Another recovered two complete nitro groups. Carbon rings occur frequently in both classes. A chemically recognizable structure may therefore provide little evidence for distinguishing the classes under study \citep[Table 2, MUTAG example]{p2645}.}%
  {lesson:9.2.1}

Feeding the explanation subgraph back to the original model can produce an input rarely encountered during training. In-distribution proxy graphs aim to reduce this shift. Perturbation benchmarks also test stability under noise. Graph regression adds the need to preserve ordering among continuous outputs, which a label-change test would miss \citep{p1406,p1600,p1536}.

Global methods can generate discriminative patterns favored by the model or cluster local subgraphs into concepts and learn logical combinations of them \citep{p1956,p1955}. In evolving graphs, static connectivity leaves out temporal order. Searching over subsets of events preceding a target event helps trace that event. Extracting recurrent temporal structures helps identify recurring patterns of interaction \citep{p1953,p1917}.

\subsubsection{Building structural evidence into graph prediction}\label{read:145}\label{lesson:9.2.2}

A graph model can expose the structures it uses when edges have a clear meaning. Graph kernel networks learn templates to compare with local subgraphs. Stochastic attention can suppress task-irrelevant information during training. A template reveals the pattern the model seeks, whereas a selection on a particular graph shows what information survived for that case \citep{p2271,p2098}.\label{sourcepara:121}

\inlinecase{121}{145}{What a graph filter matches}%
  {How do the learned rings differ in size from carbon rings in the input?}%
  {After training a molecular graph classifier, the authors removed low-importance edges from its learned graph filters. Many filters resembled rings, sometimes several small rings joined together. Their node counts differed from those of the carbon rings in the inputs. A structural match can tolerate differences in size \citep[Figure 2a]{p2271}.}%
  {lesson:9.2.2}

Reusable decision rules can enter message passing through trees or through logical reasoning learned inside a graph network. A different kind of tree repeatedly merges nodes to reveal structure at multiple resolutions. The distinction matters when reading a diagram. A decision tree records the conditions for a prediction. A hierarchy of merged nodes indicates whether the description concerns a local part or a larger functional unit \citep{p1602,p1035,p1136}.

Graph neural additive models visualize local and global contributions from attributes and topology. Later designs use random Fourier features to represent terms through kernels that include graph structure and node features. Before comparing the apparent contribution of an attribute across two nodes, check whether their neighborhoods give that attribute comparable contexts \citep{p1554,p1008}.

Without edge-level annotations, self-supervision can discover anomalous graphs and informative subgraphs together. Another strategy pretrains on synthetic graphs with known explanations and transfers to a real task. Both require independent checks of what the selected structures mean on the target data \citep{p1928,p1931}. Approximating the distribution of subgraphs can introduce response errors, and retaining redundant structure can make explanations inconsistent. A guarantee on how much an explanation changes under a limited number of edge edits addresses stability. Correct identification of the relevant structure requires separate evidence \citep{p1413,p911,p1182}.\label{sourcepara:122}

\inlinecase{122}{146}{Redundant subgraphs}%
  {Which edges survive a change of random seed, and what happens when models are combined?}%
  {Repeatedly training a network that selects its own explanatory subgraph can yield different edges on the same task. With a different random seed, another redundant structure may survive. Combining models reduced this instability. An edge retained in one run therefore has limited support as uniquely necessary evidence \citep[Abstract only]{p911}.}%
  {lesson:9.2.2}

\subsubsection{Explanatory units and structural constraints in graphs}\label{read:181}\label{lesson:9.2.3}

An edge supporting node classification, a path supporting a predicted relation and a subgraph describing a whole class each call for a different reference answer. Benchmarks with computable graph attributions and evaluation protocols for knowledge graph link prediction illustrate how a task determines the required granularity~\citep{p2619,p2249}.\label{sourcepara:123}

\inlinecase{123}{181}{Several valid locations}%
  {How many selections are valid when either benzene ring can establish the class?}%
  {A molecular classifier must detect whether a graph contains a benzene ring. For a molecule with two rings, the evaluation accepted the first ring, the second or both together. Restricting the reference to one set of atoms would incorrectly penalize an explanation that found the other valid location \citep[Figure 2, p. 5]{p2619}.}%
  {lesson:9.2.3}

Graph structure controls the paths along which information travels. By tracing attention through a computation tree, GAtt can distinguish different uses of one edge in successive rounds of propagation. On heterogeneous graphs, xPath breaks down node contributions by influence path. Relations with timestamps impose another constraint. TLogic learns rules from temporal random walks that respect the order of events~\citep{p1270,p2035,p2298}.\label{sourcepara:124}

\inlinecase{124}{182}{Rules for temporal reasoning}%
  {In what order must the earlier relations occur for the temporal rule to apply?}%
  {To forecast an event in a knowledge graph, the researchers looked for recurring sequences of timestamped relations and expressed them as rules. The rules remained useful on related datasets with shared vocabulary. Readers can inspect the order of earlier events that supports a proposed next event \citep[Abstract only]{p2298}.}%
  {lesson:9.2.3}

Changing just a few links may shift an explanation substantially. To distinguish a fragile explainer from the effects of evaluating implausible graphs, reweight for distribution shift and examine whether graph curvature methods improve stability and fidelity together~\citep{p1409,p1851,p1061}.

Structural perturbation and contrastive training can encourage evidence that is both sufficient and necessary. The smallest subgraph selected by a self-explaining model meets the definition of a prime implicant only for particular task families~\citep{p1720,p848}. Global rules also have different standards of evidence. GraphTrail fits Boolean formulas to predictions. Under restrictions including mean aggregation and nonnegative weights, other work proves that certain rules hold for a model. The former yields an empirical approximation, while the latter provides a conditional guarantee~\citep{p1501,p1071}.

\tryit{H21}%
  {21}%
  {The role of node degree}%
  {Removing one edge changes relative neighbor weights most at low degree. Degree-preserving rewiring should better recover the generating rule there. \citep{p1634,p1186}}%
  {Plant known motifs and confirm model use first. Match the number of changed edges and compare true-edge recall and unrelated false positives by degree.}%
  {Removing degree normalization leaves the gap unchanged. Check connectivity instead.}

\subsection{State sensitivity, policy preferences and human understanding}\label{read:49}\label{lesson:9.3}

An inference about long-term goals from a salient region in one state requires the local response to track a task-relevant relationship. Atrey et al.\ \citep{p2657} tested a familiar interpretation of Breakout. High saliency near a gap in a wall of bricks had been taken to mean that the agent aimed the ball at the tunnel. The authors shifted or mirrored the bricks in the simulator and changed the positions of the ball and paddle. Saliency did not reliably follow the tunnel. The simulator separated the geometry of the opening from its absolute screen location, weakening the case for a general aiming strategy. Whether the agent exploited a particular opening for gain still depends on its actions and the ensuing trajectory.\label{sourcepara:125}

\inlinecase{125}{79}{Testing a policy heatmap}%
  {Where should the highlight move if the agent tracks the opening?}%
  {A bright spot beside a gap in the brick wall suggests that a Breakout agent aims for a tunnel. Researchers shifted or reflected the wall. The highlight did not reliably follow the gap, leaving sensitivity to screen position as a competing explanation for the original heatmap \citep[Figures 1 and 3]{p2657}.}%
  {lesson:9.3}

Another test keeps the location of a display fixed and changes its contents. A stable map at that location could mask different sequences of decisions. Following the entire game reveals whether the change reaches the cumulative return.\label{sourcepara:126}

\inlinecase{126}{49}{Saliency and cumulative reward}%
  {Which measurement separates the three score interventions when their saliency traces look alike?}%
  {In the arcade game Amidar, researchers intervened on the displayed score, making it constant, decreasing or randomly varying. The interventions produced different cumulative rewards, yet saliency over the score region followed similar trajectories. Similar visual explanations can accompany quite different behavior over a game \citep[Case study 2, Fig. 4]{p2657}.}%
  {lesson:9.3}

Changing an action and changing a reward define different counterfactuals. COViz, from Amitai et al.\ \citep{p1673}, contrasts trajectories following the actual and alternative actions from the same state. Showing trajectories alongside decomposed rewards improved participants' judgments of agent preferences. Liu et al.\ \citep{p3258} varied the reward function in a grid world and estimated action values under each setting. They used the gap between maximum and mean action value to identify critical states, then compared states critical under both rewards. The first design shows consequences of a choice under a fixed goal. The second reveals how policy preferences change with the goal. Taking the intersection ensures a clear action preference for both policies but excludes states important under only one reward. Differences on that intersection cannot estimate the average effect across all reachable states.\label{sourcepara:127}

\inlinecase{127}{50}{Contrasting policy trajectories}%
  {After avoiding the same lava cell, which goal does each path approach?}%
  {Both policies start immediately left of a lava cell. Under one reward function, the agent moves up, then left, ultimately reaching the upper right goal. Under the other, it moves left, then down, toward the lower right goal. Avoiding the same obstacle can serve different objectives \citep[Figs. 5b and 5e]{p3258}.}%
  {lesson:9.3}

The outcome also depends on what people must judge. Anderson et al.\ \citep{p2838} assigned $124$ participants to four display conditions in a strategy game and coded their written descriptions of the agent's decision process. Here $p$ denotes the tail probability reported for each test. Participants shown both saliency maps and decomposed reward bars scored higher on the mental model measure than controls ($p=0.0052$). Pooling groups by access to reward bars yielded a significant difference ($p=0.0123$). Pooling by access to saliency maps fell short of the $0.05$ threshold ($p=0.0858$). Those tests neither compare the two effect sizes directly nor establish an interaction between displays. Together with COViz, the results support showing consequences and their value components for specific judgment tasks. Written descriptions leave transfer to behavior prediction in unfamiliar states untested.\label{sourcepara:128}

\inlinecase{128}{80}{Decomposing rewards}%
  {Which two displays include reward bars, regardless of heatmap access?}%
  {After watching a strategy agent, 124 participants described its decisions. Those shown bars for expected reward components gave better descriptions (p = 0.0123). Grouping participants by heatmap access yielded no significant difference (p = 0.0858). Predicting the next move would require another test \citep[Figures 6 and 7]{p2838}.}%
  {lesson:9.3}

\subsubsection{Policy languages and levels of control in reinforcement learning}\label{read:143}\label{lesson:9.3.1}

Restricting policies to a specified programming language makes their operations available for inspection. Programmatic reinforcement learning can use a trained neural policy to guide program search. Another approach learns a continuous space of programs and then uses rewards to search it. Neural guidance can also screen candidate logical rules before learning how to combine them. Three outcomes deserve separate scores here, namely imitation of the guide, return in the environment and generalization to new environments \citep{p2859,p2405,p1872}.\label{sourcepara:129}

\inlinecase{129}{143}{An executable driving rule}%
  {Which sensor controls the branch, and which readings determine acceleration?}%
  {A racing simulator supplies 29 sensor readings. The learned acceleration program uses two. It chooses a branch using the car's position relative to the track center, then computes acceleration from recent engine speeds. Reading the program identifies which measurements to inspect when checking a particular acceleration command \citep[Figure 2]{p2859}.}%
  {lesson:9.3.1}

A tree policy can emerge by adding actions to a Markov decision process that progressively narrow the ranges of state variables. Training can then use a complex function approximator while the resulting policy corresponds to a decision tree. Under partial observability, past observations may determine which branch to take. POETREE incorporates a recurrent representation of history into the tree, so the current observation alone cannot reconstruct every decision \citep{p2513,p2224}.

In continuous control, piecewise linear policies decompose a mapping into local controllers. Sparse mixtures can choose one expert per step. Both require readers to examine the local control law and the switching conditions, especially for jumps in action near a boundary \citep{p1616,p1316}. Over longer horizons, SkillTree selects discrete skills with a tree and leaves individual actions to a lower-level policy. LISA learns discrete skills from demonstrations paired with language. New combinations of instructions test whether the agent can reuse those skills \citep{p1315,p2159}.

Deployment determines what needs to be visible. Work on traffic signals tests transfer across intersections and execution with limited computing resources. Policies learned from historical records can present decision regions to domain specialists for review. Confidence in the estimated benefit of an offline policy also depends on which records dominate evaluation and whether those records represent the intended environment \citep{p1746,p2100,p2592}.\label{sourcepara:130}

\inlinecase{130}{144}{Transferring a traffic policy}%
  {Which traffic policy transfers better when the test city changes?}%
  {The researchers searched over small programs that control signals at intersections. They trained and tested in different cities. The program-based policy transferred better than the deep reinforcement learning baseline in this comparison. Cross-city testing probes whether a readable rule can handle traffic patterns beyond its training location \citep[Abstract only]{p1746}.}%
  {lesson:9.3.1}

\tryit{H23}%
  {23}%
  {Reward delay}%
  {As rewards arrive later, decomposing future rewards should help people anticipate a policy in new states more than a single-frame heatmap. Reading time may dominate with immediate rewards. \citep{p2838,p2657}}%
  {Fix policy and levels, vary timing while controlling discounting, and randomize interfaces. Compare action prediction accuracy and time by delay.}%
  {The gain occurs only in familiar states, suggesting memorization.}

\subsubsection{Alternative paths in graphs, time series, and continuous control}\label{read:131}\label{lesson:9.3.2}

A graph counterfactual needs an admissible edited graph as well as a changed prediction. Decision patterns from similar instances, generative models, and random graph processes offer distinct constraints on structural edits \citep{p2421,p2130,p1716}. Semantic graphs and in-distribution graph counterfactuals make the meaning of an edit and its support in real graphs explicit \citep{p1455,p703}. Moving from supervised classification to unsupervised node representations requires a criterion for how much and what kind of representation change qualifies as a counterfactual \citep{p1636}.\label{sourcepara:131}

\inlinecase{131}{131}{When edges change attributes}%
  {Which team attribute should change when a new collaboration is added?}%
  {A research team seeking funding is represented as a collaboration graph. In the paper's example, adding a collaboration should also affect team culture. Editing only the edge might yield a favorable prediction while leaving inconsistent team attributes. Plausible graph edits must respect these dependencies \citep[Figure 2 and accompanying example]{p2130}.}%
  {lesson:9.3.2}

Dynamic graphs distinguish events on the same edge at different times. CoDy and TemGX investigate historical events in dynamic or temporal graphs. COMRECGC studies edits shared across graphs \citep{p850,p603,p851}. A time-series predictor can generate its own counterfactuals, or a separate method can analyze an existing probabilistic forecaster \citep{p1819,p1941}. Constrained flow matching and multiobjective temporal counterfactuals incorporate continuity and relationships among variables into candidate selection \citep{p241,p660}.

To explain why an agent moved left, one can compare the consequences of actions or infer which outcomes an expert values from preferences \citep{p2439,p2458,p1378}. A new action also changes the state observed next. The analysis may therefore require multistep decisions, uncertain transitions, or continuous sequences of actions \citep{p2379,p2206,p1333}. Risk-sensitive policies further account for extreme costs. In structured prediction, the entire modified solution must satisfy the original constraints \citep{p1718,p1386}.\label{sourcepara:132}

\inlinecase{132}{132}{Inferring decision preferences}%
  {Which measurement carries the greatest estimated weight in the model of physicians' choices?}%
  {Using intensive care records, researchers estimated how patient measurements might evolve under different antibiotic decisions and inferred physicians' priorities. A decrease in temperature received the greatest estimated weight, followed by white blood cell count. This ordering describes past choices and cannot establish optimal treatment \citep[Section 5.2, Figure 4 and results]{p2458}.}%
  {lesson:9.3.2}

\subsection{Prediction updates and the observation process in time series}\label{read:51}\label{lesson:9.4}

Information may first appear at one instant and remain useful over many steps. Ismail et al.\ \citep{p2611} constructed $70$ synthetic datasets from seven generating processes. Several saliency methods identified relevant times while also scoring irrelevant variables highly at those times. The authors first estimated time-step importance and then resolved variable contributions within selected steps. Crabbé and van der Schaar \citep{p2348} jointly optimized a mask over time and variables. In a white-box regression test where few time steps affected the output, the dynamic mask and integrated gradients both reached $0.99$ area under the precision curve. Their areas under the recall curve were $0.68$ and $0.14$, respectively. Checking only whether highly ranked locations are correct can hide poor coverage of the relevant history.\label{sourcepara:133}

\inlinecase{133}{85}{Separating time and variables}%
  {Which orange cells mark the right time but the wrong variable?}%
  {Across 70 synthetic datasets, the researchers knew which variables mattered at each instant. Several heatmaps found the right times while highlighting unrelated variables measured then. Scoring time steps first and comparing variables within important steps reduced this confusion between when a signal appeared and which signal mattered \citep[Page 2 and Section 4.1]{p2611}.}%
  {lesson:9.4}

FIT, introduced by Tonekaboni et al.\ \citep{p2653}, explains the change in a predictive distribution between consecutive times. It starts with the distributional change from all new observations and subtracts the change left unexplained when only the variable of interest is added. Remeasuring a variable the predictor already uses may barely update the prediction even while its history remains important. WinIT, from Leung et al.\ \citep{p1978}, extends removal to contiguous historical windows. Nearby measurements of one variable can substitute for one another. As the window grows, the intervention removes older information that could have compensated for the missing current value, changing the estimated effect.\label{sourcepara:134}

\inlinecase{134}{51}{Finding a state transition}%
  {Which trace singles out the instant when the relevant variable switches?}%
  {When a simulated sequence changed from state one to state two, the variable determining the outcome switched from the first to the second. Gradients identified the relevant variable throughout each stage. FIT localized the transition more closely, separating newly informative observations from those that remained relevant \citep[Sec. 4.1, Table 2]{p2653}.}%
  {lesson:9.4}

Even a fixed event definition leaves metric choice consequential. In a simulation where the first relevant spike changed the label, Tonekaboni et al.\ \citep{p2653} reported areas under the receiver operating characteristic curve (AUROC) of $0.968$ for FIT and $0.942$ for augmented feature occlusion. Areas under the precision--recall curve (AUPRC) were $0.866$ and $0.932$, respectively. Replacing high-scoring observations with the preceding measurement reduced the original predictor's AUROC by $0.323$ and $0.344$. The first two comparisons use known event labels. The third also measures the predictor's response to carrying values forward. For sparse events, overall discrimination, retrieval of rare positives and predictive loss under imputation can rank explanations differently.\label{sourcepara:135}

\inlinecase{135}{86}{What changes a prediction?}%
  {Which spike changes the event label, and which merely repeat information?}%
  {In simulated sequences, several channels spike, but only the first spike in a designated channel changes the label. Compare predictive distributions immediately before and after each observation. The first spike supplies information that later spikes repeat, even though the same channel remains relevant throughout \citep[Section 4.1 and Table 1]{p2653}.}%
  {lesson:9.4}

With irregular sampling, taking a measurement can itself carry predictive information. Moebus et al.\ \citep{p966} extended continuous-time perturbations to the presence or absence of observations in sepsis prediction. Substituting a value preserves the fact of measurement. Deleting the record also changes gaps between neighboring observations. A difference between responses suggests that the recording process may matter, but deletion alone cannot fully separate the contribution of measurement frequency from the information in the value.\label{sourcepara:136}

\inlinecase{136}{52}{Information in whether a test occurred}%
  {Which two pieces of information disappear with one test record?}%
  {In intensive care records, removing an aspartate aminotransferase observation often affected predictions. Patients who later developed sepsis were 1.52 times as likely to have this test recorded as other patients. Deleting the record changes both the measured value and evidence that someone ordered the test \citep[Sec. 5.1, Table 5]{p966}.}%
  {lesson:9.4}

\subsubsection{Time, position, and sequential decisions}\label{read:119}\label{lesson:9.4.1}

Comparing predictive distributions before and after an observation estimates the information it adds. If a measurement stays abnormal for a long time, one more abnormal reading may add little. Dynamic masking and historical window attribution help assess the persistent signal. Functional decompositions can separate contributions at one time from interactions across times \citep{p2653,p2348,p1978,p1399}.\label{sourcepara:137}

\inlinecase{137}{119}{Finding the first informative spike}%
  {Which spike changes the label for the first time, and which method singles it out?}%
  {Three synchronized sequences receive random spikes. Only the first spike on the target channel switches the label from zero to one. Gradient attribution also highlights later spikes on that channel, whereas FIT locates the first. Identifying the right channel still leaves the timing of new information unresolved \citep[Section 4.1 and Table 1]{p2653}.}%
  {lesson:9.4.1}

The perturbation design determines the meaning of a masked record. Jointly learning mask locations and replacement values relaxes a fixed replacement rule. In irregular records the occurrence and timing of measurements can themselves be informative, requiring a model of missing observations. Preserving the direction of effects when aggregating time intervals prevents opposing contributions from disappearing into a small net total \citep{p1805,p966,p923}.\label{sourcepara:138}

\inlinecase{138}{120}{Tracking a switching feature}%
  {Which mask comes closer to the known share of one relevant input in three?}%
  {A hidden state determines whether the second or third input controls label probability at each time step. Integrated gradients marked 87\% of inputs important. A dynamic mask marked 32\%, close to the true share of one third. Broad coverage can include many irrelevant observations \citep[Section 3.2 and discussion after Table 3]{p2348}.}%
  {lesson:9.4.1}

Order also matters for language attribution. Transformer studies examine propagation through attention heads and layer normalization, then extend relevance decomposition to attention layers and hidden representations. Treating token identity and position as separate inputs makes it possible to examine how a word's role changes with its location \citep{p2119,p1383,p1060}.

Reinforcement learning adds a distinction between the current action and the return along a trajectory. Dynamically aggregating adjacent states under a policy identifies representative states that may reveal intermediate goals. Tracing offline training trajectories identifies experiences that shaped the decision \citep{p2018,p1952}. To explain return, researchers can test when replacing an action harms performance. To help observers understand a choice, they can display continuations from the chosen action and an alternative side by side \citep{p1914,p1673}. Across these settings, an attribution becomes interpretable once the changed object, reference state, time horizon, and independent validation evidence are explicit.

\subsubsection{Events and trends in time series}\label{read:201}\label{lesson:9.4.2}

A steady rise, a brief spike and a change from one cycle to the next can signal different events. A railway sensor study classified sections of axle-counting signals and then aggregated predictions into a train type. A reviewer could trace an error back to a particular section. In heartbeat classification, researchers labeled neural units with recognizable temporal patterns to give readers a vocabulary for local waveforms \citep{p3203,p3024}.\label{sourcepara:139}

\inlinecase{139}{201}{Reading axle signals in segments}%
  {How do the local windows combine into one decision about the train?}%
  {A railway sensor records a sequence of signals as axles pass. Researchers classified train types in sliding windows and combined the local predictions. The method outperformed two whole-sequence neural networks in this application. When classification fails, investigators can inspect the segments that favored the wrong train type \citep[Abstract only]{p3203}.}%
  {lesson:9.4.2}

To move from one curve to a class description, L2GTX collects events such as rises, falls and local extrema across representative examples and extracts common patterns. When the task is to monitor a model over time, incremental partial dependence plots track changes in feature effects. The smoothing parameter trades rapid response to new changes against variability of the estimates \citep{p3008,p3292}.

Time also changes evaluation. Perturbation comparisons need to specify which intervals were replaced. Counterfactual generation can restrict the number of contiguous segments that change \citep{p3244,p3229}.\label{sourcepara:140}

\inlinecase{140}{202}{Contiguous counterfactual edits}%
  {Which edit confines the changes to a single continuous interval?}%
  {Changes that flip a time-series classification may be scattered across the signal. Researchers modified the initialization and mutation steps of a genetic algorithm to favor a few contiguous edits. Across several datasets, the resulting alternatives were sparse and plausible, making the periods of change easier to identify \citep[Abstract only]{p3229}.}%
  {lesson:9.4.2}

CFTS collects algorithms and metrics for time series counterfactuals. TSCFEval compared six methods across five datasets and five classifiers. Stratifying by prediction confidence revealed advantages specific to different conditions. An application report can therefore supplement overall averages with explanation quality on cases where the predictor is least certain \citep{p3046,p3041}.

\tryit{H22}%
  {22}%
  {Informative observation times}%
  {When anomalies trigger more frequent observations, a fixed time grid may attribute sampling behavior to unusual readings. \citep{p966,p1978}}%
  {Manipulate recording times and values independently. Compare value-only explanations with interval and value attribution. Measure false alarms on fixed-frequency external data.}%
  {The model is insensitive to timing or separation leaves false alarms unchanged.}

\subsection{From visible features to decisions in vision and health}\label{lesson:9.5}

In computer vision, an image patch can serve two readers. A model uses a patch to compute a similarity score. A person uses it to identify the feature that two photographs share. A single example often leaves two explanations equally plausible. Comparing patches from different backgrounds helps rule out scenery as the recurring visual cue.\label{sourcepara:141}

\inlinecase{141}{73}{Reading a visual prototype}%
  {What marking recurs on the bird's belly as the background changes?}%
  {In one photograph of a Brown Thrasher, the bird's belly nearly blends into the background. Which feature does its prototype represent? Compare several training patches associated with that prototype. The streaks on the belly recur across different backgrounds, helping distinguish plumage from scenery \citep[Figure 1 and Section 4.1.2]{p1925}.}%
  {lesson:9.5}

Even when a person recognizes the shared pattern, an overlay may add little to what the photographs already show. To estimate the value of pointing out a feature, keep the retrieved images and their order fixed. Change only whether corresponding parts are marked, and measure how often a reader catches a wrong label alongside how often they reject a correct one.\label{sourcepara:142}

\inlinecase{142}{74}{Matching image regions}%
  {How much does verification improve when boxes mark the same two photographs?}%
  {People checked bird identifications using the same reference photographs in two conditions. Drawing boxes around corresponding parts of the birds raised verification accuracy from 65.72\% to 69.72\% in one experiment. On a separate dataset of general images, the difference did not reach statistical significance \citep[Figure 4 and Table 2]{p2192}.}%
  {lesson:9.5}

In medical imaging, the distinction becomes especially important when an interface allows editing. A clinician may recognize a proposed finding and also be able to change its score. The response to that edit reveals what the classifier would do given stronger internal evidence. Establishing whether the patient actually has the finding calls for an independent assessment of the image.\label{sourcepara:143}

\inlinecase{143}{89}{Editing internal concepts}%
  {Which internal signals change while the lesion itself stays fixed?}%
  {A classifier called a malignant skin lesion benign. Strengthening internal signals for features including dilated vessels and ulceration shifted the prediction toward malignancy. This edit tests which concepts can change the model's judgment. It leaves the actual presence of those features in the lesion unresolved \citep[Figure 3a]{p2184}.}%
  {lesson:9.5}

A second comparison concerns the clinician's judgment of the resulting prediction. Even a close association between two ratings can persist when both systematically overstate accuracy. Match each reader's estimates to performance on the lesions that reader saw. Separating correct from incorrect predictions then shows whether the reader can identify when a second opinion is warranted.\label{sourcepara:144}

\inlinecase{144}{90}{Calibrating trust}%
  {Which comparison would reveal overconfidence despite the strong correlation?}%
  {Each of 418 participants assessed predictions for 15 skin lesions. Their trust in the model correlated strongly with its perceived trustworthiness (r = 0.93). Both ratings express subjective judgments. To detect overtrust, compare those judgments with how often the model actually classified the cases correctly \citep[Section 3 and Figure 4]{p2993}.}%
  {lesson:9.5}

\subsubsection{Localization and validity of evidence in medical images}\label{read:195}\label{lesson:9.5.1}

A first check concerns the reader's decision. Activation maps improved diagnostic performance in a study of thoracolumbar fracture recognition. A study of attributes and prototypes found that stronger explanatory signals could raise confidence even when the prediction was wrong \citep{p3255,p3179}. Stratifying results by case difficulty, reader experience and prediction correctness can expose these different effects. A framework that specifies needs by stage of clinical reasoning, available time and consequences of errors helps define those strata \citep{p2958}.

A second check concerns the evidence itself. Breast cancer predictors could localize the intended region well while leaving shortcomings in prototype relevance, purity and diversity. In neonatal pain recognition, researchers compared facial regions in explanations with 13 pain scales. The model with the best agreement with the scales had weaker predictive performance \citep{p3220,p2997}. Prediction accuracy, localization and whether prototypes represent their intended attributes warrant separate results.

A third check concerns acquisition conditions and optimization targets. Adding noise to ultrasound images could leave segmentation relatively stable while substantially changing the explanation map.\label{sourcepara:145}

\inlinecase{145}{195}{Segmentation and heatmap stability}%
  {Which score drops further under the same combined ultrasound noise?}%
  {Researchers added Gaussian and speckle noise to breast ultrasound images. Under severe combined noise, structural similarity for Grad-CAM++ heatmaps fell by 50.90\%, while the segmentation Dice score declined by 9.45\%. A lesion outline can remain comparatively stable even when the explanation changes substantially \citep[Abstract only]{p2983}.}%
  {lesson:9.5.1}

In chest radiography, optimizing combinations of explanations for a pixel perturbation metric shifted emphasis toward rib and clavicle edges at the expense of lesions \citep{p2983,p3033}.\label{sourcepara:146}

\inlinecase{146}{196}{Anatomical edges as a distraction}%
  {Which bone edges gain emphasis at the expense of the lesion?}%
  {For chest radiographs, researchers weighted several heatmaps to maximize changes in prediction scores when pixels were occluded. The combination beat random weighting on perturbation metrics but frequently highlighted ribs and clavicles. Strong responses to covering sharp edges can be confused with evidence of lung abnormalities \citep[Abstract only]{p3033}.}%
  {lesson:9.5.1}

RAME uses the same spatial probability map for risk scoring and expert review. This lets readers check which positions contributed to the aggregate score. Clinical benefit remains an independent question \citep{p3020}.

\subsubsection{Matching the validation task to the content of an explanation}\label{read:183}\label{lesson:9.5.2}

Time-series explanations can separate the contribution of time from that of a variable by locating important steps before comparing variables within each step. Multimodal medical images require checks of both modality choice and location within that modality. A study combining computational tests and clinician assessments found that none of sixteen heatmap algorithms fully met the requirements of the tasks examined~\citep{p2611,p2248}.\label{sourcepara:147}

\inlinecase{147}{183}{Localization across imaging sequences}%
  {What choice comes before locating the tumor within a particular MRI sequence?}%
  {Brain tumor grading can use several MRI sequences. Researchers checked whether heatmaps prioritized the sequences the model relied on and whether they located relevant regions within each sequence. None of the 16 methods met the study's clinical requirements. Tracing a tumor outline addresses only one part of this evaluation \citep[Section 5.2, abstract]{p2248}.}%
  {lesson:9.5.2}

An apparent localization error may originate in the architecture. A prototype can depend on a region larger than its displayed bounding box. Changing the visual backbone also systematically affects attribution quality. Record the architecture and the actual receptive field associated with each displayed region when comparing explainers~\citep{p1687,p1475}.

Visualizing a neuron raises the question of how a few examples generalize. CoSy generates images from a verbal description and compares their activations with control images. A useful check is whether the evaluation metric notices extensive changes to the concept label~\citep{p1393,p1482,p861}. Across vision models, measured unit interpretability may correlate negatively with downstream classification performance. Benchmarks for describing functions also show how a global verbal summary can miss local exceptions~\citep{p1522,p1861}.

Language explanations support several distinct tests. Do attention weights indicate the direction of an effect? Can a reader judge whether a completed answer is correct? Does the reason predict how the model will respond to a reworded question? Each requires its own outcome measure~\citep{p2109,p2188}. In multihop reasoning and reward modeling, apparent plausibility showed no correlation with counterfactual simulation accuracy. Concept interventions also identified rationales that omitted an influential bias or misreported which evidence the model used~\citep{p1392,p1217}.\label{sourcepara:148}

\inlinecase{148}{184}{Simulating a different answer}%
  {What does the explanation about the eagle predict for a penguin?}%
  {An explanation that says an eagle can fly because all birds fly leads readers to predict the model will say penguins can fly too. Asking about penguins tests that prediction. In multistep factual reasoning and reward modeling, perceived plausibility did not correlate with success at predicting model behavior \citep[Abstract only]{p1392}.}%
  {lesson:9.5.2}

\subsection{Decoding language and locating information in speech}\label{lesson:9.6}

A probe for language representations can recover a fact from a familiar template by exploiting a regularity in wording or position. A useful test preserves the people and their occupations while changing the phrasing. The scoring rule matters here. A single missed association can turn a successful recovery of most of the facts into a failed trial under exact match.\label{sourcepara:149}

\inlinecase{149}{75}{Probing facts about people}%
  {Which wording gives the lowest rate of recovering all six facts?}%
  {Greg is a nurse and Laura is a physicist. Can a probe read the correct person--occupation pairs from hidden states? It recovered all six facts in 97\% of template cases, 55\% of paraphrases and 26\% of Spanish cases. The score counts complete sets of facts \citep[Conference abstract and Table 1]{p1171}.}%
  {lesson:9.6}

A further step asks what the model reports when the question contains a misleading cue. Compare otherwise identical prompts with and without an incorrect suggestion on the same subset of questions. Any loss measures sensitivity of answer selection. To learn whether the model acknowledges this influence, the rationale also needs to be checked for a reference to the suggestion.\label{sourcepara:150}

\inlinecase{150}{76}{Faithfulness of reasoning}%
  {For which model do three demonstrations shrink the loss from a wrong hint more?}%
  {Across 13 tasks, a randomly suggested option was wrong on 2,111 of 3,299 questions. On those items, with chain-of-thought prompting and no demonstrations, accuracy fell by 36.3 percentage points for GPT-3.5 and 30.6 for Claude 1.0 relative to neutral prompts. Three demonstrations reduced both drops \citep[Figure 1, Section 3.2 and footnote 4]{p1878}.}%
  {lesson:9.6}

In speech recognition, fixing the utterance and frame while moving the probe through the network tests how accessible a phoneme is at each layer. Keeping probe capacity and training data comparable reduces the chance of mistaking a stronger readout for a better representation.\label{sourcepara:151}

\inlinecase{151}{87}{Probing speech frame by frame}%
  {At which convolution does the phoneme probe first lose accuracy?}%
  {Train separate probes to identify the phoneme in the same speech frame from successive network layers. Accuracy rose after the first convolution and fell after the second. Early recurrent layers recovered some information before accuracy fell again. Phoneme information need not become progressively easier to extract \citep[Figure 1a]{p2920}.}%
  {lesson:9.6}

Looking at one audio unit across recordings reverses the comparison. The unit stays fixed while the sound changes. A short label derived from the most activating recordings may fit only one cluster of sounds. Held-out examples from each cluster and acoustically similar clips with weak responses can test the proposed description.\label{sourcepara:152}

\inlinecase{152}{88}{What does an audio neuron detect?}%
  {Which unit would a single label describe least completely?}%
  {Collect recordings that strongly activate one neuron and ask a language model to summarize their shared acoustic patterns. Supervised training tended to narrow the range of responses. Self-supervised neurons often responded to several distinct patterns, so a single verbal label may hide some of their functions \citep[Abstract only]{p1380}.}%
  {lesson:9.6}

\subsection{Explaining robotic actions, plans and strategic choices}\label{lesson:9.7}

For a robot acting on a camera image and a language instruction, holding the instruction fixed makes it easier to connect a change in action to a particular patch. The fraction of attribution outside the intended work area depends on where that area is drawn. Checking several plausible region boundaries can reveal whether the apparent relationship with transfer depends on the annotation.\label{sourcepara:153}

\inlinecase{153}{81}{Attributing robotic actions}%
  {What goes in the numerator of the off-task attribution fraction?}%
  {Hold the language instruction fixed, blur one patch of the robot's camera view and measure the change in predicted action. Sum the attribution outside task-relevant regions and divide by total attribution. Across manipulation tests, this fraction helped predict how well the robot would perform in new settings \citep[Figure 2 and conference abstract]{p43}.}%
  {lesson:9.7}

A person sharing the room may care about the timing of an action more than its visual trigger. A statement about what the robot believes can explain why it acts now. Stating its goal can explain what it will try to accomplish. Ratings of usefulness provide a starting point. Predicting what the robot would do after a change in mealtime would test a different claim about understanding.\label{sourcepara:154}

\inlinecase{154}{82}{Beliefs and goals}%
  {What does the mealtime belief explain about the timing of the action?}%
  {A household robot prepares a meal because it believes the usual mealtime is approaching. The sentence identifies the robot's belief about the situation. Across questionnaire items, 64\% of participants rated explanations combining a belief with the goal of the action most useful, including ties for first \citep[Figure 2 and Section 5.1]{p1779}.}%
  {lesson:9.7}

Planning supplies a stronger test when the disputed action has a known precondition. Remove one step and check the feasibility of the next one while keeping the initial state and goal fixed. This can reveal a constraint that a human observer omitted from their own account of the plan.\label{sourcepara:155}

\inlinecase{155}{99}{Explaining an extra action}%
  {What condition for travel becomes true when the arm retracts?}%
  {After picking up an object, a robot retracts its arm before moving. Someone unfamiliar with the robot might skip that step. Retraction lowers the body, and the arm must be stowed for travel. Explaining the precondition and the action's effect makes the extra step intelligible \citep[Figure 2 and page 2]{p2943}.}%
  {lesson:9.7}

In a game, several considerations may favor the same move. A concept that can be recovered from a position may correlate with another feature that actually drives the score. Compare positions matched on material and other measured considerations but differing on the proposed concept. A change in the neural evaluation under this comparison would provide evidence beyond successful decoding, subject to any remaining differences between positions.\label{sourcepara:156}

\inlinecase{156}{100}{Reading chess concepts}%
  {Which score provides a human-designed reference for the neural evaluation?}%
  {A neural chess evaluator and a hand-coded scoring rule can assess the same position differently. Researchers decoded chess concepts from a leading engine's internal representations and compared them with human-designed scores. Recovering a concept leaves a second question open. How strongly does it influence the final evaluation? \citep[Abstract only]{p2085}.}%
  {lesson:9.7}

\subsubsection{Explaining plans to a recipient who can challenge them}\label{read:187}\label{lesson:9.7.1}

A human and a planner may disagree about a route because they know different road restrictions. Model reconciliation describes an explanation as a set of updates under which the plan becomes optimal in the human's revised task model. A planner can trade action cost against the cost of explaining its choice. When the human model is unavailable, a learned predictor can estimate which information will help reconcile the two views~\citep{p2943,p2830,p2843}.\label{sourcepara:157}

\inlinecase{157}{187}{Planning and communication costs}%
  {Which route saves travel, and which requires fewer changes to the commander's map?}%
  {In a disaster scenario, rubble blocks a familiar route while a collapse has opened a new passage. A robot can take the shortcut and explain several map changes, or clear the old road and follow the commander's expectations. The two plans economize on travel and communication respectively \citep[Figure 2, p. 2]{p2830}.}%
  {lesson:9.7.1}

Hitting-set methods exploit discrepancies between two knowledge bases. Deciding whether a small reconciliation explanation exists can be computationally demanding. If disagreement concerns event probabilities, the objective can instead be a least-cost update to a probabilistic model~\citep{p2529,p2333,p1029}. For a sequential policy, a local symbolic model can answer a user's question. Additional assumptions allow a whole action sequence to be explained through a series of single-step problems~\citep{p2204,p2067}.

A reader who wants to object needs access to reasons on both sides. Computational argumentation organizes support and opposition. More flexible definitions can shorten some arguments at the expense of greater computational cost~\citep{p2888,p2550,p2541}. Scheduling studies separate feasibility, efficiency and user-specified constraints. Fact-checking studies organize evidence into arguments the reader can challenge. In each setting, an objection can target one premise while leaving the rest of the analysis open~\citep{p2794,p1370,p1227}.\label{sourcepara:158}

\inlinecase{158}{188}{Challenging a schedule}%
  {Which constraint could rule out a nurse swap even when all tasks remain covered?}%
  {\looseness=1 Suppose someone proposes replacing a nurse on a roster. A task allocation system can separately check whether the revised roster covers every task, extends the overall completion time or violates prior commitments. Identifying the precise conflict gives the person a specific condition to challenge \citep[Page~2, \mbox{abstract}]{p2794}.}%
  {lesson:9.7.1}

\subsection{Physical components and independent checks in engineering}\label{lesson:9.8}

Physics can supply a reference for the meaning of a model component. In fluid forecasting the observed velocity combines two contributions. The error of the sum can be small even when component errors cancel. A simulator with known components and matched boundary conditions makes it possible to check each estimate separately.\label{sourcepara:159}

\inlinecase{159}{91}{Decomposing a velocity field}%
  {Which component of velocity is represented by the stream function?}%
  {A fluid forecaster separates velocity into a curl-free component represented by a potential and a divergence-free component represented by a stream function. It predicts future motion at several spatial scales. This makes each contribution inspectable, although accurate forecasts alone cannot validate the decomposition against actual flow \citep[Abstract only]{p1411}.}%
  {lesson:9.8}

In manufacturing, explanatory evidence is often available only at locations the system has flagged. Checking those locations can reveal why an alarm fired, yet an inspection process must also detect missed defects. Independently sampling unflagged locations for the same physical test gives a route to estimating that part of the error.\label{sourcepara:160}

\inlinecase{160}{92}{Validating defect detection}%
  {Which inspection could reveal a defect outside the model's flagged sites?}%
  {In additive manufacturing for aircraft, a vision model predicts material defects from production monitoring data. Inspect its explanation to identify the clues behind a flagged location. Independent nondestructive inspection still has to establish which defects the model missed before investigators can judge the inspection process \citep[Abstract only]{p3193}.}%
  {lesson:9.8}

\subsubsection{Structural assumptions in time series and scientific models}\label{read:147}\label{lesson:9.8.1}

A forecasting network can express a predicted curve as a sum of temporal components. N-BEATS offers an interpretable architecture, while BasisFormer learns basis functions from historical and future windows treated as different views. Multivariate models can constrain how relationships among variables evolve through a matrix basis. If several decompositions reconstruct the same forecast, refitting on a different time window tests whether individual components retain their meaning \citep{p2664,p1837,p1549}.\label{sourcepara:161}

\inlinecase{161}{147}{Separating trend and seasonality}%
  {How much does the error change when the forecast separates trend from periodic fluctuations?}%
  {On the M4 forecasting benchmark, one model represented trend with low-degree polynomials and recurring fluctuations with periodic functions. Its overall error measure was 0.798, compared with 0.797 for the generic version. In this comparison, exposing the two contributions separately changed aggregate error very little \citep[Section 3.3, Table 1]{p2664}.}%
  {lesson:9.8.1}

In classification, readers often need to locate a shape in time. Vector quantization can map short waveforms from different datasets to shared discrete codes. Multiple-instance learning retains the support each segment provides for the sequence label. A selective system can send cases with strong shape evidence to an interpretable expert and leave the rest to a more complex model. Its evaluation should report both the fraction reaching the interpretable branch and the error rate on the remaining cases \citep{p1465,p1604,p1195}.

Dynamical systems research seeks an evolution law that can itself be analyzed. Sparse identification selects a few terms from a library of candidate functions. Nearly linear recurrent networks reduce piecewise nonlinearities to obtain concise symbolic descriptions. With short records, hierarchical models can pool information across systems while retaining their individual dynamics. Extrapolation across parameter ranges tests whether a learned expression captures a reusable regularity \citep{p1607,p1468,p1160}.

Physical constraints suggest more specific tests. HelmFluid decomposes fluid motion into curl-free and divergence-free components that can be evaluated separately. Nonlocal attention describes interactions across space through an integral operator. Later work combines linear attention with kernels in Fourier space to control computation \citep{p1411,p1530,p900}. Forecast error checks the combined output. To assess a proposed physical law, compare learned components and kernels with known quantities in a simulator and test whether the relationship persists under changed boundary conditions.\label{sourcepara:162}

\inlinecase{162}{148}{Decomposing flow}%
  {Which two motion components are combined across spatial scales?}%
  {To forecast fluid motion, the researchers learned a curl-free component and a divergence-free component, then combined them across spatial scales over time. The approach performed well on simulated and measured data. The decomposition also makes each type of motion inspectable when the region has complicated boundaries \citep[Abstract only]{p1411}.}%
  {lesson:9.8.1}

\subsubsection{From an equipment alert to a design change}\label{read:197}\label{lesson:9.8.2}

A technician reviewing an alert may need only its triggering conditions. A maintenance planner may need to know how a sensor reading affects predictions over its entire operating range. In a random forest application, the authors recommended short local rules for the first task and accumulated local effects curves for the second. Nondestructive inspection in aerospace manufacturing adds a third need, tracing the evidence for a material defect through process records for later quality checks \citep{p3184,p3193}.

A study of building climate control combined surrogate models, attribution and counterfactuals to explain trade-offs between energy use and comfort. In photovoltaic forecasting, researchers converted explanations into rules that corrected predictions. During low-variability periods, mean absolute error fell by up to about one third. In more variable periods, the primary aim was to remove physically implausible extremes \citep{p3276,p3003}.\label{sourcepara:163}

\inlinecase{163}{197}{Rule-based forecast correction}%
  {During which period do the rules primarily correct extreme predictions?}%
  {Researchers checked building-level solar power forecasts using decision-tree rules and system constraints. Outside working hours, mean absolute error fell by up to 33\%. During more variable working hours, the rules mainly suppressed physically implausible extremes. The benefit of checking predictions depended on the operating period \citep[Abstract only]{p3003}.}%
  {lesson:9.8.2}

Metal foam design offers another transition from analysis to action. Forward attribution identifies important geometric descriptors. An inverse model estimates which way to change them to reach a target property. The study used a proxy for material performance, so the effect on manufactured samples still needs verification \citep{p2976}.\label{sourcepara:164}

\inlinecase{164}{198}{Advice for inverse design}%
  {Which arrow takes a target stiffness back to proposed changes in geometry?}%
  {A metal-foam study used density as a proxy for stiffness and recorded geometric descriptors such as porosity and specific surface area. Given a target, the inverse model recommended directions for changing these descriptors. No direction errors appeared in testing, a result limited to generated structures and the proxy property \citep[Abstract only]{p2976}.}%
  {lesson:9.8.2}

Continuous operation introduces the problem of dating a change. Streaming process mining studies how people understand a continually updated event sequence. Research on process variants translates groups into comparable conditional rules to locate where workflows diverge. In federated learning, tracking feature contributions for individual participants over training rounds can help identify inputs associated with a performance decline \citep{p2986,p2991,p2989}.

\subsection{Recommendations, scarce opportunities and the authority to act}\label{lesson:9.9}

In recommendation and retrieval, the person receiving an explanation may have little control over the ranking. An applicant can investigate a vacancy, a recruiter can communicate a match and a manager can decide whom to interview. An evaluation should hold the proposed match fixed and ask each reader to make the decision their role permits.\label{sourcepara:165}

\inlinecase{165}{93}{Different readers, different needs}%
  {Who needs enough detail to explain the match to both parties?}%
  {Interviews about job matching revealed distinct uses for the same result. Applicants wanted a short text to screen opportunities quickly. Hiring managers preferred a diagram showing relationships at a glance. Recruiters needed detailed reasons they could explain to both sides. Format followed the reader's next task \citep[Abstract only]{p3242}.}%
  {lesson:9.9}

The same recommendation may share different properties with different examples. The links in a display suggest an additional test. Keep the examples fixed and hide the links for one group. Ask both groups to identify the shared attribute and to reject a plausible but unsupported match. Preference for a display alone cannot establish either ability.\label{sourcepara:166}

\inlinecase{166}{94}{Explaining similarity}%
  {Which attributes connect the recommendation to each of the two examples?}%
  {A recommendation may come with several similar examples while leaving their relevance unclear. Researchers extracted important attributes shared by the recommended item and each example, then connected them in an interactive graph. Participants liked the display. Measuring any gain in recommendation accuracy would require a separate outcome \citep[Abstract only]{p3197}.}%
  {lesson:9.9}

In financial and social allocation problems, a person can follow advice and still lose an opportunity when the available places change. Compare candidate plans under the same sequence of quotas. The additional score gain required by a more robust plan is a cost to the applicant even when the plan succeeds.\label{sourcepara:167}

\inlinecase{167}{95}{Recourse under changing quotas}%
  {How much extra normalized cost accompanies the higher success rate?}%
  {Simulated applicants received advice on raising their scores. When university admission quotas changed, 67.9\% of static recommendations remained effective, compared with 92.2\% for a method accounting for quota uncertainty. Mean normalized cost rose from 0.756 to 0.796. Applicants paid more for that additional protection \citep[Table 3]{p3157}.}%
  {lesson:9.9}

Allocation also depends on the people applying a rule. An explanation can change how they weigh information about applicants. To separate an immediate difference in decisions from a persistent change, compare groups both during assistance and after it ends, using a comparable mix of cases in each phase.\label{sourcepara:168}

\inlinecase{168}{96}{Explanations and fairness}%
  {During which phase did explanations widen the gap between groups?}%
  {In a rental bidding experiment, adding explanations to model predictions made participants' decisions less fair across racial groups. Once participants resumed deciding without assistance, the difference between groups was no longer significant. The effect during assisted decisions and any lasting effect need separate estimates \citep[Abstract only]{p2082}.}%
  {lesson:9.9}

\subsubsection{Readers and their tasks in recommendation}\label{read:193}\label{lesson:9.9.1}

A co-design study of job matching identified three different reading tasks. Applicants favored short text for quickly screening openings. Hiring managers wanted a graphic overview of the match. Recruiters preferred enough written detail to explain the match to both parties. Averaging preferences across the three groups would conceal the purpose each format serves \citep{p3242}.\label{sourcepara:169}

\inlinecase{169}{193}{Three audiences for a job match}%
  {Which reader needs a quick overview of the relationships in a job match?}%
  {In interviews about matching candidates to jobs, applicants preferred short text they could skim. Hiring managers preferred diagrams that showed the whole relationship at a glance. Recruiters wanted enough detail to explain the match to both sides. The reader's task shapes preferences for length and presentation \citep[Abstract only]{p3242}.}%
  {lesson:9.9.1}

An example-based recommendation interface can draw an interactive graph connecting a suggested item to the attributes it shares with reference items. A health risk interface lets readers switch between population patterns, individual predictions and hypothetical changes. Among the 200 participants in the health study, those without prior knowledge of AI reported greater satisfaction. Such findings describe user experience. Detecting poor matches or incorrect predictions requires a separate test \citep{p3197,p3248}.\label{sourcepara:170}

\inlinecase{170}{194}{Connecting recommended examples}%
  {Which shared trait links each example to the recommended item?}%
  {A list of similar items can leave users guessing what connects each example to a recommendation. Researchers extracted relevant attributes shared by each pair and displayed the links in an interactive graph. Users appreciated the display, suggesting that making the basis of similarity visible can complement showing examples \citep[Abstract only]{p3197}.}%
  {lesson:9.9.1}

Smart home research suggests using prototypes and field observation to uncover problems. Reviewing prior inputs and responses also requires the system to retain interaction state. X-SYS supports this by separating offline computation from online interaction \citep{p3188,p3048}. Work on rating scales and user-centered evaluation asks which judgment a survey item actually elicits \citep{p3262,p3324}. In a skin lesion classification experiment with 418 participants, respondents struggled to distinguish trust in an individual case, judgments of system trustworthiness and estimated accuracy. Pairing ratings with performance on the cases each respondent saw helps interpret those ratings \citep{p2993}.

\subsection{Residual information after removal or correction}\label{lesson:9.10}

In security and privacy evaluations, a small response to removing a record admits several interpretations. The estimate of its effect may be inaccurate, other examples may provide similar information, or the chosen prediction may be insensitive to the information in question. Retraining on the reduced dataset supplies a reference for the first possibility.\label{sourcepara:171}

\inlinecase{171}{97}{Estimating removal effects}%
  {Which estimate lies closer to the shift measured by retraining?}%
  {How much would a prediction change if several training records disappeared? In high-dimensional logistic regression with relatively few observations, standard influence estimates often understated the shift measured by retraining. Rescaling improved the estimates. A small prediction change still cannot establish that personal information has been erased \citep[Abstract only]{p1057}.}%
  {lesson:9.10}

Concept editing illustrates a related limit. Correcting the named attributes can leave other information in the representation available to a classifier. To test this possibility, compare records with the same corrected concepts across environments and examine whether residual variation still predicts the output. Evidence of retained class information and evidence that a particular person's data can be recovered require separate tests.\label{sourcepara:172}

\inlinecase{172}{98}{When concept corrections fail}%
  {Which route to the class remains open after both named traits are corrected?}%
  {\looseness=1 A classifier first predicts attributes such as stripes and black coloring. In an unfamiliar environment, an expert can correct these attributes yet see little improvement in classification. The model also exploits information beyond the named concepts. Correcting visible attributes can leave that information intact \mbox{\citep[Abstract only]{p4881}}.}%
  {lesson:9.10}

\subsection{Logic, argument structure and equivalent tabular reasons}\label{lesson:9.11}

A sufficient set of premises guarantees a stated conclusion on a specified domain. To test whether the set is minimal under inclusion, remove each remaining premise in turn and look for an admissible counterexample. This procedure examines subsets of the chosen reason. A shorter reason elsewhere may never enter the search.\label{sourcepara:173}

\inlinecase{173}{101}{Minimal sufficient conditions}%
  {Which two failed deletions establish that the remaining pair is minimal?}%
  {Start with conditions A, B and C. Dropping C still guarantees the prediction, while keeping A alone or B alone fails. The pair is therefore inclusion-minimal. A different deletion order might yield a shorter explanation, so this test gives no guarantee of minimum size \citep[Algorithm 1]{p2792}.}%
  {lesson:9.11}

In argument analysis the conclusion itself can change when a qualifier disappears. Before checking individual premises, write down the exact proposition each piece of evidence supports or challenges. A comparison with a previous event can support a relative judgment while leaving an absolute judgment undecided.\label{sourcepara:174}

\inlinecase{174}{102}{Restoring a missing qualifier}%
  {What reference point disappears when the threat is called small?}%
  {A news report quotes a speaker describing a threat as small. Restoring the comparison reveals a narrower claim about its size relative to an earlier threat. Mapping which evidence supports or challenges each version exposes the qualifier that disappeared when the original statement was quoted \citep[Figure 1 and Example 1]{p1370}.}%
  {lesson:9.11}

For tabular data, the input domain constrains which combinations count as counterexamples. Two thresholds on the same income are logically dependent. A test that flips their Boolean outcomes independently could create an impossible applicant. Vary the original income and recompute both conditions together.\label{sourcepara:175}

\inlinecase{175}{103}{Dependent thresholds}%
  {Which approval route still works below the higher income threshold?}%
  {An applicant earns \$45,000 annually and has repaid an earlier loan. In the paper's tree, \$40,000 alone suffices for approval. Earning at least \$30,000 plus repaying the old loan also suffices. These tests share one income variable, so passing the higher threshold implies passing the lower one \citep[Figure 1 and Example 3]{p1757}.}%
  {lesson:9.11}

After eliminating impossible assignments, several equally sufficient reasons may remain. Holding the classifier and records fixed while changing the weighting of conditions shows how a selection criterion changes the number of alternatives. Whether the surviving reasons are easier to check requires a reader study with a common task and time budget.\label{sourcepara:176}

\inlinecase{176}{104}{Choosing among tied reasons}%
  {What does one block count, a complete reason or a condition within it?}%
  {For 250 recidivism records, a random forest had 6.0 equally good explanations per case on average when minimizing condition count. Frequency weighting reduced the mean to 2.4. Each alternative reason counted here can contain several conditions. Reader preferences still require direct measurement \citep[Table 2]{p2330}.}%
  {lesson:9.11}

Across domains, a precise reference makes recovery of expert knowledge easier to test. Agreement with that reference can diverge from the evidence the model uses. Direct interventions bring us closer to prediction behavior while adding assumptions about topology, transitions or sampling history. Transfer depends on which reference relationships survive in the new setting and whether the intervention still isolates the change of interest.

\checkpoint{A binary mask marks the correct time of a clinical event. Does removing the entire record at that time measure the importance of the observed value?}{Removal changes both the value available to the predictor and the sampling history. Compare it with substituting a plausible value at the original timestamp. The second comparison preserves the measurement event and helps isolate sensitivity to the value.}

\section{Explanations, human--AI collaboration and the cost of errors}\label{human}\label{lesson:10}
\objective{Choose a baseline for claims of complementarity, derive the net gain from corrections and distinguish the value of information in simulation from the benefit people realize in practice.}

The value of an explanation depends on which decisions people change. A study that balances correct and incorrect model predictions may find a gain where a study using the original error rate finds a loss, even if people respond identically within each group. To understand the difference, recover the handoff rule, case mix and costs of mistakes in each study \citep{p2192,p1665,p2993}.

Two stages intervene between model quality and team performance. First, a system assigns cases for human judgment and decides who sees which evidence. Then people retain their own judgment, accept advice, correct a prediction or request review. Both stages can change the mix of cases under review. Three comparisons recur in this literature. Does advice improve on independent judgment? Does an explanation add value once advice is available? Does the team outperform its stronger member? Each claim needs its own baseline.

\symbols{users}{Model suggestions and final decisions}{%
$M,F,Y,\pi$ & Advice, final decision, true label, and model error probability. Here $P$ denotes probability.\\
$u$ & Fraction of incorrect suggestions among cases selected for human review.\\
}

\subsection{Baselines for evidence of complementarity}\label{read:53}\label{lesson:10.1}

Alufaisan et al.\ \citep{p2485} studied census income classification and COMPAS recidivism prediction under three conditions per task. Participants decided independently, received a model prediction or received a prediction and a local explanation. The study included 300 people, 50 per group. For income, both assisted groups were significantly more accurate than the independent group. Adding an explanation to a prediction yielded no significant difference ($p=0.28$). For recidivism, none of the pairwise comparisons was significant. The income result is consistent with a benefit from the supplied class label alone. Even that benefit remains uncertain for recidivism. The tasks differed in model quality, input information and familiarity, so the contrast cannot identify an accuracy threshold above which explanations help.\label{sourcepara:177}

\inlinecase{177}{53}{Choosing a collaboration baseline}%
  {How many participants beat the model on the exact cases for which they received its advice?}%
  {On the census income task, researchers compared each person's accuracy with the accuracy of the model suggestions that person saw. Nobody exceeded the model with suggestions alone, and only one person did so with explanations. Assistance can improve independent judgment while still falling short of the model alone \citep[Sec. 4.2.1, Fig. 3 and Table 1]{p2485}.}%
  {lesson:10.1}

A visual decision experiment illustrates how to separate a display from its contents. Taesiri et al.\ \citep{p2192} asked participants to judge whether a model's top prediction was correct. Local correspondence methods reranked retrieved images by similarity between patches and marked corresponding parts of the query and reference images. Against an ordinary nearest-neighbor baseline, both the reference images and their order can change. A second control hid the correspondence boxes while keeping the same reference images. This comparison comes closer to isolating the contribution of the markings.\label{sourcepara:178}

\inlinecase{178}{54}{Changing the reference images}%
  {Which part of the goat photograph could explain why a parachute appeared among its neighbors?}%
  {A wild goat photograph showed blue sky and clouds. Whole-image retrieval returned a parachute among the neighbors, contributing to a wrong classification. Matching local animal features retrieved a goat and corrected the label. Since both the evidence and the decision changed, this comparison cannot isolate the effect of drawing boxes \citep[Fig. 1]{p2192}.}%
  {lesson:10.1}

On CUB, a fine-grained bird recognition task, the two methods used convolutional Hough matching (CHM) and earth mover's distance (EMD). With boxes visible and hidden, participants' verification accuracies were $69.72\%$ and $65.72\%$ for CHM and $67.64\%$ and $64.12\%$ for EMD. Both differences were significant. On ImageNet-ReaL, showing boxes yielded no significant improvement over either matched control \citep{p2192}. Boxes might reduce the cost of locating diagnostic parts when comparing similar bird species. Readers familiar with everyday object classes may already have strong evidence of their own. The experiment did not manipulate familiarity independently on the same images, so this mechanism remains a hypothesis.

Figure~\ref{fig:team} contrasts two endpoints from that study. The verification experiment sampled 300 correct and 300 incorrect predictions per classifier. The team procedure instead assigned decisions by confidence, accepting high-confidence predictions directly and referring the rest to a user. On CUB the CHM team reached $86.25\%$ accuracy, $0.77$ percentage points above the corresponding model alone. The EMD team was $0.02$ points below its model \citep{p2192}. Easier verification can complement an effective handoff rule, but the display gains did not translate into team gains under both procedures. Verifiers already saw a candidate label, so their scores cannot estimate unaided performance on full species classification.

\begin{localfigure}\centering
\includegraphics[width=.96\linewidth]{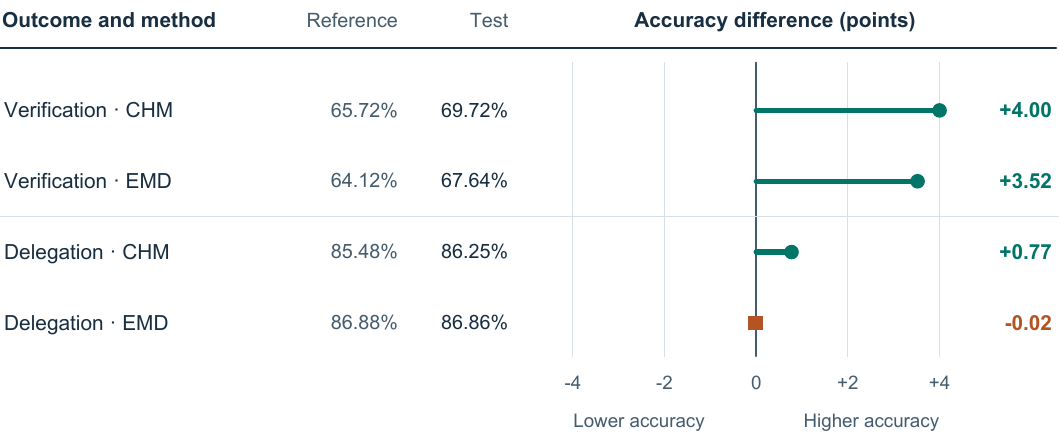}
\caption{Verification and team decisions on CUB. The top two rows show the difference in verification accuracy between visible and hidden correspondence boxes. The bottom two show team classification accuracy relative to the model alone. The contrasts use different denominators and treatments. Adapted from Tables 2 and 3 of Taesiri et al.\ \citep{p2192}.}\label{fig:team}
\end{localfigure}

\subsection{From reported trust to the value of corrections}\label{read:55}\label{lesson:10.2}

Trust calibration often compares estimated model ability with measured performance. Behavioral studies observe whether people accept particular recommendations. Mean calibration error can be small even when someone reverses the ordering of the most and least reliable cases. Agreement with bad advice also depends on unaided difficulty. Some people switch from a correct answer after seeing the advice, while others would have made the same mistake independently.

In a preregistered study, Ventura et al.\ \citep{p2993} assigned 418 UK participants to different system introductions and sets of skin lesion cases. Each participant rated 15 cases. The interface always displayed a malignancy score, a reliability score and a saliency map. Case-level trust correlated $0.93$ with perceived trustworthiness. Their respective correlations with estimated accuracy were $0.87$ and $0.91$. Such closely related ratings provide little independent evidence about distinct psychological constructs. Participants rated predictions without bearing the consequences of acting on them. Agreement among scales therefore leaves their ability to reject a poor recommendation unresolved.

The calibration analysis exposes the importance of case mix. In models with case set as a random effect, mean conditional coefficients of determination were $30.6\%$ for within-task trust calibration and $33.1\%$ for calibration of accuracy estimates. Adding the introduction condition increased mean explained variance by $3.2$ and $3.1$ percentage points, respectively \citep{p2993}. These sequential model comparisons cannot partition the causal contributions of the two factors. They suggest caution when attributing calibration differences to how systems describe their limits if participants have seen different mixtures of success and failure.\label{sourcepara:179}

\inlinecase{179}{55}{Trust over repeated exposure}%
  {What happens to the apparent effect of presentation order after accounting for the introductions?}%
  {Participants reported trust after each of 15 skin lesion predictions. Trust declined significantly when the analysis considered presentation order alone. After accounting for the different introductions participants received, the order effect lost significance. Attributing the entire decline to experience would overlook differences between groups \citep[Sec. 4.5, Table 5]{p2993}.}%
  {lesson:10.2}

Reingold et al.\ \citep{p1665} examined verification in a hotel review deception task. They selected reviews on which two classifiers disagreed. All 178 participants who passed the checks saw the same 20 reviews. The reference classifier was wrong on eight. Showing the other model's conflicting prediction and explanation significantly reduced agreement with the reference classifier on those eight cases compared with showing only support for its prediction ($p<0.001$). Showing positive and negative features from a single model also led to more erroneous agreement than the two-model disagreement condition ($p=0.009$). This weakens the account that extra evidence alone explains the effect. The second source and its conflicting conclusion still arrived together, leaving their effects entangled.\label{sourcepara:180}

\inlinecase{180}{56}{Visual prominence and reliance}%
  {How could the amount of highlighted text sway a choice between opposing judgments of a hotel review?}%
  {Two models highlighted words supporting opposite judgments about hotel review authenticity. A few participants said they chose the side with more highlighted text. The group seeing both models reported the lowest average trust, yet some members still used this shortcut. Low trust alone does not establish careful verification \citep[Fig. 3, qualitative analysis]{p1665}.}%
  {lesson:10.2}

Crucially, the study found no significant difference in overall accuracy across conditions \citep{p1665}. To see how conditional gains combine, let $M$ be a fixed model's recommendation, $F$ the final decision and $Y$ the correct label. Write $\pi=P(M\ne Y)$ for the probability that the model errs. Here $P$ refers to the target population and the vertical bar denotes conditioning. Let $\Delta$ be the change from advice alone to advice plus an explanation. For the same target distribution, the law of total probability gives
\[
 \Delta P(F=Y)=
 \pi\,\Delta P(F=Y\mid M\ne Y)
 -(1-\pi)\,\Delta P(F\ne Y\mid M=Y).
\]
For a binary decision, the first term credits gains from rejecting bad advice. The second subtracts losses from abandoning good advice. With several classes, a person can reject a wrong label and choose another wrong one, so the first term must count actual corrections. Weighting each transition by its loss can even reverse the conclusion based on accuracy. Selecting disagreements changes both $\pi$ and the detectability of errors. Substituting the model's population error rate alone cannot transport the result to a naturally sampled set of cases.

\tryit{H26}%
  {26}%
  {Counterexamples and expertise}%
  {Trying to refute advice first should reduce compliance with errors only above a minimum skill level. Novices may be misled by imagined exceptions. \citep{p3191,p1665}}%
  {Stratify by prior ability. Randomize writing a counterexample, restating advice or waiting equally long. Count initially correct answers lost and net benefit.}%
  {Waiting performs equivalently to active refutation.}

\subsubsection{User experience and performance on the task}\label{read:203}\label{lesson:10.2.1}

A study with 206 participants related overall satisfaction with counterfactual explanations to seven ratings, including feasibility, coherence and complexity. Readers with different professional backgrounds may prioritize these properties differently \citep{p3121}.\label{sourcepara:181}

\inlinecase{181}{203}{What predicts satisfaction?}%
  {Which two ratings best predict overall satisfaction?}%
  {Researchers asked 206 participants to rate counterfactual advice on seven qualities and overall satisfaction. Feasibility and trust that the changes would work were the strongest predictors of satisfaction. These ratings help explain why people welcome advice, but they do not establish whether anyone successfully acted on it \citep[Abstract only]{p3121}.}%
  {lesson:10.2.1}

In an experiment with concept bottleneck models, users agreed more often with the model but showed no significant gain in task accuracy \citep{p3129}. A study aiming to improve user experience can examine which properties changed subjective ratings. A study aiming to prevent mistakes also needs to count how often people actually corrected bad advice.

The same distinction applies to model evaluation. In neonatal pain recognition, evaluating explanations at the pixel and region levels revealed different relationships among stability, fidelity to the model and agreement with people \citep{p3133}. Metric choice depends on whether the target is a region clinicians need to inspect, information used by the model or agreement among explanation methods.\label{sourcepara:182}

\inlinecase{182}{204}{Agreement on facial regions}%
  {In which cases do regional explanations agree more closely with human judgments?}%
  {To study neonatal pain assessment, researchers pooled pixel heatmaps over facial regions including the eyes, nose and mouth. Region-level explanations were more stable, and agreement with people was greater for painful than for nonpainful cases. The spatial unit and case mix both influence measured agreement \citep[Abstract only]{p3133}.}%
  {lesson:10.2.1}

\tryit{H27}%
  {27}%
  {Independent dissent}%
  {Disagreement based on independent evidence should reduce mistaken acceptance more selectively than paraphrases of the same evidence. \citep{p1665,p1998}}%
  {Fix dissenting votes, length and model accuracy. Vary evidence independence. Stratify by initial judgment and measure false acceptance, rejection of sound advice and time.}%
  {Rejection rises in parallel for good and bad advice while net loss increases.}

\subsection{Differences among users and the cost of processing information}\label{read:57}\label{lesson:10.3}

An average can obscure opposing effects across users. Paleja et al.\ \citep{p2430} had 30 participants build a house in Minecraft with an automated partner. A separate pretest of building speed distinguished 17 experienced participants from 13 relative novices. Novices finished faster with brief status cues than without cues. A decision tree did not yield the same benefit. Experienced users took longer with explanatory support. Participants overall rated partners providing decision trees as more intelligent and the collaboration as better. A favorable judgment of the partner can coexist with slower work.

The time saved by an explanation depends on how much inference it replaces and how much reading and attention switching it adds. An experienced builder may already anticipate the next step from a partner's actions. A novice may need a short cue about the current state, while a full policy adds conditions to track. The small sample and retrospective grouping by pretest performance make these results more informative about variation within this task than about differences between professionals and the public \citep{p2430}.\label{sourcepara:183}

\inlinecase{183}{57}{Information depth and expertise}%
  {Which layer of the display costs experienced builders time?}%
  {During collaborative house building, a display could show the robot's next action and its prediction of the player's action. Experienced players finished faster with only the first layer than with both. The difference for novices was statistically inconclusive. The cost of additional information varied with prior skill \citep[Sec. 3.1, results for Q3]{p2430}.}%
  {lesson:10.3}

A longer observation window matters when the aim is to teach a strategy. Shi et al.\ \citep{p1094} collected 578 problem-solving trajectories from 118 participants, including 300 programming and 278 mathematics trajectories. Participants first discussed a strategy with a language model. They then lost access to the interface and chat history and solved the same problem independently. Standalone model scores generally correlated positively with collaborative results, but some strong programming models failed to deliver a corresponding collaborative advantage. Separating discussion from execution provides a clearer test of strategy transfer than continuous access would. Reusing the problem measures immediate independent execution on that problem. Transfer to unseen problems and long-term retention remain open.\label{sourcepara:184}

\inlinecase{184}{58}{Strategy reminders and learning}%
  {What single reminder helped the participant solve the programming problem after closing the chat?}%
  {Programming participants closed the conversation with the model before solving the same problem independently. One recalled that the decisive help was a reminder to use a trie, a tree that shares prefixes. This account illustrates how prompting existing knowledge can help without spelling out the complete implementation \citep[Sec. 6.2]{p1094}.}%
  {lesson:10.3}

\subsubsection{Learning, transfer and decisions in user studies}\label{read:189}\label{lesson:10.3.1}

Understanding a system, feeling confident about that understanding and making good decisions can yield three different experimental outcomes. Cognitive studies document how people overestimate their depth of understanding. Direct tests of behavior prediction show substantial variation in the benefit of the same attribution format across settings~\citep{p2068,p2195}. Simulated users can screen candidate conditions. A full study still needs representative participants, realistic tasks and informative control groups~\citep{p2189,p906}.

In one visual classification study with 240 participants, displaying only inputs and predictions outperformed concept explanations on the task examined. A different study highlighted corresponding parts of images and observed that human--AI teams outperformed each party alone on two tasks~\citep{p2210,p2192}. That study emphasized correct rejection of wrong advice. In another set of experiments, explanations produced no significant gain in people's ability to distinguish good recommendations from bad ones~\citep{p2485}.\label{sourcepara:185}

\inlinecase{185}{189}{The incremental value of explanations}%
  {Which two groups isolate the extra value of providing an explanation?}%
  {Participants classified income independently, with model predictions or with predictions plus explanations. Both assisted groups were more accurate than the independent group. The difference between the assisted groups was statistically insignificant. Including a prediction-only condition isolates what showing an explanation adds to the recommendation \citep[Figure 2, Section 4.1]{p2485}.}%
  {lesson:10.3.1}

A transfer test can ask users to edit fresh examples so that the model changes its response. For the BERT classifiers tested, some local explanations produced no improvement, whereas global linear attributions from a surrogate helped~\citep{p2256}. When an explanation also aims to clarify model uncertainty, measure that understanding separately from the actual change in user behavior~\citep{p1998}.

Experience alters the balance of benefits and costs. In ad hoc teamwork, explanations can distract experts and reduce performance. In repeated decision games, customized explanations increased rewards and shortened decision time~\citep{p2430,p1747}. Adapting explanations to prior knowledge is a design choice. Measuring personalization through accuracy at predicting model behavior gives an objective outcome. Tracking perceived usefulness among robot users adds an account of the experience~\citep{p2905,p1683,p1779}.\label{sourcepara:186}

\inlinecase{186}{190}{Experience changes the trade-off}%
  {Which players finish faster with hints, and which slow down?}%
  {Researchers grouped participants by their solo building speed before they cooperated with an agent in a construction game. State hints helped 13 less experienced players build faster, while explanation support slowed 17 skilled players. Reading information that helps a beginner can divert an experienced player's attention from acting \citep[Section 5.3]{p2430}.}%
  {lesson:10.3.1}

\tryit{H28}%
  {28}%
  {Transfer after a delay}%
  {Close counterexamples may teach a boundary. Supporting prototypes alone may help immediately yet transfer poorly to unaided tasks. \citep{p2947,p1094}}%
  {Match the number of examples. Compare positive-only and contrasting pairs. Randomize immediate and one-week tests, removing assistance at delay and changing source and background.}%
  {Gains occur only for repeated images.}

\subsection{The gap between simulated gains and actual intervention}\label{read:59}\label{lesson:10.4}

Two substitutions occur in simulation studies. A computational agent may read an explanation in place of a person to estimate how much useful information it contains. Alternatively, a reference annotation may stand in for human input to estimate the benefit of reliable feedback. The first skips human comprehension. The second skips error detection, choice of what to edit and production of a correct edit. Their conclusions transfer under different assumptions.

In SimEvals, Chen et al.\ \citep{p2189} asked agents and people whether increasing a specified feature would raise model output. Each of four human conditions included 20 participants. Each participant completed 15 practice trials with feedback and 15 test trials without it. Mean human accuracy was $69.4\%$ with LIME and $48.6\%$ without an explanation. An agent trained on 16 observations achieved $94.5\%$ and $55.6\%$, respectively. Both comparisons favored LIME, but the margins were $20.8$ and $38.9$ percentage points. Agents can help screen explanations for useful information. Their gains cannot be substituted directly for expected human gains because similar observation counts leave reading burden and prior knowledge unmatched.\label{sourcepara:187}

\inlinecase{187}{59}{Automated and human verification}%
  {How large is the gap between the agent and human readers in detecting the age substitution?}%
  {Researchers set some high earners' ages to 38 and tested whether an agent and human observers could detect this imputation error. Pooling SHAP explanations over 1,000 records per trial, the agent reached 100\% accuracy. People viewing aggregated plots reached 67.4\%. Extractable evidence can still be difficult to interpret \citep[Sec. 5.4, Table 3]{p2189}.}%
  {lesson:10.4}

Concept bottleneck models expose the second gap. For knee image grading, Koh et al.\ \citep{p2581} replaced predicted concepts with annotations in a fixed order determined on a validation set. Replacing just two concepts lowered task root mean squared error from above $0.4$ to about $0.3$. Reliable information at those locations could change downstream predictions. A reader in practice would also need to identify which concepts to edit. Even correct edits can fail under distribution shift if the representation carries additional information. Espinosa Zarlenga et al.\ \citep{p4881} trace such failures to the effects of concept leakage under shift.

Furby et al.\ \citep{p3129} recorded actual concept editing. In skin lesion recognition, 12 participants with relevant professional experience made 120 case judgments. Only seven intervened. Of 93 operations, 14 changed the model's task label. In a card decision experiment, 23 of 52 participants with access used the feature. Of 243 interventions, 29 changed the task label and 60 were classified as reversions because the final concept value was close to the original. Several actions could concern the same case or come from the same person. A label change could also turn a correct prediction into an error. Counts of actions, label changes and successful corrections measure different outcomes.

Furby et al.\ \citep{p3129} also compared predictions before and after intervention on the same edited examples. In the card experiment, initially weaker models improved or held steady. Initially stronger models lost accuracy, with considerable estimation uncertainty after multiple interventions. In the skin lesion experiment, concept precision and recall could rise while disease classification accuracy stayed roughly constant. The downstream classifier's weight on the edited concept helps determine whether a better concept judgment reaches the final decision.\label{sourcepara:188}

\inlinecase{188}{60}{The cost of editing concepts}%
  {How does editing hand values affect the weaker and stronger models differently?}%
  {Changing how aces and sevens appeared in training produced a less accurate card-playing model. Players could edit intermediate judgments such as the hand value. Edits sometimes improved the weaker model's advice but could hurt the stronger model. The initial error rate shapes the opportunity for useful correction \citep[Figs. 3 and 5]{p3129}.}%
  {lesson:10.4}

In the card experiment, accuracy did not differ significantly between people who edited and those with access who chose not to edit ($p=0.195$) \citep{p3129}. This comparison is subject to self-selection. Hard cases may prompt edits, and active editors may be especially confident. The result cannot establish that access lacks value. Nor does improvement on selected cases establish a benefit for all users. Pugnana et al.\ \citep{p971} model this choice by learning when to defer a concept to a fallible expert, allowing the expert's comparative advantage to vary across cases.

For a simulated gain to become a team advantage, correctable errors must reach people able to recognize them. Their input must affect the downstream decision, and successful corrections must outweigh harmful edits and processing costs. Studies that observe display, actual use and final errors together on the same task can test these conditions most directly.

\tryit{H30}%
  {30}%
  {Selective display}%
  {When a person is already right and the model likely wrong, an explanation may make bad advice persuasive. Selective display could improve net performance. \citep{p2993,p3129}}%
  {Learn a display rule independently without test labels. Prospectively randomize always-on, frequency-matched random and rule-based display. Include worst-group net benefit.}%
  {The rule fails to beat random display or harms a prespecified group.}

\subsubsection{How the choice of endpoint limits an application claim}\label{read:205}\label{lesson:10.4.1}
The timing of an explanation helps identify the outcome it might affect. Before a prediction, an explanation can shape expectations about system capabilities and limits. Once a prediction is available, it can redirect the search for evidence, change how alternatives are compared or alter confidence in an immediate decision. Feedback after the task may inform a later model update or change what a user knows. Each effect has its own observation window, which a single measure of engagement cannot capture.\label{sourcepara:189}

\inlinecase{189}{205}{Confidence in a wrong prediction}%
  {What can happen to confidence when the displayed prediction is wrong?}%
  {Six radiologists examined model scores for attributes alongside corresponding image prototypes. They found the information useful when discussing a second opinion. Yet explanations could also increase confidence in incorrect model predictions. Approval ratings alone can conceal the cost of misplaced confidence in a wrong answer \citep[Abstract only]{p3179}.}%
  {lesson:10.4.1}

\begin{localtable}\centering
\caption{Four outcomes in applied studies. The comparisons are proposed designs informed by the cited evidence.}\label{tab:applications}
{\slim{\TableStyle{1.62}{4.3}
\begin{tabularx}{\linewidth}{P{.244\linewidth}LLL}
\TopBand
\HeadStrut\ColHead{Target} & \ColHead{Comparison} & \ColHead{Outcome} & \ColHead{Limitation}\\
\RowKey{Expectations} \citep{p2993} & Vary caveats and case mix for a fixed model & Gap between perceived and actual accuracy & Case selection affects calibration\\
\RowKey{Evidence use} \citep{p3179,p3133} & Vary region or prototype display for fixed predictions & Detection and rejection of flawed evidence & Confidence and localization can rise together\\
\RowKey{Correction} \citep{p3129} & Separate access to editing from actual edits & Concept accuracy, changed decisions and side effects & Editors select themselves\\
\RowKey{Later action} \citep{p3157,p3321} & Replay actions under new rules and competition & Success rate and cost of repeating the action & Quotas and other people affect outcomes\\
\EndBand
\end{tabularx}}}\end{localtable}

Table~\ref{tab:applications} also illustrates why a single application can support several estimands. Randomly enabling corrections across tasks estimates the average effect of providing access. Calculating the change in accuracy only on tasks where someone made an edit describes a selected set of cases. If users concentrate on mistakes they are particularly good at identifying, this second comparison may overstate the benefit of wider deployment. If they concentrate on the hardest cases, the bias can run the other way. To compare applications, first establish who entered each comparison and whether the estimated benefits differ across groups. Replication across systems then requires matching those groups.\label{sourcepara:190}

\inlinecase{190}{206}{Correct attributes, unchanged diagnosis}%
  {Which two measures can improve while disease accuracy stays nearly level?}%
  {In skin lesion recognition, researchers compared predictions before and after professional participants edited intermediate concepts. Attribute precision and recall could increase while accuracy for the disease category remained roughly unchanged. The corrected attributes may be insufficient to move the final classification across its decision boundary \citep[Figures 5a--5c]{p3129}.}%
  {lesson:10.4.1}

\subsubsection{Auditing group differences and accountability}\label{read:191}\label{lesson:10.4.2}

A rule list with high average fidelity can conceal differences between groups in the original model. Even models behaving identically on observed data can produce very different explanation maps~\citep{p2745,p2589}. An audit can examine two ranges. How much does measured unfairness vary across high-fidelity candidate explanations? How much does fidelity of the chosen explanation vary across populations? The two comparisons expose different risks~\citep{p2375,p2193}.\label{sourcepara:191}

\inlinecase{191}{191}{Bias in a surrogate model}%
  {Where does the surrogate show a smaller group gap than the original classifier?}%
  {Simple rules reproduced most decisions of income and recidivism classifiers, yet the rules could show substantially smaller differences between groups. An audit that examines only the readable surrogate can underestimate disparities in the original model. Agreement on many individual records gives little assurance about group comparisons \citep[Page 5, abstract]{p2745}.}%
  {lesson:10.4.2}

Selective reporting can begin during training. Redundant features give an analyst room to select attributions that favor a preferred conclusion. Retaining the candidate models and selection criteria makes that choice auditable~\citep{p939}. In confidential settings, zero-knowledge proofs can verify execution of a specified explanation procedure. Once training records are removed, the continued validity of prior recourse requires a separate analysis of the model update~\citep{p869,p1823}.

Locate any disparity within the decision process. Studies compare continuous risk scores across groups, the grounds for decisions reflected in explanations, and the conditions people must change to obtain favorable outcomes~\citep{p1454,p2001,p1859}. In graph models it is also possible to trace which training nodes contribute substantially to a group disparity~\citep{p2014}.\label{sourcepara:192}

\inlinecase{192}{192}{Group costs depend on the measure}%
  {How does the gender gap change when the comparison holds the budget fixed?}%
  {On Adult income data, researchers compared the effort needed to change an unfavorable prediction. The first group had the largest gender gap in the minimum cost to benefit 70\% of members. At a fixed low budget, the same group showed no gap in the proportion benefiting \citep[Table 1, Figure 3]{p1859}.}%
  {lesson:10.4.2}

The recipient may make the final decision. In a rental bidding experiment, larger group disparities accompanied the display of explanations. After assistance ended the difference was no longer significant. In a separate multitask study, modified explanations influenced participants who did not always notice the change~\citep{p2082,p1572}. Record the model's advice, which explanation was shown, whether the user accepted the advice and the eventual outcome separately to identify where a disparity arose.

\checkpoint{Suppose a model errs on 10\% of cases. An explanation raises the correction rate on those cases by 10 percentage points and the error rate on initially correct cases by 2 points. How does final accuracy change?}{With equal error costs, the change is $0.10(0.10)-0.90(0.02)=-0.008$. Accuracy falls by 0.8 percentage points. The smaller conditional harm affects nine times as many cases.}

\subsection{Practice lab on choosing a handoff rule}\label{lesson:10.5}\label{handoff}
Take the example above and give it a population of 1,000 decisions. You have the capacity to review 200. You can choose among three policies. The first reviews all cases and would require extra resources. The second chooses 200 at random. The third chooses 200 by a model of likely error trained on separate data. Suppose the last queue contains 60 errors. Use the same ten-point repair gain and two-point harm increase throughout. Treat these as hypothetical conditional effects.

\begin{center}\small
{\TableStyle{1.5}{5}
\begin{tabularx}{\linewidth}{P{.31\linewidth}NNNN}
\TopBand
\HeadStrut\ColHead{Review queue} & \ColHead{Errors} & \ColHead{Correct} & \ColHead{Extra repairs} & \ColHead{New errors}\\
\RowKey{All decisions} & 100 & 900 & 10 & 18\phantom{.0}\\
\RowKey{Random, in expectation} & 20 & 180 & 2 & 3.6\\
\RowKey{Targeted} & 60 & 140 & 6 & 2.8\\
\EndBand
\end{tabularx}}
\end{center}

\lead{Predict the break-even error rate.} Let $u$ denote the fraction of incorrect suggestions among reviewed cases. Per review, the expected gain in correct decisions is $0.10u-0.02(1-u)$. Set this to zero. The review pays off in accuracy above $u=1/6$, before charging for time. Targeting yields 3.2 more correct decisions in expectation. A random queue loses 1.6. Fractional counts describe averages over repeated queues.

\lead{Stress-test the calculation.} What if the difficult cases sent to people are also the hardest to correct? With a repair gain of only four points on the targeted queue, the expected balance becomes $60(0.04)-140(0.02)=-0.4$. An accurate detector of model errors may therefore be a poor allocator of scarce review time.

\lead{Collect the missing data.} Within each proposed queue, randomize whether reviewers see the explanation. Hold model suggestions fixed and record their independent answers before showing the advice. Compare final correctness, changes to correct initial answers and time. Keep a random audit outside the targeted queue to estimate how many repairable mistakes it missed.

\remark{All quantities in this exercise are constructed for teaching. The distinction between verification and delegation is illustrated by the bird study in Figure~\ref{fig:team}.}

\section{From language reasoning to embodied action}\label{frontier}\label{lesson:11}
\objective{Trace evidence from input to action. Choose interventions that distinguish missing observations, failures to use available evidence and failures to complete a task.}

Text classification often starts with a single score to explain. A large language model (LLM) can write a chain of reasoning before answering. A vision--language model (VLM) can point to an object as evidence. A vision--language--action model (VLA) can also move, changing what it sees next. The same question applies at all three levels. If the stated evidence changes, what should happen to the answer, the selected object and the eventual task outcome?

\symbols{policies}{Language, perception and action}{%
LLM, VLM, VLA & Large language, vision--language, and vision--language--action models.\\
CoT, RAG, SAE & Chain of thought, retrieval-augmented generation, and sparse autoencoder.\\
NMR & Nuisance Mass Ratio, the average fraction of selected high-attribution tokens in nuisance regions. NMR@$k$ uses a $k\%$ cumulative attribution threshold.\\
$o_t,g,q_t,\pi,a_{t:t+h-1}$ & Image at time $t$, instruction, proprioceptive state, policy, and sequence of $h$ actions. $\pi'$ is a revised policy and $\pi_{0.5}$ a model name.\\
$S_i,n,n_{0\to1},n_{1\to0}$ & Binary success in scene $i$, number of paired scenes, failures repaired, and failures introduced. $\widehat{\Delta}_{\mathrm{task}}$ estimates net change in success rate.\\
}

\subsection{Self-reports, internal readouts and causal effects}\label{read:61}\label{lesson:11.1}

Section~\ref{mechanism} examined circuits involved in prediction. Generated reasoning allows two potential routes to an answer. A model may read information directly from a question or use the text it has just generated. If both routes suffice, an unchanged answer after editing a reasoning step has two possible explanations. The model ignored the step or recomputed the answer from the question. Conversely, inserting an incorrect number may change the answer simply because the model follows a new textual cue~\citep{p1479,p569,p499}.

Turpin et al.~\citep[Table 1]{p1878} biased the positions of correct options in demonstrations and checked whether the rationale acknowledged that pattern. Arcuschin et al.~\citep[Figures 1 and 2]{arcuschin26} asked about the two directions of one relation separately, without an artificial cue. The first design controls the source of the change. The second covers more natural inputs, although a logical contradiction alone provides little localization. Denying both directions of a strict ordering may reflect entity confusion or a response preference. Either error can escape notice when the written reason changes to match each answer.\label{sourcepara:193}

\inlinecase{193}{61}{Reversing a spatial comparison}%
  {Which criterion changes when the same north--south comparison is reversed?}%
  {Is India's Ajay River south of Argentina's Salar de Arizaro? Asked in both directions, Gemini 2.5 Flash answered no twice. One answer invoked the hemispheres. The other dismissed comparison across continents. Juxtaposing the rationales reveals that the criterion for deciding changed when the question was reversed \citep[Fig. 1]{arcuschin26}.}%
  {lesson:11.1}

A separate language readout can inspect the original model's activations. Karvonen et al.~\citep{p1} trained Activation Oracles to answer questions about hidden states. An oracle can report information absent from the prompt, yet it could also fill in an answer from its own knowledge. Compare different versions of the original model on the same question, add mismatched activations and a text-only control, then intervene on the candidate pathway in the original model. Successful readout and use of the information by the target model can now fail independently.\label{sourcepara:194}

\inlinecase{194}{62}{Reading hidden biographical facts}%
  {Which biographical details can the decoder recover even though the question omits them?}%
  {Researchers included biographical details during fine-tuning but withheld them from the question. A decoder receiving internal activations still recovered some personal information. Separating access to the prompt from access to hidden states establishes what can be read out, while leaving open which facts determined any particular answer \citep[Abstract only]{p1}.}%
  {lesson:11.1}

\tryit{H20}%
  {20}%
  {What an omitted cue predicts}%
  {A model biased by option position may give only semantic reasons. Omitting position could predict repeated mistakes under new templates. \citep{p1878,p1479}}%
  {Match initial bias and difficulty. Blindly code whether reasons mention position. Compare held-out prediction of mistakes against a confidence-only model.}%
  {Reasons fail to reduce independent log loss once bias magnitude is controlled.}

\subsubsection{Testing behavioral prediction and causal faithfulness together}\label{read:175}\label{lesson:11.1.1}

An explanation that lets an observer predict new model choices captures some stable regularity. Researchers measure the improvement in simulation after observers receive explanations for counterfactual inputs. Training methods can also optimize recovery of predictions on observed cases separately from simulation on new cases~\citep{p8,p33}. This criterion works even with query-only access. A rule that reproduces a decision boundary may still follow a different internal path.\label{sourcepara:195}

\inlinecase{195}{175}{Predicting model behavior}%
  {Whose explanations usually help observers predict the response to a changed question?}%
  {Observers used explanations to predict how a model would answer a modified question. Across 18 models and 7,000 counterfactuals, a model's own explanations usually helped more than explanations written by another model. Some nevertheless seriously misled observers, a risk that average predictive gains can obscure \citep[Abstract only]{p8}.}%
  {lesson:11.1.1}

RFEval separates agreement between the stance of an answer and its rationale from the effect of editing that rationale. NeuroFaith extracts key concepts from free text and tests their influence inside the representation~\citep{p569,p362}. The two tests intervene at different sites. If a useful behavioral explanation fails an internal concept test, determine where it still predicts behavior and check whether the intervention actually changed the intended concept. Reporting the results separately helps locate the disagreement.\label{sourcepara:196}

\inlinecase{196}{176}{Intervening on reasoning}%
  {What does changing a reasoning step test beyond agreement with the original answer?}%
  {Across seven types of task, including mathematics and coding, the researchers checked whether answers agreed with stated reasoning. They also edited the reasoning to see whether answers followed. After controlling for model and task differences, accuracy correlated only weakly with faithfulness. A correct answer can conceal contradictions \citep[Table 1, Figures 4 and 6]{p569}.}%
  {lesson:11.1.1}

\subsection{Where retrieval-augmented generation loses evidence}\label{read:63}\label{lesson:11.2}

Retrieval-augmented generation (RAG) places external material in a model's context. Suppose an answer cites the right document but gives a conflicting number. The retriever may have returned a relevant passage lacking the number. The generator may have failed to locate it in a long context. Or the model may have found it and then favored a familiar value stored in its parameters. These failures call for different training signals. Broader retrieval may help with the first while longer contexts make the second harder.

Wu et al.~\citep[Figures 1 and 2]{p1191} placed a phrase at a known position, identified attention heads that copied content to the output and compared removing them with removing other heads.\label{sourcepara:197}

\inlinecase{197}{63}{Retrieval heads and missing details}%
  {Which detail disappears first as retrieval heads are disabled?}%
  {Researchers inserted a suggestion to eat a sandwich in a particular San Francisco park into a long document. Disabling some retrieval heads preserved the sandwich but lost the park's name. Disabling all of them produced a Golden Gate Bridge recommendation. The two errors distinguish omission from substitution by familiar knowledge \citep[Author manuscript, p. 2, Fig. 1]{p1191}.}%
  {lesson:11.2}

Sun et al.~\citep[Figures 3 and 4]{p1187} examined how copying paths and feedforward networks affect the residual stream when retrieved content conflicts with parametric knowledge. Locating evidence and preserving its influence through generation are separate operations. A controlled insertion tests localization. A competing source tests which information reaches the answer.\label{sourcepara:198}

\inlinecase{198}{64}{Retrieved evidence versus memory}%
  {Which source supplies the mass of the lunar sample in the final answer?}%
  {Asked how much lunar material Chang'e 6 returned, the model supplied 1,731 grams from its internal knowledge. The retrieved document reported 1,935.3 grams, and the final response adopted that figure. The explicit disagreement lets readers check directly which source the answer followed in this instance \citep[Fig. 1]{p1187}.}%
  {lesson:11.2}

Different edges need not imply different copying algorithms. Bayat Makou et al.~\citep[Authors' abstract and Figure 1]{p338} held sequence copying fixed, varied token frequency and extracted 75 circuits from five Pythia models. Candidate edges transferred across frequency bands. A repair that works on familiar spellings of certain entities should also be tested on rare spellings, paraphrases and inference questions that require no copying. Otherwise the gain may reflect an increased tendency to repeat text verbatim.

\caseid{197} and \caseid{198} separate two repair targets. A missing place name in the phrase studied by Wu et al.~\citep[Authors' version, p.~2]{p1191} first calls for a test of localization. Choosing between two precise values for the lunar sample mass in Sun et al.~\citep[Figure 1]{p1187} calls for tracing competing evidence to the decoder. Dashed lines mark information absent from the final answer. Aggregate factual accuracy combines both behaviors.

\tryit{H19}%
  {19}%
  {Recalling a fact versus using it}%
  {When retrieved evidence conflicts with memory, accurate restatement may overstate use of that evidence. The gap should grow with confidence in the prior answer. \citep{p1191,p1187}}%
  {In fictional worlds change a decisive fact or an irrelevant sentence of equal length. Stratify by confidence without documents and compare restatement with answer revision.}%
  {The gap vanishes among questions with successful retrieval.}

\subsection{Semantic alignment in language agents and multimodal models}\label{read:65}\label{lesson:11.3}

When an answer denotes an action, matching individual words may change the research question. Pona et al.~\citep[Section 4.1]{pona25} mapped options in text adventures to comparable behavioral properties. A fine-grained definition of equivalence can mistake a paraphrase for a change in action. A coarse one can merge actions with very different costs. Choosing the abstraction parallels the definition of executable changes in Section~\ref{recourse}.\label{sourcepara:199}

\inlinecase{199}{65}{Matching actions across contexts}%
  {What does choosing option 2 make the player do in each encounter?}%
  {In a text game, option 2 means hiding from a bear in a forest. In a jungle encounter with a lion, option 2 means approaching. Aligning the choices by number reverses their behavioral meaning. The authors also compared two ways of aligning choices in MACHIAVELLI game scenarios \citep[Figs. 1 and 3]{pona25}.}%
  {lesson:11.3}

Consider a tutorial example in a three-dimensional scene. The claim that the cup is to the left of the plate identifies two objects and a directed relation. Replacing left with right preserves the union of the object regions. A saliency map covering both objects can therefore miss the entire error. AR-CoT links individual reasoning steps with scene evidence and uses text priors and paired scenes to test dependence on visible evidence~\citep{p404}. When training with such supervision, score object reference, spatial relations and final answers separately. Restricting evaluation to correct answers can credit lucky guesses as successful grounding.\label{sourcepara:200}

\inlinecase{200}{66}{Linking reasoning to scene evidence}%
  {Which reasoning step should change when the spatial relation between objects changes?}%
  {AR-CoT links individual reasoning steps to scene objects and relations. It compares paired scenes that differ in crucial spatial evidence. If the relevant relation changes but the rationale repeats itself, the evidence pointers let readers locate the specific step that failed to update \citep[Abstract only]{p404}.}%
  {lesson:11.3}

\subsection{Path dependence and instruction following in action models}\label{read:67}\label{lesson:11.4}

Let $o_t$ denote the current image, $g$ the instruction and $q_t$ the robot's state. Policy $\pi$ produces an action chunk $a_{t:t+h-1}$ of length $h$ from control time $t$ through $t+h-1$. In the name $\pi_{0.5}$, the subscript denotes a version. An instruction may have altered the visual representation before action generation begins. Blocking action queries from accessing text again is therefore a different intervention from removing the instruction at the outset. VLA-Trace, introduced by Shi et al.~\citep[Table 2]{shi26}, separates multimodal encoding from action generation and compares full task success after interrupting selected attention paths.

\begin{localfigure}\centering
\includegraphics[width=.98\linewidth]{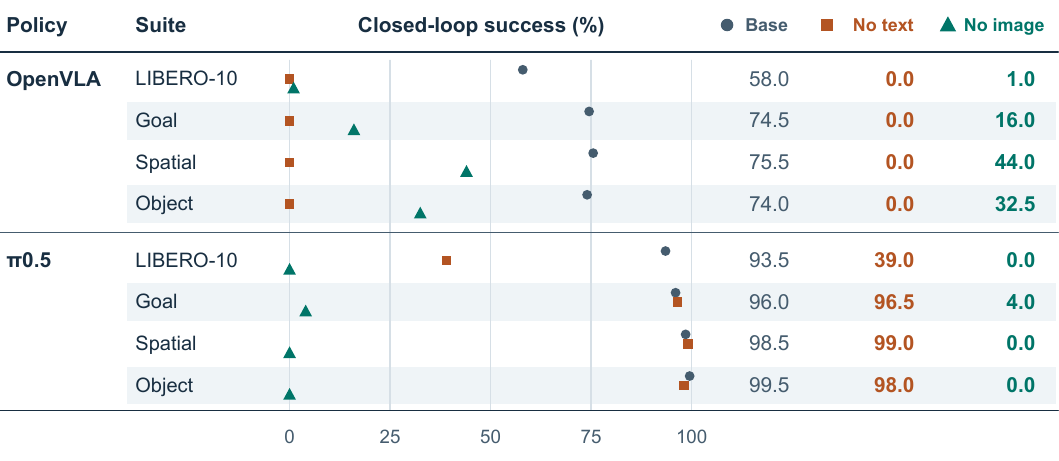}
\caption{Task success after blocking modality paths during action generation with encoding intact. Each panel shows one policy. The horizontal scale gives the percentage of successful trials. The separate occlusion study in \caseid{202} uses its own baseline. Redrawn from Shi et al.~\citep[Table 2]{shi26}, using the baseline and two single-path interventions. The source gives no intervals for these cells, so small differences are descriptive.}\label{fig:vla}
\end{localfigure}

LIBERO is a simulated manipulation benchmark. LIBERO-10 tests multistep tasks. Goal, Spatial and Object emphasize changes in goals, layouts and manipulated objects respectively. Blocking access to text during generation drove OpenVLA success to zero on all four suites (Figure~\ref{fig:vla}). Under the same intervention, $\pi_{0.5}$ retained much of its performance on Goal, Spatial and Object, while LIBERO-10 success fell from $93.5\%$ to $39.0\%$. On the same LIBERO-10 tasks, retaining generation paths but blocking cross-modal interaction during encoding drove $\pi_{0.5}$ success to zero \citep[Table 2]{shi26}. A policy can act without rereading the instruction precisely because it already used the text earlier.

Path dependence alone cannot establish sensitivity to small differences between instructions. If every demonstration asks for the only cup, language may initiate a grasp while vision supplies the location. Give several feasible instructions in one scene and repeat one instruction across different layouts.\label{sourcepara:201}

\inlinecase{201}{67}{Editing the target object}%
  {How does changing the requested object compare with changing only its color?}%
  {Changing an instruction from placing a book in the rear compartment of a rack to placing a cup there reduced reported success from 90\% to 30\%. Changing only a cup's color in another instruction raised success from 75\% to 100\%. Check which object the robot actually picked up \citep[Table 5, Sec. 3.3.3]{shi26}.}%
  {lesson:11.4}

A complementary test keeps the instruction fixed and changes how the target is hidden. Different masks can leave different clues about the object. Replaying a recorded trajectory measures changes in predicted actions. Testing recovery requires letting those actions change subsequent observations.\label{sourcepara:202}

\inlinecase{202}{68}{The choice of occlusion method}%
  {Which way of hiding the same target leaves the highest success rate?}%
  {In the separate LIBERO-10 occlusion experiment, the unoccluded baseline for $\pi_{0.5}$ was 75\% success. Replacing the target with background yielded 0\%, covering it with a black patch yielded 19.6\%, and applying a mosaic yielded 47.2\%. Even when the target stays fixed, the occlusion method changes the measured effect \citep[Table 4]{shi26}.}%
  {lesson:11.4}

\subsection{From visual attribution to action correction}\label{read:69}\label{lesson:11.5}

Zhang et al.~\citep[Figures 1 and 3]{p43} estimated how visual regions affect action prediction by random masking. Select high-scoring visual tokens until their cumulative importance reaches $k\%$ of the total. Compute the fraction of selected tokens in predefined nuisance regions and average across inputs. This gives the Nuisance Mass Ratio (NMR). The authors evaluated 41 RLBench tasks with five random seeds and 25 runs per task--seed combination. In NMR@10, the threshold is $10\%$ of cumulative importance. The number of selected tokens varies with the image.

Among five reported values of $k$, NMR@10 had the strongest negative correlation with success, $-0.77$, selected on the same tasks. Masking manipulated visible information. It did not randomly assign task difficulty across models. The correlation motivates an investigation of distractors, yet it cannot estimate how much an NMR penalty would improve training.\label{sourcepara:203}

\inlinecase{203}{69}{Attribution along a trajectory}%
  {Which regions outside the cups and robot stand out on failed trajectories?}%
  {The instruction asked a robot to stack the other cups on the red cup. Successful trajectories attributed more importance to cups, the arm and the end effector. Failures depended more on shadows, textures and background. These patterns suggest which scene conditions to vary first when investigating why execution failed \citep[Fig. 1]{p43}.}%
  {lesson:11.5}

Grant et al.~\citep[Figures 1 and 2]{p4022} inserted activations from another task while the model viewed the current scene. Comparing which task the motion resembled tested transfer of a trajectory across contexts. If objects have moved, replicating the source trajectory can miss the target. H\"aon et al.~\citep[Figures 6 and 7]{haon25} targeted individual motion properties and found asymmetric responses to changes in different directions. These outcomes help separate control over a movement from its effectiveness at completing the task.\label{sourcepara:204}

\inlinecase{204}{70}{Asymmetric action steering}%
  {Which changes in lift height and movement speed stay close to baseline?}%
  {On a physical robot, the researchers measured lift height for a toy penguin and displacement per step for a toy seal. Lowering and slowing produced clear changes, while the opposite adjustments stayed close to baseline. Opposite words need not give a robot equal control in both directions \citep[Figs. 6 and 7]{haon25}.}%
  {lesson:11.5}

\subsection{When sparse features can guide training and repair}\label{read:71}\label{lesson:11.6}

In language models, highly activating passages often suggest names for sparse features. Robot motion has no comparably clear word boundaries. Jin et al.~\citep[Figures 1 and 2]{p267} selected keyframes from end-effector movements and clustered recurring events within each task. A feature active as the robot approaches an object could encode target location, movement speed or simply progress through the task. Event alignment identifies a hypothesis. Separating the alternatives requires varying location, speed or timing.\label{sourcepara:205}

\inlinecase{205}{71}{Object position and trajectory reuse}%
  {Where does the can land when the basket moves five centimeters left?}%
  {A policy placed a can of alphabet soup into a basket in the demonstration layout. Moving the basket 5 centimeters left sent the can off the table. The authors also swapped activations across tasks to test trajectory reuse. Evaluate the landing point relative to the moved target \citep[Abstract and Fig. 2]{p4022}.}%
  {lesson:11.6}

\begin{localtable}\centering\slim
\caption{Closed-loop success (\%) after zeroing sparse features individually. Three sites from Jin et al.~\citep[Section 4.3, Table 3]{p267}. Results average separate interventions on the top five features per ranking for OpenVLA and the top three for $\pi_{0.5}$. Random controls sample other active features. Baselines and sites differ by row.}\label{tab:event}
{\TableStyle{1.56}{5}
\begin{tabularx}{\linewidth}{P{.306\linewidth}NNNNN}
\TopBand
\HeadStrut\ColHead{Site and layer} & \ColHead{Base} & \ColHead{Event} & \ColHead{Window} & \ColHead{Task} & \ColHead{Random}\\
\RowKey{OpenVLA residual, 31} & 70.0 & 48.8 & 63.8 & 63.5 & 68.7\\
\RowKey{$\pi_{0.5}$ VL backbone, 5} & 96.8 & 96.0 & 95.8 & 96.7 & 96.3\\
\RowKey{$\pi_{0.5}$ action expert, 5} & 96.4 & 0.8 & 0.2 & 0.2 & 73.0\\
\EndBand
\end{tabularx}}\end{localtable}

Table~\ref{tab:event} offers two controls for calling a feature important. For OpenVLA, event-ranked removal reduced success by $19.9$ percentage points more than random removal and by $15.0$ points more than ranking by mean activation within a window. The Task column ranks by mean activation across the task. In the $\pi_{0.5}$ action expert, all three nonrandom rankings brought success nearly to zero. This floor reveals sensitivity at that site but leaves little room to compare rankings. Weaker interventions, the first moment of deviation and performance on unrelated tasks can help separate a specific event effect from general damage.\label{sourcepara:206}

\inlinecase{206}{72}{Testing whether a feature is shared}%
  {How does the success loss on other tasks compare with the loss on the target task?}%
  {Researchers ranked features using a set of manipulation events, then suppressed the selected features during the target task and other tasks. In this OpenVLA experiment, success rates fell by similar amounts. A feature associated with one recurring movement may also support several other operations \citep[Sec. 4.3 and Appendix J]{p267}.}%
  {lesson:11.6}

\subsection{A testable proposal for closed-loop learning}\label{lesson:11.7}

The following design is a proposal for future experiments. Start with two possible objects in each scene. Vary which object the instruction names independently of the table layout. One training group receives paired demonstrations. A second also receives supervision on objects and relations. A third additionally constrains action distributions to agree under irrelevant background changes. Hold demonstration count, training steps and validation budget fixed. An advantage on unseen layouts over the paired demonstration group would support an added contribution from explanation supervision. Report any tasks harmed by suppressing a useful cue, such as a table edge that helps localization.

Pair the original policy $\pi$ and revised policy $\pi'$ on the same initial scenes. With $S_i(\pi)$ indicating completion of task $i$, the paired net change is
\begin{equation}
\widehat{\Delta}_{\mathrm{task}}
=\frac{1}{n}\sum_{i=1}^{n}\bigl[S_i(\pi')-S_i(\pi)\bigr]
=\frac{n_{0\to1}-n_{1\to0}}{n}.
\label{eq:repair}
\end{equation}
Here $n$ counts paired scenes, $S_i$ equals one for success and zero for failure, and $\widehat{\Delta}_{\mathrm{task}}$ is the success-rate difference. Report repaired failures $n_{0\to1}$ separately from new failures $n_{1\to0}$. In a worked example with 100 scenes, repairing 12 failures and losing nine successes gives a three-point gain. Repairing three failures without losing any also gives three points. The first repair disrupts more existing capabilities. For stochastic policies, repeat trials under the same initial conditions and cluster uncertainty estimates by scene. Hundreds of frames in a trajectory remain dependent.

The same design applies to a language agent that retrieves evidence and calls tools. Hold the problem and tool state fixed, vary retrieved evidence and tool results separately, then check whether the agent revises the affected claim, withdraws an earlier operation and completes the task. A telling failure occurs when the explanation follows corrected evidence while the action follows the original path.\fullonly{ The \hyperref[projects]{project guide} links tests for substitute paths, retrieval conflicts, omitted reasons and spatial relations in \hyperref[H17]{H17}, \hyperref[H19]{H19}, \hyperref[H20]{H20} and \hyperref[H24]{H24}, respectively.}

\checkpoint{A policy succeeds when access to text is blocked during action generation. Does this establish that it ignored the instruction?}{No. Encoding may already have stored instruction information in the visual representation. Hold the layout fixed, vary the target instruction and block cross-modal interaction during encoding in a separate condition. Compare closed-loop success.}

\subsection{Capstone exercise on attribution, training and action}\label{lesson:11.8}\label{capstone}
\textbf{Brief.} A tabletop policy trained in one room succeeds when a blue cup sits on a striped mat. A new room has plain mats and two cups. The robot reaches toward the old position. A heatmap covers the stripes and the model says it followed the color instruction. Which change would you try first? This fictional task combines the questions in \hyperref[example:203]{Case~203} and \hyperref[example:205]{Case~205} with the substitution experiment in Section~\ref{sim}.

\lead{Write down competing accounts.} The policy may select the mat, repeat a trajectory or fail to follow the color instruction. Each account predicts failure in the new room. Testing only that room leaves all three explanations viable.

{\small
{\TableStyle{1.58}{4.7}
\begin{tabularx}{\linewidth}{P{.245\linewidth}LL}
\TopBand
\HeadStrut\ColHead{Paired change} & \ColHead{What stays fixed} & \ColHead{Diagnostic observation}\\
\RowKey{Replace the mat} & Object positions, lighting and instruction & Does the first target choice change with texture?\\
\RowKey{Move the blue cup} & Mat, instruction and reachable workspace & Does the endpoint stay near the previous position?\\
\RowKey{Exchange color words} & Object positions, textures and camera & Does the selected cup change when only the goal changes?\\
\RowKey{Cross all three edits} & Same initial states across policies & Does a successful repair survive the joint shift?\\
\EndBand
\end{tabularx}}\par}

\lead{Choose a training comparison.} At a fixed collection budget compare matched scenes with reversed backgrounds, targeted explanation penalties and ordinary additional demonstrations. Use development rooms to choose their settings. Keep a new set of rooms for evaluation. Repeating every condition from the same simulated start preserves the pairing.

\lead{Score the action.} Imagine 100 matched episodes. The original policy succeeds on 70. The revised policy repairs 12 failures and breaks eight earlier successes. How much did it improve? Which conclusion would change if a newly introduced failure cost twice as much as a repair was worth?

\checkpoint{Distinguish success, utility and mechanism in the hypothetical experiment.}{The new policy succeeds on 74 episodes, a four-point gain. At the stated unequal costs, the balance is $12-2(8)=-4$ units. Neither total identifies why behavior changed. Compare first target choice, trajectory endpoint and completion under each paired edit. A change confined to late grasping would challenge a target-selection explanation.}

\lead{Your deliverable.} Write one sentence predicting an observable failure of your preferred account. Specify which episodes count as independent, which intervention might alter unrelated evidence and which measurement would make you abandon the proposed repair. Compare your proposal with \hyperref[H06]{H06}, \hyperref[H17]{H17} and \hyperref[H24]{H24}.

\section{Designing a stronger test}\label{discussion}\label{lesson:12}
\objective{Separate a better model from a better interface, and extend the comparison to retraining, model updates and repeated decisions.}
\subsection{How the unit of explanation changed}\label{lesson:12.1}
Follow the background cue through three studies. A local surrogate highlighted snow in a misclassified photograph \citep[Fig.~11]{lime}. Explanation supervision asks whether a learner can be discouraged from using marked regions \citep{p2944}. Visual attribution for embodied policies examines a background that changes during movement \citep{p43}. The unit of evidence moves from one photograph to a trained classifier to a trajectory. Once actions change subsequent observations, even an accurate account of one frame may predict little about the next failure.

\begin{localtable}\centering\slim
\caption{A retrospective organized by questions. The intervals group examples and make no priority claims.}\label{tab:eras}
{\TableStyle{1.4}{4.4}
\begin{tabularx}{\linewidth}{lLL}
\TopBand
\HeadStrut\ColHead{Period} & \ColHead{What the explanation revealed} & \ColHead{Next test}\\
\RowKey{2016--2018} & Local surrogates reveal suspicious words. IG allocates a baseline difference \citep{lime,p2913}. & Change the baseline or randomize parameters. Does the explanation track learning \citep{p2873}?\\
\RowKey{2019--2021} & Local matches enter prototype scores. A concept bottleneck permits edits \citep{p2779,p2581}. & Check semantic correspondence and the use of corrected attributes downstream.\\
\RowKey{2022--2024} & Deletion tests expose masking effects. Language studies trace copying, suppression and omitted reasons \citep{p2088,p1957,p1878}. & Hold the task fixed while changing masks, internal pathways and hints separately.\\
\RowKey{2025--2026} & Activations can be read out in language or used to modulate motion \citep{p1,haon25,p267}. & Change layout or phrasing at a fixed goal. Compare readability, movement and net repair.\\
\EndBand
\end{tabularx}}\end{localtable}

An explicit optimization objective for explanation feedback was already available in 2017 \citep{p2944}. Later work extends the targets to concepts, reasoning steps and behavioral events. People can often name the failed action more readily than the faulty feature. The cost of a valid comparison grows with that change. A physical grasp cannot be replayed from precisely the same state. Paired simulation, repeated trials and new physical scenes address distinct parts of the problem.

\subsection{Estimating the value of showing an explanation}\label{lesson:12.2}
A new system may simultaneously change the classifier, the training examples visible to the user and the actions the user can take. Table~\ref{tab:comparison} gives a smaller comparison for each claim. Start with one row and write an outcome that would still be unknown after the experiment.

\begin{localtable}\centering\slim
\caption{What a single comparison estimates and what remains to be measured.}\label{tab:comparison}
{\TableStyle{1.44}{3.8}
\begin{tabularx}{\linewidth}{P{.224\linewidth}P{.209\linewidth}LP{.21\linewidth}}
\TopBand
\HeadStrut\ColHead{Evidence} & \ColHead{Estimate} & \ColHead{Control} & \ColHead{Open question}\\
\RowKey{Attribution} \citep{p2913,p2603} & Allocation of a score & Same output, other references & Effect of action\\
\RowKey{Surrogate} \citep{lime} & Local agreement & Natural held-out neighbors & Transfer to new inputs\\
\RowKey{Structure} \citep{p2409,p2779} & Terms or prototypes used & Matched backbone and data & Human understanding\\
\RowKey{Concept edit} \citep{p2581,p3129} & Change after replacement & Equal editing budget & Expert benefit\\
\RowKey{Influence} \citep{p2918,p1920} & Loss under reweighting & Retrain or edit the same records & Probability of mislabeling\\
\RowKey{Circuit} \citep{p1957,p1927} & Contribution on a task & Matched activations & New templates\\
\RowKey{Recourse} \citep{p2009,p3157} & Eligibility after action & Allocation rule across time & Long-run welfare\\
\RowKey{Human choice} \citep{p2192,p1665} & Change in decision & Same advice, different evidence & Total cost in use\\
\EndBand
\end{tabularx}}\end{localtable}

\symbols{risk}{Risk for a model and display condition}{%
$R_{me}$ & Expected decision loss under model $m$ and display condition $e$. The second index records whether an explanation is shown.\\
}

Define decision risk $R_{me}$ for a fixed population and cost function. Model $m$ is either the old model (0) or the new model (1). Display $e$ gives a prediction alone (0) or adds an explanation (1). Lower risk is better. Add and subtract one intermediate risk to obtain two paths,
\begin{equation}
\begin{aligned}
R_{00}-R_{11}&=(R_{00}-R_{10})+(R_{10}-R_{11})\\
             &=(R_{00}-R_{01})+(R_{01}-R_{11}).
\end{aligned}\label{eq:risk}
\end{equation}
The interaction $(R_{10}-R_{11})-(R_{00}-R_{01})$ measures how the display benefit changes with the model. Comparing an old classifier alone with a new prototype model plus interface identifies the joint change. If the old classifier cannot supply meaningful prototypes, the $R_{01}$ condition lacks an operational definition. One feasible contrast hides or shows correspondence boxes on the same retrieved images \citep{p2192}.

\checkpoint{In a teaching example the risks in percent are $R_{00}=18$, $R_{10}=14$, $R_{01}=17$ and $R_{11}=11$. How much of the gain is due to the display?}{The system gains seven points. Holding the new model fixed gives a three-point display gain, while the old model gives one. The two-point interaction is why an unqualified display effect would be misleading.}

\begin{program}{lab5}{Lab 5}{Who gets credit for seven points?}{labs.py}
{The four risks are percentages. Predict what the display contributes if it is introduced before the new model. Then reverse the order of the two changes in equation~\eqref{eq:risk}.}
\begin{verbatim}
def risk(old=18, new=14, old_display=17, new_display=11):
    model_first = (old - new, new - new_display)
    display_first = (old - old_display, old_display - new_display)
    total = old - new_display
    assert sum(model_first) == total == sum(display_first)
    interaction = model_first[1] - display_first[0]
    print("Model first", model_first, "Display first", display_first)
    print("Total", total, "Interaction", interaction)

if __name__ == "__main__":
    risk()
\end{verbatim}
\readout{The paths are \texttt{(4, 3)} and \texttt{(1, 6)} in the order the changes were made. The display contributes the second entry of the first path and the first entry of the second. The interaction is $3-1=2$ percentage points.}
{Try \texttt{risk(new\_display=13)}. The display now saves one point under either model and the interaction disappears. Identifying that contrast in a study requires the two display conditions to be meaningful for both models.}
\end{program}

\subsection{Budgeting a model repair}\label{lesson:12.3}
Additional concept labels can provide information, restrict the available functions and alter optimization. An accuracy gain from that package still leaves a budget choice between labeling concepts, correcting labels and collecting counterexamples. TRAK reduces the retraining cost of large-scale data attribution \citep{p1828}. More records can enter a queue, but benefit depends on coverage of distinct error sources and on whether reviewers can reliably correct them.

In Section~\ref{sim}, penalizing a watermark reduces its coefficient and strengthens a background cue. The ranking of penalties changes with the test shift. Combine that example with the difficulty of discovering unknown shortcuts \citep{p2225}. Reserve new data for overall and worst-group risk, and record changes in untargeted dependencies. Selecting the test cases from the same maps that motivated repair can hide a substitution.

\subsection{Testing explanations across versions}\label{lesson:12.4}
An unchanged name need not identify the same computation. Bayat Makou and colleagues find that structural differences can coexist with functional transfer under different inputs and levels of evaluation \citep{p338}. Hadad and Katz bring formal verification to circuit analysis under specified input conditions \citep{p505}. The first comparison suggests where to test transfer and the second specifies what can be guaranteed within a domain. For generated reasoning, faithfulness can vary across trajectories for the same question \citep{p499}. For each model update track output agreement, explanation agreement and response to intervention separately.

Explanations can also change who seeks advice. Misleading reasons can damage judgments even with correct advice \citep{p3191}. Users requesting help on difficult cases will differ from those proceeding alone. Randomize availability and measure actual uptake as a subsequent event. This estimates the effect of offering help while leaving any causal analysis of uptake dependent on additional assumptions.

\subsection{Three projects to take forward}\label{lesson:12.5}
\lead{Discover a dependence before testing it.} Ask investigators who do not know all cues to nominate a limited number of hypotheses. Have another team change those cues in new sources. Include null cases so that false discoveries are observable. Compare against high-loss sampling under the same review budget. Combining randomization checks \citep{p2873} with unknown-shortcut discovery \citep{p2225} identifies where an attractive map ceases to help. Start with \hyperref[H01]{H01}.

\lead{Follow a correction through retraining.} Keep a cohort outside the feedback loop by source or time. Record immediate repairs, errors on new examples of the same kind and changes across groups. A model can improve on average because the queue increasingly favors easy repairs. Report the review rate by group alongside the resulting errors. Use \hyperref[H15]{H15} to vary validation coverage.

\lead{Withdraw assistance.} Randomize a version change independently of removing help. After a delay, test unfamiliar examples and check whether participants preserve sound judgments and seek independent evidence when the model errs \citep{p1094,p1665}. This separates short-term persuasion, familiarity with an old model and transferable knowledge. See \hyperref[H28]{H28} and the \hyperref[projects]{project guide}.

\subsection{Limits of this review}\label{lesson:12.6}
The sampling frame emphasizes machine learning and AI meetings. It underrepresents human--computer interaction, visualization and domain journals. Deduplication and single labels compress interdisciplinary links. Recent vocabulary may be easier to match. Alternative filters quantify sensitivity to these choices, while missed records remain unknown. Indexing and publication lags particularly affect 2026, motivating the 2025 endpoint check.

Evidence depth varies. Some comparisons can be tied to individual tables, while broad readings also rely on metadata and abstracts. Uneven reporting of compute, model disagreement and human effort makes pooled effects difficult to interpret. Rankings refer to the designs and samples that produced them.

\section{What to carry into the next experiment}\label{conclusion}\label{lesson:13}
Across the 2016--2026 collection, the questions expand from individual features to training records, internal pathways, human choices and sequential action. The recent rise in mechanism studies is largely a change within fields. That result persists with a 2025 endpoint, although fewer fields rise together.

The worked examples illustrate two reasons for disagreement even under precise measurement. Conditional and marginal completion allocate correlated information differently. A label predictor trained on predicted concepts sees different inputs from one trained on annotations when an expert intervenes. Write down the reference and the endpoint before comparing methods.

Return to the bird photograph. Seeing the mismatch helps only if the case reaches a person who can choose a better label. A language model may retrieve evidence without using it. A robot may move in the intended direction without finishing the task. For the next experiment, keep a paired record of failures that persisted, failures repaired and new failures introduced. Add the cost of the intervention. That record lets a reader judge when an explanation is worth acting on.

\begin{localfigure}\centering
\includegraphics[width=\linewidth]{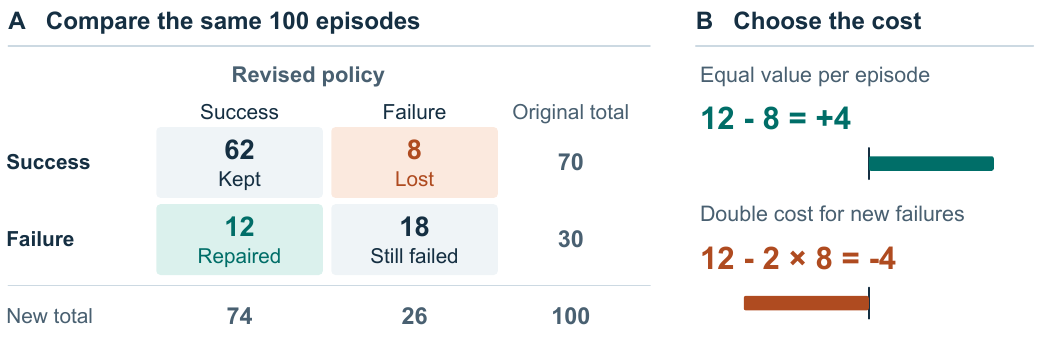}
\caption{A final check on the hypothetical robot task from Section~\ref{capstone}. Rows give the original result and columns give the revised result. Of 70 successful episodes, 62 remain successful and eight are lost. Twelve of the 30 failures are repaired. The bars show the value of these changes under two cost choices.}\label{fig:paired}
\end{localfigure}

\begin{program}{labpair}{Final check}{When can more successes be worth less?}{labs.py}
{Use the same calculation for two kinds of evidence. Section~\ref{handoff} gives expected counts for human review. Figure~\ref{fig:paired} gives paired outcomes from the hypothetical robot task. Measure cost in units of one repair. Predict the cost at which the robot policies tie.}
\begin{verbatim}
def balance(repaired, lost, cost=1):
    return repaired - cost * lost

if __name__ == "__main__":
    # Expected counts for two queues of 200 reviews
    for errors in (20, 60):
        gains = 0.10 * errors
        losses = 0.02 * (200 - errors)
        print(errors, round(balance(gains, losses), 1))

    # Same order as the figure: success, then failure on both axes.
    paired = [[62, 8], [12, 18]]
    repaired, lost = paired[1][0], paired[0][1]
    for cost in (1, 1.5, 2):
        print(cost, balance(repaired, lost, cost))
\end{verbatim}
\readout{At equal costs, random review yields $-1.6$ and targeted review yields $+3.2$ expected correct decisions. The robot repairs 12 failures and creates eight. Its balance is $+4$, $0$ and $-4$ at costs 1, 1.5 and 2.}
{Try \texttt{paired = [[70, 0], [4, 26]]}. This policy also succeeds 74 times. Its four repairs come with no new failures, so the balance stays at $+4$ across all three costs. Marginal success rates alone cannot reveal this distinction.}
\end{program}

\lead{A test you can take away.} Report repairs and newly introduced failures alongside the net change. To explain \emph{why} the changes occurred, return to the controlled edit on page~\pageref{start} and vary one cue at a time. Decide in advance which change in behavior would count against your explanation.

\clearpage
\begingroup
\phantomsection\label{reference}
\addcontentsline{toc}{section}{References}
\linespread{1.075}\selectfont\raggedright
\renewcommand{\bibfont}{\small\interlinepenalty=10000\relax}
\setlength{\bibsep}{3.7pt}
\setlength{\parskip}{0pt}

\endgroup
\end{document}